\pdfoutput=1
\documentclass[11pt]{article}
\usepackage[margin=1in]{geometry}
\usepackage{amsmath,amssymb,amsthm,mathtools}
\usepackage{booktabs}
\usepackage{array}
\usepackage{graphicx}
\usepackage[round]{natbib}
\usepackage[hidelinks]{hyperref}
\usepackage[capitalise]{cleveref}

\usepackage{aliascnt}
\newtheorem{theorem}{Theorem}
\newaliascnt{proposition}{theorem}
\newtheorem{proposition}[proposition]{Proposition}
\aliascntresetthe{proposition}
\newaliascnt{lemma}{theorem}
\newtheorem{lemma}[lemma]{Lemma}
\aliascntresetthe{lemma}
\newaliascnt{corollary}{theorem}
\newtheorem{corollary}[corollary]{Corollary}
\aliascntresetthe{corollary}
\newaliascnt{conjecture}{theorem}

\aliascntresetthe{conjecture}
\theoremstyle{definition}
\newaliascnt{definition}{theorem}

\aliascntresetthe{definition}

\theoremstyle{remark}
\newaliascnt{remark}{theorem}
\newtheorem{remark}[remark]{Remark}
\aliascntresetthe{remark}
\crefname{theorem}{Theorem}{Theorems}
\crefname{proposition}{Proposition}{Propositions}
\crefname{lemma}{Lemma}{Lemmas}
\crefname{corollary}{Corollary}{Corollaries}
\crefname{conjecture}{Conjecture}{Conjectures}
\crefname{definition}{Definition}{Definitions}
\crefname{assumption}{Assumption}{Assumptions}
\crefname{remark}{Remark}{Remarks}
\crefname{appendix}{Appendix}{Appendices}
\crefname{subappendix}{Appendix}{Appendices}

\newcommand{\R}{\mathbb{R}}
\newcommand{\Prob}{\mathbb{P}}
\newcommand{\E}{\mathbb{E}}

\newcommand{\ind}{\mathbf{1}}

\title{The instance-dependent price of certified Lipschitz optimization}
\author{Ruiqi Zhao\\[2pt]
{\normalsize School of Data Science, The Chinese University of Hong Kong, Shenzhen}\\
{\normalsize\texttt{124090916@link.cuhk.edu.cn}}}
\date{}

\begin{document}
\maketitle

\begin{abstract}
We determine, instance by instance, how many evaluations are needed to certify an $\varepsilon$-maximizer of a function $f$ on $[0,1]^d$ with a known Lipschitz bound $L$. Without noise and with $\mathrm{Lip}(f)<L$, every certified algorithm needs at least $L^d\int(\max f-f+\varepsilon)^{-d}/K_d(\mathrm{Lip}(f)/L)-1$ evaluations; for $d\ge2$ this removes the logarithmic factor of the lower bound of Bachoc, Cesari and Gerchinovitz, and $K_d$ cannot be improved uniformly over functions with a given $\mathrm{Lip}(f)$. With Gaussian noise and $\mathrm{Lip}(f)<L$, every $(\varepsilon,\gamma)$-PAC algorithm needs of the order of $\sigma^2\log(1/\gamma)L^dJ_\varepsilon$ evaluations, $J_\varepsilon:=\int(\max f-f+\varepsilon)^{-(d+2)}$. As $\gamma\to0$ the optimal constant is, for every $\varepsilon<L/2$, the value $T^\ast_\varepsilon(f)$ of a sampling game; $T^\ast_\varepsilon(f)\asymp\sigma^2L^dJ_\varepsilon$ if $\mathrm{Lip}(f)<L$, and $T^\ast_\varepsilon(f)/(\sigma^2L^dJ_\varepsilon)\to(d+1)(d+2)/2^d$ as $\varepsilon\to0$ when $f$ is continuously differentiable near its maximizers and these are interior. For small $\varepsilon$, the condition $\mathrm{Lip}(f)<L$ can be replaced by a slope margin near the maximizers; with noise, in dimension one it can be dropped, with a small absolute constant, but not in higher dimension. An anytime tree search attains $\sigma^2[\log(1/\gamma)+O(\log\log(L/\varepsilon))]L^dJ_\varepsilon+L^d\int(\max f-f+\varepsilon)^{-d}$ up to constants, with high probability, and in expectation when run with parallel restarts.
\end{abstract}

\section{Introduction}\label{sec:intro}

A certified procedure must be correct for every member of a class, so it must rule out every alternative that is consistent with what it has seen. We determine this price instance by instance in certified zeroth-order optimization of Lipschitz functions, without and with noise. The same upper-bound devices, with a lower bound by binary reweighting of the law of a statistic, apply to honest calibration of simulation-based tests with nuisance parameters, which is treated in the companion paper \citep{companionSBI}.

\paragraph{Certified optimization.}
For $f$ on $\mathcal X=[0,1]^d$ with a known Lipschitz bound $L$, a certified algorithm outputs after each query a recommendation and an upper bound on its optimization error that is valid for every $L$-Lipschitz function consistent with the observations. \Citet{bachoc2021} showed that its optimal sample complexity is of the order of $L^d\int(\Delta+\varepsilon)^{-d}$, where $\Delta:=\max f-f$, up to a factor $(1-\lambda)^d$, $\lambda:=\mathrm{Lip}(f)/L$, and a factor logarithmic in $1/\varepsilon$ in the lower bound. \Citet{demontbrun2024} gave the noisy and multi-fidelity analogue of the upper bound and left the instance-dependent lower bound in the noisy setting to future work; \citet[Sect.~3.4.4]{gerchinovitz2025hdr} calls it ``another---more challenging---open question'' and asks for a lower bound ``similar to those derived, e.g., by Garivier and Kaufmann (2021) for $\varepsilon$-BAI''. \Cref{tab:results} summarizes what is known and what we add. With $\lambda:=\mathrm{Lip}(f)/L$, $I_\varepsilon:=\int(\Delta+\varepsilon)^{-d}$ and $J_\varepsilon:=\int(\Delta+\varepsilon)^{-(d+2)}$, our contributions are the following.
\begin{itemize}
\item Without noise and with $\lambda<1$, every certified algorithm, deterministic or randomized, needs $N+1\ge L^dI_\varepsilon/K_d(\lambda)$ evaluations, in expectation if it is randomized and up to the factor $1-\gamma$ for probabilistic certificates; $K_d$ cannot be improved uniformly over $\mathrm{Lip}(f)=\lambda L$, and for $d\ge2$ the logarithmic factor of \citet{bachoc2021} disappears (\cref{thm:DET,thm:exact,thm:random}).
\item With noise and $\lambda<1$, every $(\varepsilon,\gamma)$-PAC algorithm needs of the order of $\sigma^2\log(1/\gamma)L^dJ_\varepsilon$ evaluations if $\gamma\le1/16$ and $\varepsilon<L/4$, in expectation and for quantiles (\cref{thm:REG,cor:REG}); this is an instance-dependent lower bound of the kind left open by \citet{demontbrun2024}, with constants depending on $(d,\lambda)$.
\item As $\gamma\to0$, the optimal constant is the value $T^\ast_\varepsilon(f)$ of a sampling game, for every $\varepsilon\in(0,L/2)$, and $T^\ast_\varepsilon(f)\asymp\sigma^2L^dJ_\varepsilon$ if $\lambda<1$, with constants depending on $(d,\lambda)$ (\cref{lem:rightcont,thm:GKlb,thm:Tstar,thm:GKub,cor:exact}). For the sup norm on the cube and $f$ that is continuously differentiable near its maximizers, all of them interior, $T^\ast_\varepsilon(f)/(\sigma^2L^dJ_\varepsilon)\to(d+1)(d+2)/2^d$ as $\varepsilon\to0$, the limit in $\gamma$ being taken first and the infimum being over algorithms that may depend on $f$ (\cref{thm:exactconst}).
\item For small $\varepsilon$, a slope margin near the maximizers can replace $\lambda<1$, without and with noise; with noise and $d=1$ the condition can be dropped, with a small absolute constant; for $d\ge2$ it cannot (\cref{thm:local,prop:localnoisy,thm:Tstar1d,prop:Tstar2d}).
\item For each $\gamma$, an anytime tree search that does not read $\varepsilon$ matches the lower bounds for $\lambda<1$ up to constants depending on $(d,\lambda)$, the constant $C^\infty_d$ of the upper bound not being explicit, and an additive $O(\log\log(L/\varepsilon))$ in the confidence term, with high probability, and in expectation with parallel restarts (\cref{thm:noisyUB,cor:noisychar,cor:expect}).
\end{itemize}

\begin{table}[t]
\centering
\small
\begin{tabular}{@{}>{\raggedright\arraybackslash}p{0.19\textwidth}>{\raggedright\arraybackslash}p{0.34\textwidth}>{\raggedright\arraybackslash}p{0.41\textwidth}@{}}
\toprule
Setting & Known & This paper\\
\midrule
noiseless, $d=1$, $\lambda<1$ & two-sided bounds without logarithm \citep[Thm.~5]{hansen1991} & the constant of \citet[eq.~(15)]{hansen1991}, without the condition $L_0/L\le1-\varepsilon$ and for all $(\varepsilon,0)$-PAC algorithms (\cref{thm:DET})\\
noiseless, $d\ge2$, $\lambda<1$ & lower bound with $(1-\lambda)^d/(1+\log_2(\varepsilon_0/\varepsilon))$; upper bound $C_dL^dI_\varepsilon$ \citep{bachoc2021} & $N+1\ge L^dI_\varepsilon/K_d(\lambda)$, $K_d$ cannot be improved uniformly in $f$ (\cref{thm:DET,thm:exact}); randomization (\cref{thm:random})\\
noiseless, $\lambda=1$ & complexity can collapse \citep[Prop.~3]{bachoc2021} & slope margin near the maximizers suffices for small $\varepsilon$ (\cref{thm:local})\\
noisy, $\gamma\to0$ & finitely many arms: the value of a game \citep{garivier2016,degenne2019}, also with infinitely many answers \citep{poiani2025}; continuous arms, location criterion: a game lower bound for sampling densities and, for $d=1$ (unique maximizer, local unimodality), a layered one, matched up to logarithmic factors by an algorithm for the value criterion \citep{wanner2025} & exact asymptotic constant for every $\varepsilon<L/2$, the value $T^\ast_\varepsilon(f)$ of a sampling game, which is continuous in $\varepsilon$ (\cref{lem:rightcont,thm:GKlb,thm:GKub,cor:exact}); $T^\ast_\varepsilon\asymp\sigma^2L^dJ_\varepsilon$ for $\lambda<1$ or, for small $\varepsilon$, a slope margin near the maximizers, and for every $f$ if $d=1$ (\cref{thm:Tstar,prop:localnoisy,thm:Tstar1d}); $T^\ast_\varepsilon/(\sigma^2L^dJ_\varepsilon)\to(d+1)(d+2)/2^d$ for $f$ that is $C^1$ near interior maximizers (\cref{thm:exactconst})\\
noisy, each $\gamma$ & upper bound $\sigma^2L^dJ_\varepsilon\,[\log\frac1\gamma+O(d\log\frac L\varepsilon)]$ \citep[Prop.~4.1]{demontbrun2024}; for $d=1$, a lower bound for the location criterion and an upper bound for the value criterion that match up to logarithmic factors in $1/\varepsilon$ \citep{wanner2025} & lower bound of order $\sigma^2\log\frac1\gamma L^dJ_\varepsilon$ for $\lambda<1$ or, for small $\varepsilon$, a slope margin near the maximizers, and for every $f$ if $d=1$ (\cref{thm:REG,prop:localnoisy,thm:Tstar1d}); upper bound with $\log\frac1\gamma+O(\log\log\frac L\varepsilon)$, also in expectation with parallel restarts (\cref{thm:noisyUB,cor:noisychar,cor:expect})\\
\bottomrule
\end{tabular}
\caption{Instance-dependent sample complexity. $I_\varepsilon:=\int(\Delta+\varepsilon)^{-d}$, $J_\varepsilon:=\int(\Delta+\varepsilon)^{-(d+2)}$, $\lambda:=\mathrm{Lip}(f)/L$. Upper bounds hold up to constants depending on $d$; noiseless lower bounds up to the displayed constants; noisy bounds for each $\gamma$ up to factors depending on $(d,\lambda)$, for $\gamma\le1/16$ and $\varepsilon<L/4$.}
\label{tab:results}
\end{table}

\paragraph{What is known and what is new.}
Three ingredients are known. The stopping rule of \citet{evtushenko1971} certifies once the balls of radius $(\text{best value}-f(x_i)+\varepsilon)/L$ around the queries cover the domain; it underlies the best saw-tooth covers of \citet{hansen1991}, and that no certificate can do better is used in the lower bounds of \citet{bachoc2021}. The alternative $g_y:=\max(f,\max f+\kappa-L\|\cdot-y\|)$, which raises the maximum at a candidate location $y$, is the continuous form of the most confusing alternative of \citet{magureanu2014} for Lipschitz bandits, raised by $\kappa$ above the maximum rather than to it. Layered upper bounds over the level sets of $\Delta$ are due to \citet{bachoc2021} and \citet{demontbrun2024}. The new ingredient is an estimate on how much these alternatives a single query can rule out. The query at $z$ is uninformative about $g_y$ unless $y$ lies in the ball of radius $r_z:=(\Delta(z)+\kappa)/L$ around $z$, whose radius depends on $z$ only. If $y$ carries the prior $(\Delta(y)+\kappa)^{-d}dy$, every such ball has prior mass at most $K_d(\lambda)/L^d$, whatever its radius (\cref{lem:M1}). If $f$ is constant, every query rules out a ball of radius $\kappa/L$ and about $(L/(2\kappa))^d$ queries are needed. If $f$ has a sharp peak, a query far from the peak rules out a large ball, but the alternatives in it are less likely in the same proportion. A union bound over the queries then gives the integral with no loss across scales, whereas the layered packing of \citet{bachoc2021}, which keeps one scale, produces the logarithm.

With noise, the same prior, now $(\Delta+\kappa)^{-(d+2)}dy$, is a mixed strategy for nature in the game that defines the characteristic time $T^\ast_\varepsilon(f)$ of \citet{garivier2016} and \citet{degenne2019}, and sampling with density proportional to $(\Delta+\varepsilon)^{-(d+2)}$ is a strategy for the learner; both are optimal up to factors depending on $(d,\lambda)$, so $T^\ast_\varepsilon(f)\asymp\sigma^2L^dJ_\varepsilon$, and for a constant function in $d=1$ the ratio lies between $3(1-2\varepsilon/L)$ and $114$ (\cref{thm:Tstar}). With a point mass at the recommendation, which keeps nature from lowering it, the two strategies become exactly optimal as $\varepsilon\to0$ when $f$ is flat at the scale of the alternatives, and $T^\ast_\varepsilon(f)/(\sigma^2L^dJ_\varepsilon)\to(d+1)(d+2)/2^d$ for constant $f$ and for $f$ that is smooth near its maximizers, all of them interior (\cref{thm:exactconst}). In dimension one the order holds for every $L$-Lipschitz $f$, although without noise the integral without a logarithmic factor fails at $\mathrm{Lip}(f)=L$; in higher dimension it fails with noise as well (\cref{thm:Tstar1d,prop:Tstar2d}). $T^\ast_\varepsilon(f)\log(1/\gamma)$ is the exact asymptotic complexity of all PAC algorithms (\cref{thm:GKlb,thm:GKub}). For each fixed $\gamma$, an anytime tree search matches the lower bound of \cref{thm:REG} up to constants and an additive $O(\log\log(L/\varepsilon))$ in the confidence term, with high probability, and in expectation with parallel restarts (\cref{thm:noisyUB,cor:expect}); it rests on two devices for optimistic tree search (\cref{sec:devices}), which reduce the term $d\log(L/\varepsilon)$ in the confidence level of \citet{demontbrun2024}.

\paragraph{Related work.}
In dimension one, \citet[Cor.~4 and Thm.~4]{hansen1991}, improving a bound of \citet{danilin1971}, showed that Piyavskii's algorithm \citep{piyavskii1972,shubert1972} uses at most $4n_B+1$ evaluations, $n_B$ being the number of points of a best cover, and bounded $n_B$ above and below by the same integral \citep[Thm.~5]{hansen1991}. In dimension one, \citet{wanner2025} prove an instance-dependent lower bound for the location criterion $\|\hat x-x^\ast\|\le\varepsilon$ under a unique maximizer and local unimodality, for sampling strategies with Riemann-integrable densities, a layered sum over the dyadic levels of $\Delta$ above $\varepsilon$, comparable to our integral restricted to $\{\Delta>\varepsilon\}$; they also give an algorithm that returns an $\varepsilon$-optimal point, that is, for the value criterion, and whose sample size matches this lower bound up to constants and logarithmic factors in $1/\varepsilon$, as the authors state \citep[Thm.~5.1]{wanner2025}; \citet{shihab2026} give rates for noisy Lipschitz optimization with certificates in terms of a near-optimality dimension under a margin condition. Instance-dependent regret bounds are due to \citet{shekhar2022}, for kernelized bandits in terms of packing numbers of the gap layers, and to \citet{potfer2026}, for Lipschitz bandits in integral form. For finitely many arms, the characteristic time of best-arm identification goes back to \citet{garivier2016} and \citet{kaufmann2016}, with $\varepsilon$-optimal answers in \citet{garivier2021} and \citet{jourdan2023}, several correct answers in \citet{degenne2019}, infinitely many answers in \citet{poiani2025}, a continuum of arms with a linear structure in \citet{jedra2020} and \citet{takemori2025} and for convex functions in one dimension in \citet{breuer2026}, continuous recommendations with a meta-learned Bayesian policy in \citet{russo2026}, Lipschitz arms in \citet[App.~F]{wang2021fw} and multi-fidelity in \citet{poiani2024}; \citet{karnin2013} and \citet{jamieson2014} show the role of $\log\log$ terms.

\paragraph{Organization.}
\Cref{sec:certopt} sets up certified optimization and the max-type alternative, \cref{sec:noiseless} treats noiseless and \cref{sec:noisy} the noisy lower bounds, the characteristic time, its exact constant and the slope condition, and \cref{sec:fixedconf} the two tree-search devices and an anytime algorithm for each confidence level. \Cref{sec:exp-theory} reports numerical checks and \cref{sec:discussion} open problems. Proofs are in \cref{app:certopt,app:chartime,app:anytime}; \cref{app:lit} collects the constants, compares with the literature in detail and records the scope of the results.

\section{Certified optimization and the max-type alternative}\label{sec:certopt}

\subsection{Setting}\label{sec:certopt-setting}

Let $\mathcal X:=[0,1]^d$ with the sup norm and let $\mathcal G_L$ be the class of $L$-Lipschitz functions on $\mathcal X$. An algorithm queries points $x_1,x_2,\dots$ sequentially and outputs after each query $n$ a recommendation $\hat x_n$ and a certificate $\xi_n$. In the noiseless setting of \citet{bachoc2021} it observes $f(x_n)$; it is \emph{certified} if, for every $g\in\mathcal G_L$, its run on $g$ satisfies $\xi_n\ge\max g-g(\hat x_n)$ for all $n$, and its sample complexity is $N(A,f,\varepsilon):=\min\{n:\xi_n\le\varepsilon\}$, written $\sigma(A,f,\varepsilon)$ by \citet{bachoc2021}. A randomized algorithm also uses internal randomness $U$ that does not depend on the function, with queries, recommendations and certificates measurable in $U$ and the history; it is certified with probability $1-\gamma$ if, for every $g\in\mathcal G_L$, $\Prob_U\{\xi_n\ge\max g-g(\hat x_n)\ \forall n\}\ge1-\gamma$. In the noisy single-fidelity setting of \citet[Sect.~4]{demontbrun2024}, where the noise is sub-Gaussian and observations may be taken in batches, specialized to single observations with Gaussian noise, the algorithm observes $f(x_t)+\zeta_t$ with $\zeta_t$ i.i.d.\ $N(0,\sigma^2)$; it is \emph{$\gamma$-certified} if $\Prob_g\{\xi_t\ge\max g-g(\hat x_t)\ \forall t\}\ge1-\gamma$ for every $g\in\mathcal G_L$, and $\tau_\varepsilon:=\min\{t:\xi_t\le\varepsilon\}$. Gaussian noise is $\sigma^2$-sub-Gaussian, so lower bounds in this model are lower bounds for the sub-Gaussian model; the upper bound uses only sub-Gaussian tails.

The lower bounds below do not use the certificate. An \emph{$(\varepsilon,\gamma)$-PAC algorithm} consists of a sampling rule, a stopping time $\tau$ and a recommendation $\hat x_\tau$, with $\Prob_g\{\tau<\infty,\ \max g-g(\hat x_\tau)>\varepsilon\}\le\gamma$ for every $g\in\mathcal G_L$; $\tau=\infty$ is allowed. A $\gamma$-certified algorithm with $\tau:=\tau_\varepsilon$ is $(\varepsilon,\gamma)$-PAC, so the class of PAC algorithms is the larger one and lower bounds over it are the stronger statements. In the noiseless deterministic case the two notions coincide (output $\xi=L$ before stopping and $\xi=\varepsilon$ at stopping), and in the randomized case $\Prob_g$ is replaced by $\Prob_U$.

For an instance $f$ write $f^\ast:=\max f$, $\Delta:=f^\ast-f$, $\lambda:=\mathrm{Lip}(f)/L$,
\[
I_\varepsilon:=\int_{\mathcal X}\frac{dx}{(\Delta(x)+\varepsilon)^d},\qquad J_\kappa:=\int_{\mathcal X}\frac{dx}{(\Delta(x)+\kappa)^{d+2}},
\]
and, for $\lambda\in[0,1)$,
\[
K_d(\lambda):=d2^d\int_0^1\frac{u^{d-1}\,du}{(1-\lambda u)^d},\qquad K'_d(\lambda):=d2^d\int_0^1\frac{u^{d-1}(1-u)^2\,du}{(1-\lambda u)^{d+2}} .
\]
Here $K_d(0)=2^d$, $K_1(\lambda)=\frac2\lambda\log\frac1{1-\lambda}$, $K_d(\lambda)(1-\lambda)^{d-1}\to d2^d/(d-1)$ as $\lambda\uparrow1$ for $d\ge2$, and $K'_d(\lambda)\ge K'_d(0)=2^{d+1}/((d+1)(d+2))\ge2/3$. The constants of the main results are collected in \cref{app:constants}. The results are stated for $[0,1]^d$ with the sup norm; \cref{app:scope} records which of them hold for other norms and compact domains, for certification over $\{g:\mathrm{Lip}(g)<L\}$, and in the multi-fidelity model.

\subsection{The max-type alternative}\label{sec:maxtype}

For $y\in\mathcal X$ and $\kappa>0$ let
\[
g_y:=\max\bigl(f,\ f^\ast+\kappa-L\|\cdot-y\|\bigr),\qquad H_y:=g_y-f=\bigl(\Delta+\kappa-L\|\cdot-y\|\bigr)_+ .
\]
As a maximum of two $L$-Lipschitz functions, $g_y\in\mathcal G_L$, and its maximum $f^\ast+\kappa$ is attained at $y$. An observation at $z$ carries information about $g_y$ only if $H_y(z)>0$, that is, only if $y$ lies in the ball $B(z,r_z)$ with
\[
r_z:=(\Delta(z)+\kappa)/L ,
\]
whose radius depends on the query point $z$ and not on the alternative $y$.

\begin{lemma}[Radius-free ball integral]\label{lem:M1}
Let $\lambda=\mathrm{Lip}(f)/L<1$ and $\kappa>0$. For every $z\in\mathcal X$,
\[
\text{(a)}\ \int_{B(z,r_z)\cap\mathcal X}\frac{dy}{(\Delta(y)+\kappa)^d}\le\frac{K_d(\lambda)}{L^d},\qquad
\text{(b)}\ \int_{\mathcal X}\frac{H_y(z)^2\,dy}{(\Delta(y)+\kappa)^{d+2}}\le\frac{K'_d(\lambda)}{L^d}.
\]
Equality holds in (a) if $B(z,r_z)\subset\mathcal X$ and $\Delta(y)=\Delta(z)-\lambda L\|y-z\|$ on $B(z,r_z)$.
\end{lemma}

\begin{figure}[t]
\centering
\includegraphics[width=0.82\textwidth]{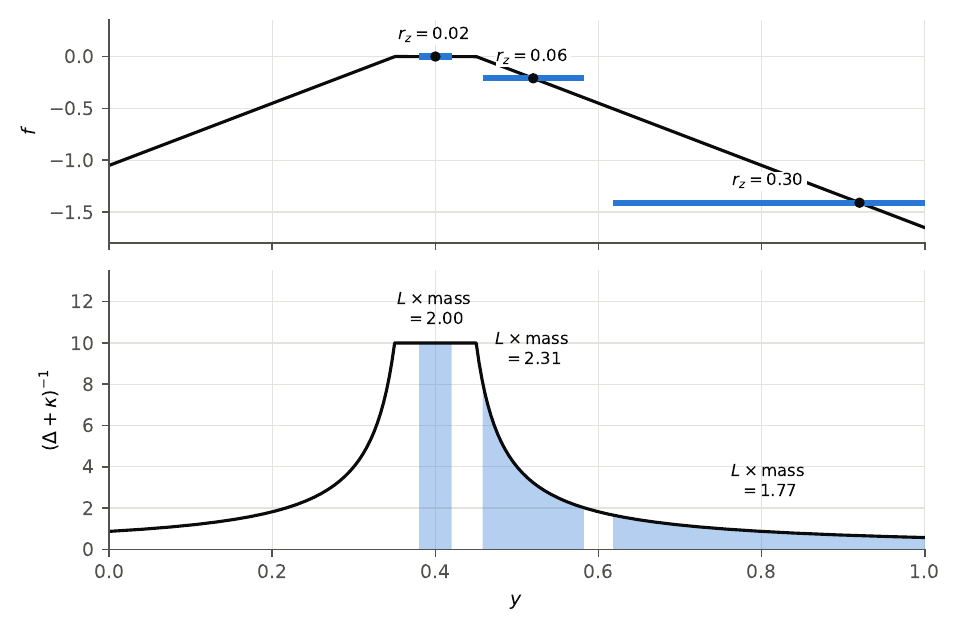}
\caption{\Cref{lem:M1}(a) in dimension one, for $L=5$, $\kappa=0.1$ and $f$ constant on $[0.35,0.45]$ with slope $0.6L$ on either side, so that $\lambda=0.6$. Top: three queries $z$ and their balls $B(z,r_z)$, $r_z=(\Delta(z)+\kappa)/L$, whose radii differ by a factor $15$. Bottom: the prior density $(\Delta+\kappa)^{-1}$; the prior mass of each ball within $\mathcal X$, multiplied by $L$, is $2.00$, $2.31$ and $1.77$, below $K_1(0.6)\approx3.05$ whatever the radius.}
\label{fig:M1}
\end{figure}

Near the centre the integrand in (a) is about $(\Delta(z)+\kappa)^{-d}=(Lr_z)^{-d}$ and the ball has volume $(2r_z)^d$; the two cancel, and the Lipschitz bound on $\Delta$ controls the rest of the ball. Equivalently, if the location $y$ of the alternative carries the unnormalized prior $(\Delta(y)+\kappa)^{-d}dy$, every query sees prior mass at most $K_d(\lambda)/L^d$, at every scale simultaneously (\cref{fig:M1}).

\begin{lemma}[Covering; known, recast]\label{lem:M2}
(a) If $\kappa>\varepsilon$ and $L\|\hat x-y\|>\varepsilon$, then $\max g_y-g_y(\hat x)>\varepsilon$.
(b) Let $A$ be a deterministic $(\varepsilon,0)$-PAC algorithm that stops at time $n<\infty$ on $f$, and let $\kappa>\varepsilon$. Then every $y\in\mathcal X$ satisfies $\|x_i-y\|<r_{x_i}$ for some $i\le n$, or $\|\hat x_n-y\|\le\varepsilon/L$.
\end{lemma}

Part (b) is a form of a known fact. That balls of radius $(\text{best observed value}-f(x_i)+\varepsilon)/L$ around the queries certify once they cover $\mathcal X$ is the stopping rule of \citet{evtushenko1971}; it underlies the algorithms of \citet{piyavskii1972} and \citet{shubert1972} and the best saw-tooth covers of \citet{hansen1991}, and that no certificate can beat this tightest one is used in the proof of \citet[Thm.~2]{bachoc2021}. \Cref{lem:M2}(b) uses the larger radii defined by the true gap $\Delta$, a weaker necessary condition; this is what makes \cref{lem:M1} applicable. The max-type alternative is the continuous form of the most confusing alternative of \citet[Sect.~3]{magureanu2014}, $\lambda^k_i=\max\{\theta_i,\theta^\ast-L|x_k-x_i|\}$, used there for regret lower bounds over finitely many arms. The new ingredient is \cref{lem:M1} and its combination with \cref{lem:M2}.

\section{Noiseless certification}\label{sec:noiseless}

\begin{theorem}[Noiseless lower bound]\label{thm:DET}
For every deterministic certified algorithm $A$ (more generally, every deterministic $(\varepsilon,0)$-PAC algorithm), every $f$ with $\lambda=\mathrm{Lip}(f)/L<1$ and every $\varepsilon>0$,
\[
N(A,f,\varepsilon)+1\ \ge\ \frac{L^dI_\varepsilon}{K_d(\lambda)} .
\]
\end{theorem}

\citet[Thm.~1 and Prop.~1]{bachoc2021} show that $N(\mathrm{c.DOO},f,\varepsilon)\le C_dL^dI_\varepsilon$ for $\varepsilon\in(0,\varepsilon_0]$, with $C_d$ depending only on $d$ (of order $128^d$ in their analysis). With \cref{thm:DET}, for every $f$ with $\mathrm{Lip}(f)<L$,
\[
\frac{L^dI_\varepsilon}{K_d(\lambda)}-1\ \le\ \inf_AN(A,f,\varepsilon)\ \le\ C_dL^dI_\varepsilon ,
\]
so the optimal instance-dependent sample complexity is $L^dI_\varepsilon$ up to the factor $C_dK_d(\lambda)$. The lower bounds of \citet[Thms.~2 and 3]{bachoc2021} carry the factor $(1-\lambda)^d/(1+\lceil\log_2(\varepsilon_0/\varepsilon)\rceil)$; \cref{thm:DET} removes the logarithm for every $\lambda<1$ and replaces $(1-\lambda)^d$ by $K_d(\lambda)^{-1}$, which is of order $(1-\lambda)^{d-1}$ for $d\ge2$ and $1/\log(1/(1-\lambda))$ for $d=1$. \Citet[Sect.~3.4.4]{gerchinovitz2025hdr} notes that the bounds ``differ by \dots\ logarithmic factors in $1/\varepsilon$'' and suggests that a finer analysis of the layer-by-layer upper-bound proofs might bring improvements; the logarithmic gap is closed from the lower-bound side; for $d\ge2$ the two bounds still differ by the factor $C_dK_d(\lambda)$, exponential in $d$.

In dimension one the integral characterization is due to \citet[Thm.~5]{hansen1991}, and \cref{thm:DET} for $d=1$ has the constant of their lower bound, stated for $N+1$, for all $(\varepsilon,0)$-PAC algorithms and without their condition $\mathrm{Lip}(f)/L\le1-\varepsilon$ (\cref{app:compare}). The novelty of \cref{thm:DET} is for $d\ge2$, where the balls overlap and cannot be cut into teeth; \cref{lem:M1} with a union bound replaces the tooth-by-tooth integration.

\begin{remark}[Loose Lipschitz bounds]\label{rem:looseL}
If $f$ is fixed and $L\to\infty$, then $\lambda\to0$, $K_d(\lambda)\to2^d$ and $\inf_AN(A,f,\varepsilon)+1\ge(1-o(1))(L/2)^dI_\varepsilon$: a loose Lipschitz bound costs the factor $L^d$ in full, without the loss of $\log(1/\varepsilon)$ in the corresponding statement in the concluding section of \citet{bachoc2021}, which also assumes an interior maximizer.
\end{remark}

\paragraph{Why the logarithm disappears.}
For a certified stopping time, the layered argument in the proof of \citet[Thm.~2]{bachoc2021} packs alternatives level by level over the dyadic gap levels, bounds the sum of the $1+m_\varepsilon$ layer terms by the largest one times $1+m_\varepsilon$, and keeps only that layer; this is where the factor $1/(1+m_\varepsilon)$ comes from. In instance-dependent regret lower bounds \citep{shekhar2022,potfer2026} the regret contributions of the layers add up, and the layer sum is converted into an integral at the cost of a constant \citep[Lemma~2 and Appendix~B.4]{potfer2026}. For a stopping time the layers do not add up: they constrain the same queries. \Cref{lem:M1} replaces the layers by a continuous prior on the location of the alternative, under which every query sees a bounded amount of prior mass, or of relative entropy, at every scale; a union bound over the queries then gives the integral directly. The max-type alternative is what makes the radius of the ball seen by a query depend on the query point only.

\begin{theorem}[The constant cannot be improved]\label{thm:exact}
For every $d\ge1$, $\lambda\in[0,1)$ and integer $m\ge1$ there is a function $f$ with $\mathrm{Lip}(f)\le\lambda L$, with equality if $\lambda>0$, such that for $\varepsilon:=(1-\lambda)L/(2m)$
\[
\frac{L^dI_\varepsilon}{K_d(\lambda)}=m^d\qquad\text{and}\qquad\inf_AN(A,f,\varepsilon)\le m^d+1 .
\]
\end{theorem}

The function is a valley, $f=-\lambda L\,\mathrm{dist}(\cdot,\Gamma)$, where $\Gamma$ is the union of the boundaries of $m^d$ congruent subcubes; on each subcube \cref{lem:M1}(a) holds with equality. As in \citet{bachoc2021}, the infimum is over algorithms that may be designed for $f$, so \cref{thm:exact} says that $K_d(\lambda)$ cannot be improved as a lower-bound constant valid for every instance with $\mathrm{Lip}(f)\le\lambda L$. For universal algorithms such as c.DOO or the Piyavskii--Shubert algorithm, the gap between the bounds remains the factor $C_dK_d(\lambda)$ above when $d\ge2$.

\begin{remark}[Dependence on $\mathrm{Lip}(f)/L$]\label{rem:lambda}
\Citet[Sect.~3.4.4]{gerchinovitz2025hdr} notes that the lower bound carries an extra factor $(1-\mathrm{Lip}(f)/L)^d$, which vanishes as $L\to\mathrm{Lip}(f)$; and that the example $f=L\|x\|$ of \citet[Prop.~3]{bachoc2021}, certified after two evaluations, shows that for $d\ge2$ the degradation is not an artefact of the proof. \Cref{thm:DET,thm:exact} determine its rate in the worst case over functions with $\mathrm{Lip}(f)=\lambda L$: the factor is $K_d(\lambda)^{-1}$, of order $(1-\lambda)^{d-1}$ for $d\ge2$ and only logarithmic in $1/(1-\lambda)$ for $d=1$. For a single function the factor can be much better; see \cref{thm:local}, and \cref{app:compare} for $\lambda=1$.
\end{remark}

\begin{theorem}[Randomization and probabilistic certificates]\label{thm:random}
Let the algorithm be randomized and $(\varepsilon,\gamma)$-PAC (for instance, certified with probability $1-\gamma$), and let $\lambda<1$.
\begin{enumerate}
\item[(a)] If $\Prob_U\{N(f)\le n_0\}\ge1-\gamma'$ with $\gamma+\gamma'<1$, then $(1-\gamma-\gamma')L^dI_\varepsilon\le K_d(\lambda)(n_0+1)$.
\item[(b)] $\E_UN(f)+1\ge(1-\gamma)L^dI_\varepsilon/K_d(\lambda)$.
\end{enumerate}
\end{theorem}

\Citet[Sect.~5]{bachoc2021} and \citet[Sect.~3.4.4]{gerchinovitz2025hdr} ask whether randomized algorithms with certificates that hold only with a prescribed probability could have smaller sample complexity; the latter conjectures that ``randomization does not bring major improvements for certified zeroth-order Lipschitz optimization''. \Cref{thm:random} supports this for $\mathrm{Lip}(f)<L$, in the single-fidelity setting and for fixed $d$: probabilistic certification lowers the instance-dependent lower bound by at most the factor $1-\gamma$ (or $1-\gamma-\gamma'$ for quantiles). For each $f$ with $\mathrm{Lip}(f)<L$ and $\varepsilon\le\varepsilon_0$, since the deterministic upper bound is $C_dL^dI_\varepsilon$, randomization gains at most the factor $C_dK_d(\lambda)/(1-\gamma)$, which grows exponentially in $d$, over deterministic algorithms, and on the instances of \cref{thm:exact}, where the deterministic complexity is at most $m^d+1$, at most the factor $1/(1-\gamma)$ up to an additive constant.

\begin{theorem}[A local slope margin suffices]\label{thm:local}
Let $f\in\mathcal G_L$, $\delta_0>0$ and $\lambda_0\in[0,1)$, and suppose that $|f(x)-f(x')|\le\lambda_0L\|x-x'\|$ whenever the segment $[x,x']$ lies in $\{\Delta<\delta_0\}$. Let $\varepsilon<(1-\lambda_0)\delta_0$ and $\delta_1:=((1-\lambda_0)\delta_0-\varepsilon)/(2-\lambda_0)$. Then for every deterministic certified algorithm
\[
N(A,f,\varepsilon)+1\ \ge\ \frac{L^d}{K_d(\lambda_0)}\int_{\{\Delta<\delta_1\}}\frac{dx}{(\Delta(x)+\varepsilon)^d}\ \ge\ \frac{L^dI_\varepsilon-(L/\delta_1)^d}{K_d(\lambda_0)} .
\]
The randomized version of \cref{thm:random} holds with $\lambda_0$ in place of $\lambda$.
\end{theorem}

For $\mathrm{Lip}(f)=L$ and $d\ge2$ the complexity can collapse, as for $f=L\|x\|$, and \citet[Sect.~4]{bachoc2021} conjecture that this ``is not possible for all other functions $f$ with $\mathrm{Lip}(f)=L$. For instance, we believe that $\mathrm{SC}(f,\varepsilon)$ remains the right quantity for functions for which $|f(x)-f(y)|/\|x-y\|$ is close to $\mathrm{Lip}(f)$ only far away from the set of maximizers.'' \Cref{thm:local} settles, up to the factor $C_dK_d(\lambda_0)$ and for small $\varepsilon$, the ``for instance'' statement under the formalization by a uniform slope margin near the maximizers: once $\varepsilon$ is small enough that $L^dI_\varepsilon\gg(L/\delta_1)^d$, the sample complexity is of the order of $\mathrm{SC}(f,\varepsilon)$, without logarithmic factors (\cref{app:compare}). The full conjecture, and the wider one of \citet[Sect.~3.4.4]{gerchinovitz2025hdr}, remain open: slopes that tend to $L$ at the maximizers, such as $\Delta(y)=L\|y\|-\|y\|^{1+a}$, are not covered. The lower-bound constant is governed by the slope near the maximizers rather than by the global ratio $\mathrm{Lip}(f)/L$. With noise, the same localization gives \cref{prop:localnoisy}.

\section{Noisy certification: lower bounds and the characteristic time}\label{sec:noisy}

\subsection{Lower bounds at fixed confidence}\label{sec:noisy-lb}

\begin{theorem}[Noisy lower bound]\label{thm:REG}
In the noisy setting, let $\gamma\in(0,1)$ and let the algorithm be $(\varepsilon,\gamma)$-PAC (for instance, $\gamma$-certified with $\tau=\tau_\varepsilon$), let $\lambda<1$ and $\kappa>\varepsilon$.
\begin{enumerate}
\item[(a)] $\displaystyle\frac{K'_d(\lambda)}{2\sigma^2}\,\E_f\tau\ \ge\ \log\frac1{2\gamma}\,L^dJ_\kappa-\log\frac1\gamma\cdot\frac{2^d\varepsilon^d}{\kappa^{d+2}}$.
\item[(b)] If $\Prob_f\{\tau\le n_0\}\ge1-\gamma'$ with $\gamma'\in[0,1)$, then
$\displaystyle\frac{K'_d(\lambda)}{2\sigma^2}\,n_0\ \ge\ \Bigl[(1-\gamma')\log\frac1\gamma-\log2\Bigr]L^dJ_\kappa-\log\frac1\gamma\cdot\frac{2^d\varepsilon^d}{\kappa^{d+2}}$.
\end{enumerate}
\end{theorem}

\begin{corollary}[Both regimes in one bound]\label{cor:REG}
If $\lambda<1$, $\gamma\le1/16$ and $\varepsilon<L/4$, then every $(\varepsilon,\gamma)$-PAC algorithm satisfies
\[
\E_f\tau\ \ge\ \frac{\sigma^2\log(1/\gamma)\,L^dJ_\varepsilon}{K'_d(\lambda)+2^{d+5}},\qquad
\Prob_f\{\tau\le n_0\}\ge1-\gamma\ \Longrightarrow\ n_0\ \ge\ \frac{\sigma^2\log(1/\gamma)\,L^dJ_\varepsilon}{K'_d(\lambda)+2^{d+5}} .
\]
\end{corollary}

Letting $\kappa\downarrow\varepsilon$ in \cref{thm:REG} gives the constant $2/K'_d(\lambda)$, up to the factor $\log(1/(2\gamma))/\log(1/\gamma)$, which is at least $1/2$ for $\gamma\le1/4$, in the non-parametric regime $L^dJ_\varepsilon\gg2^d\varepsilon^{-2}$; in the parametric regime a two-point argument, which needs no slope condition, gives $\E_f\tau\ge\sigma^2\log(1/(4\gamma))/(9\varepsilon^2)$ (\cref{lem:param}), and \cref{cor:REG} combines the two.

For their noisy single-fidelity algorithm, \citet[Prop.~4.1 and the remarks following it]{demontbrun2024} obtain a $(1-\gamma)$-quantile bound of order $\sigma^2L^dJ_\varepsilon$ ``omitting log factors'', and leave ``the question of deriving an instance-dependent lower bound in the stochastic setting'' to future work; \citet[Sect.~3.4.4]{gerchinovitz2025hdr} asks for an instance-dependent lower bound ``similar to those derived, e.g., by Garivier and Kaufmann (2021) for $\varepsilon$-BAI'', and \citet{bachoc2021} anticipated the role of this integral. \Cref{thm:REG,cor:REG} give a lower bound of this order for every $f$ with $\mathrm{Lip}(f)<L$ and every $\gamma<1/2$, below which they are informative (with $\gamma\le1/16$ and $\varepsilon<L/4$ in \cref{cor:REG}), in expectation and for quantiles, for all $(\varepsilon,\gamma)$-PAC algorithms; \cref{sec:chartime} identifies the exact constant as $\gamma\to0$. The prior on the location of the alternative is now $(\Delta+\kappa)^{-(d+2)}dy$, against the per-observation relative entropy $H_y(z)^2/(2\sigma^2)$ (\cref{lem:M1}(b)); the recommendation is handled as one additional point, which produces the subtracted terms.

\begin{remark}[With recommendation-adapted alternatives, the value criterion is instance dependent]\label{rem:wanner}
\Citet[Cor.~4.2]{wanner2025} consider, for the value criterion, alternatives $\mu'$ with $\max\mu-\max\mu'>\varepsilon$, obtain the instance-independent constant $\varepsilon^2$, and conclude that this choice ``does not properly reflect the optimization task and results in a strictly weaker, instance-independent lower bound''. Their conclusion is correct for that alternative set. This alternative set encodes the estimation of $\max\mu$ to accuracy $\varepsilon$ rather than the recommendation of an $\varepsilon$-optimal point; it contains constant shifts of $\mu$, which do not change which points are $\varepsilon$-optimal. For the recommendation task the relevant alternatives are those under which a recommendation that is $\varepsilon$-optimal for the instance is no longer $\varepsilon$-optimal, as in problems with multiple correct answers \citep{degenne2019}; the alternatives $g_y$, which raise the maximum elsewhere, are of this kind, and with them the bound is the instance-dependent $\sigma^2\log(1/\gamma)L^dJ_\varepsilon$.
\end{remark}

\subsection{The characteristic time}\label{sec:chartime}

For $\hat x\in\mathcal X$ and $b>0$ let $\mathrm{Alt}_b(\hat x):=\{g\in\mathcal G_L:\max g-g(\hat x)>b\}$ be the set of functions under which $\hat x$ is not $b$-optimal, and for a Borel probability measure $w$ on $\mathcal X$ let $\mathrm{KL}_w(f,g):=\int(f-g)^2\,dw/(2\sigma^2)$, the expected relative entropy of one observation taken at a point drawn from $w$. The \emph{characteristic time} $T^\ast_\varepsilon(f)$ is defined by
\[
\frac1{T^\ast_\varepsilon(f)}:=\sup_{\hat x:\,\Delta(\hat x)\le\varepsilon}\ \sup_w\ \inf_{g\in\mathrm{Alt}_\varepsilon(\hat x)}\mathrm{KL}_w(f,g),
\]
the middle supremum over all Borel probability measures on $\mathcal X$. It is the quantity of \citet{garivier2016} and \citet{degenne2019} for the problem whose arms are the points of $\mathcal X$, whose models are the functions in $\mathcal G_L$ and whose correct answers are the $\varepsilon$-optimal points: the learner chooses a recommendation and a sampling distribution, and nature an alternative under which the recommendation is wrong. $T^\ast_\varepsilon(f)$ is non-increasing in $\varepsilon$, and continuous (\cref{lem:rightcont}). In this subsection $\sigma>0$ and $0<\varepsilon<L/2$, so that every $\mathrm{Alt}_\varepsilon(\hat x)$ is non-empty; $\mathrm{Lip}(f)<L$ is assumed only where stated.

\begin{lemma}[Continuity in $\varepsilon$]\label{lem:rightcont}
Let $f\in\mathcal G_L$ and $\varepsilon\in(0,L/2)$.
\begin{enumerate}
\item[(a)] $\varepsilon\mapsto T^\ast_\varepsilon(f)$ is right-continuous on $(0,L/2)$.
\item[(b)] The left limit $T^\ast_{\varepsilon-}(f)$ satisfies $1/T^\ast_{\varepsilon-}(f)=\sup_{\hat x:\,\Delta(\hat x)\le\varepsilon}\sup_w\inf\{\mathrm{KL}_w(f,g):g\in\mathcal G_L,\ \max g-g(\hat x)\ge\varepsilon\}$, the value of the game with closed alternative sets.
\item[(c)] $T^\ast_{\varepsilon-}(f)=T^\ast_\varepsilon(f)$: the games with open and closed alternative sets have the same value, and $\varepsilon\mapsto T^\ast_\varepsilon(f)$ is continuous on $(0,L/2)$.
\end{enumerate}
\end{lemma}

The infimum over alternatives is upper semicontinuous in the recommendation and the sampling distribution, which range over compact sets, and it decreases as the threshold decreases to $\varepsilon$, so its supremum is right-continuous; for (b), limits of alternatives exist by the Arzel\`a--Ascoli theorem (\cref{app:game}). For (c), an alternative $g$ under which $\hat x$ is exactly $\varepsilon$-optimal is moved, at a cost $O(\delta)$ in sup norm, to one under which $\hat x$ is wrong: by lowering $g$ near $\hat x$ if a maximizer $y$ of $g$ is farther than $\varepsilon/L$ from $\hat x$, and otherwise by moving the peak by $\delta$ further away in a coordinate with $|y_i-\hat x_i|=\varepsilon/L$. This fails only if, in every such coordinate, the peak lies on the face of the cube beyond $\hat x$, which puts $\hat x_i$ at distance $\varepsilon/L$ from that face; the value of such a recommendation is at most the limit of the values of the recommendations moved by $\delta$ towards these faces, at which the two games agree (\cref{app:game}). The equality holds only after the supremum over recommendations: for $d=1$, $f(t)=-\min(Lt,\varepsilon)$, $\hat x=\varepsilon/L$ and the uniform sampling distribution, $f$ itself is a closed alternative, whereas every open alternative attains its maximum beyond $2\varepsilon/L$, where $f=f(\hat x)$, and has relative entropy at least $\varepsilon^3/(256L\sigma^2)$. For finitely many Gaussian arms, the characteristic time for $\varepsilon$-best-arm identification is that of best-arm identification for the instance in which an optimal arm is raised by $\varepsilon$ \citep{garivier2021}, \citep[Lemma~9]{jourdan2023}, from which continuity in $\varepsilon$ follows, and \citet[Lemma~11]{jourdan2023} compare two tolerances when the optimal arm is unique; recommendations blocked by a face have no analogue there. So the results below hold for every $\varepsilon\in(0,L/2)$; (a) and (b) alone would give them for all but countably many $\varepsilon$.

\begin{theorem}[Asymptotic lower bound]\label{thm:GKlb}
Let the noise be $N(0,\sigma^2)$, let $f\in\mathcal G_L$, and for each $\gamma\in(0,1)$ let $A_\gamma$ be an $(\varepsilon,\gamma)$-PAC algorithm, possibly randomized and designed for $f$. Then $\Prob_f\{\tau(A_\gamma)\le(1-\eta)T^\ast_\varepsilon(f)\log(1/\gamma)\}\to0$ as $\gamma\to0$ for every $\eta>0$, and
\[
\liminf_{\gamma\to0}\frac{\E_f\tau(A_\gamma)}{\log(1/\gamma)}\ \ge\ T^\ast_\varepsilon(f) .
\]
\end{theorem}

For finitely many arms and answers this is \citet[Thm.~1]{degenne2019}, and \citet[Thm.~2]{poiani2025} allow infinitely many answers with finitely many arms under a uniform continuity condition, by reducing the answers to finitely many cells. The proof of \cref{thm:GKlb} follows theirs; what is new in the statement, relative to these results, is a continuum of arms and a continuum of correct answers in a nonparametric model class, all $L$-Lipschitz functions, for the value criterion and for all algorithms. Independently, \citet[App.~B, Prop.~1]{breuer2026} prove a lower bound of this type for a compact set of arms and Gaussian noise, through a finite cover of the correct answers and Sion's minimax theorem, and apply it to convex functions in one dimension. A game lower bound with a continuum of arms, for the location criterion and sampling strategies with densities, is due to \citet[Thm.~4.1]{wanner2025}; \cref{app:compare} compares with it and with continuous arms under a linear structure. The sampling distributions form a compact set, so the minimax theorem of \citet{fan1953} still gives nature nearly optimal finitely supported mixed strategies (\cref{lem:game}), and the answers are reduced to finitely many cells through the Lipschitz margin between $\mathrm{Alt}_{\varepsilon'}$ and $\mathrm{Alt}_\varepsilon$ for $\varepsilon'>\varepsilon$, which takes the place of the continuity condition; the proof gives the right limit of $T^\ast_\varepsilon(f)$, which is $T^\ast_\varepsilon(f)$ by \cref{lem:rightcont}. The proofs of this subsection are in \cref{app:chartime}.

\begin{theorem}[Order of the characteristic time]\label{thm:Tstar}
Let $f\in\mathcal G_L$.
\begin{enumerate}
\item[(a)] $T^\ast_\varepsilon(f)\le C^\ast_d\,\sigma^2L^dJ_\varepsilon$, where $C^\ast_d:=2/c^\ast_d$ and $c^\ast_d:=2^{-d}d\int_0^1u^{d-1}(1-u)^2(2+u/2)^{-(d+2)}du$, so that $C^\ast_1\approx113.8$ and $C^\ast_2\approx1102$; this part does not need $\mathrm{Lip}(f)<L$.
\item[(b)] If $\lambda<1$, then $T^\ast_\varepsilon(f)\ge2\sigma^2\bigl(L^dJ_\varepsilon-2^d\varepsilon^{-2}\bigr)/K'_d(\lambda)$, which is informative when $L^dJ_\varepsilon>2^d\varepsilon^{-2}$, and $T^\ast_\varepsilon(f)\ge2\sigma^2L^dJ_\varepsilon/(K'_d(\lambda)+2^{d+2})$.
\end{enumerate}
\end{theorem}

In the non-parametric regime both players can use the same measure. For (b), nature draws the location $y$ of a max-type alternative $g_y$ from the prior $(\Delta(y)+\kappa)^{-(d+2)}dy$, restricted to $y$ away from the recommendation; by \cref{lem:M1}(b), every sampling point then yields expected relative entropy at most $K'_d(\lambda)/(2\sigma^2L^d\int(\Delta+\kappa)^{-(d+2)})$, whatever the sampling distribution. This is \cref{thm:REG} in the language of the game; the first bound of (b) gives the constant $2/K'_d(\lambda)$ in the non-parametric regime $L^dJ_\varepsilon\gg\varepsilon^{-2}$. In the parametric regime a single alternative is enough: if $\Delta(\hat x)\le\varepsilon$, the alternative $g_y$ with $L\|y-\hat x\|$ and $\kappa+\Delta(\hat x)$ slightly above $\varepsilon$ makes $\hat x$ wrong and stays within about $2\varepsilon$ of $f$, which gives $T^\ast_\varepsilon(f)\ge\sigma^2/(2\varepsilon^2)$ for every $f\in\mathcal G_L$ (\cref{lem:param}); the second bound of (b) combines the two. For (a), the learner recommends a maximizer $x^\ast$ and samples with density proportional to $(\Delta+\varepsilon)^{-(d+2)}$. If $g$ makes $x^\ast$ wrong and $y$ maximizes $g$, then $h:=g-f$ is $2L$-Lipschitz and $h(y)-h(x^\ast)>\Delta(y)+\varepsilon=:2a$, so $|h|>a$ at $y$ or at $x^\ast$, and $|h|$ stays above the tent $a-2L\|\cdot-z\|$ on a box of side $a/(2L)$ at that point. On the box the density is at least $(2a+L\|\cdot-z\|)^{-(d+2)}$ up to normalization, and the cancellation of \cref{lem:M1} appears again: volume, density and squared deviation multiply to a constant times $L^{-d}$, whatever $\Delta(y)$.

\begin{theorem}[An asymptotically optimal algorithm]\label{thm:GKub}
Let the noise be $\sigma^2$-sub-Gaussian. The algorithm $\mathcal A^{\mathrm{GK}}(\varepsilon,\gamma,L,\sigma,d)$ of \cref{app:GKub} is $(\varepsilon,\gamma)$-PAC for every $\gamma$ with $\log(1/\gamma)\ge e^e$, and for every $f\in\mathcal G_L$ and $\eta>0$
\[
\limsup_{\gamma\to0}\frac{\E_f\tau}{\log(1/\gamma)}\le T^\ast_\varepsilon(f),\qquad\Prob_f\bigl\{\tau>(1+\eta)T^\ast_\varepsilon(f)\log(1/\gamma)\bigr\}\to0 .
\]
\end{theorem}

$\mathcal A^{\mathrm{GK}}$ works on a grid of $m^d$ points with $m=\lceil\log(1/\gamma)^{1/(4d)}\rceil$. It samples every grid point $\lceil\log(1/\gamma)^{1/2}\rceil$ times, computes from the empirical means a recommendation and a sampling distribution that are nearly optimal in the game restricted to the grid, tracks this distribution, and stops when a generalized likelihood ratio statistic exceeds $\log(1/\gamma)$ plus lower-order terms, a threshold that is valid uniformly in time by a product of mixture martingales, as in \citet{kaufmann2021mix}. Rounds of doubling length, each starting with more exploration, protect against a bad first estimate. Grid, exploration and threshold correction cost $o(\log(1/\gamma))$. The plug-in step needs no continuity of the optimal sampling distribution, which may fail to be unique: the value of the game moves continuously with the empirical means, and the grid approximates the continuous game as $m\to\infty$.

\begin{corollary}[Exact asymptotic complexity]\label{cor:exact}
Let $f\in\mathcal G_L$ and let the noise be $N(0,\sigma^2)$. With the infimum over all $(\varepsilon,\gamma)$-PAC algorithms, which may depend on $f$,
\[
\lim_{\gamma\to0}\inf_A\frac{\E_f\tau}{\log(1/\gamma)}\ =\ T^\ast_\varepsilon(f).
\]
The limit exists for every $\varepsilon\in(0,L/2)$, and $\mathcal A^{\mathrm{GK}}$, which does not depend on $f$, attains it. If moreover $\lambda<1$, then
\[
\max\Bigl\{\frac{2\bigl(1-2^d\varepsilon^{-2}/(L^dJ_\varepsilon)\bigr)}{K'_d(\lambda)},\ \frac2{K'_d(\lambda)+2^{d+2}}\Bigr\}\ \le\ \frac{T^\ast_\varepsilon(f)}{\sigma^2L^dJ_\varepsilon}\ \le\ C^\ast_d .
\]
For $d=1$ and every $f\in\mathcal G_L$, including $\mathrm{Lip}(f)=L$, the same holds with $c_1$ of \cref{thm:Tstar1d} on the left.
\end{corollary}

\begin{remark}[What the characterization adds]\label{rem:exact}
\Cref{thm:REG} bounds, for each $\gamma$, every PAC algorithm by a quantity of the order of $\sigma^2\log(1/\gamma)L^dJ_\varepsilon$; \cref{cor:exact} identifies the constant as $\gamma\to0$. The optimal constant is the value $T^\ast_\varepsilon(f)$ of a game, and the integral determines it up to factors that depend only on $(d,\lambda)$; the strategies of both players that attain these factors are explicit, and the oracle sampling density is, up to such factors, $(\Delta+\varepsilon)^{-(d+2)}$: a density that depends on the function only, of the kind that \citet{garivier2021}, in their conclusion, hoped to exhibit for Lipschitz functions; here it is optimal up to such factors, and in the flat case of \cref{thm:exactconst} the learner attains the exact constant as $\varepsilon\to0$ once a point mass of vanishing weight is added at the recommendation. For $\mathrm{Lip}(f)<L$, for every $f$ when $d=1$ (with constants far apart, \cref{thm:Tstar1d}), and, as $\varepsilon\to0$, under a slope margin near the maximizers, this is the form of answer asked for by \citet[Sect.~3.4.4]{gerchinovitz2025hdr}, explicit up to the factors collected in \cref{tab:constants} and exact as $\varepsilon\to0$ in the flat case of \cref{thm:exactconst}, with \citet{garivier2021} for $\varepsilon$-best-arm identification in finite-armed bandits as the model. In the non-parametric regime the two constants of \cref{cor:exact} are $2/K'_d(\lambda)$ and $C^\ast_d$, for instance $3$ and $113.8$ for $d=1$ and $\lambda=0$, and in every regime the lower one is at least $2/(K'_d(\lambda)+2^{d+2})$; as $\varepsilon\to0$ the two sides meet when $f$ is flat at the scale of the alternatives (\cref{thm:exactconst}). At $\lambda=1$, \cref{thm:GKlb,thm:GKub} still hold and $T^\ast_\varepsilon(f)\le C^\ast_d\sigma^2L^dJ_\varepsilon$; $T^\ast_\varepsilon(f)$ is of the order of the integral in dimension one (\cref{thm:Tstar1d}), but not in general for $d\ge2$ (\cref{prop:Tstar2d}). The guarantee of $\mathcal A^{\mathrm{GK}}$ concerns the limit $\gamma\to0$ only: with the parameters of the proof, the plug-in margin alone requires $\log(1/\gamma)>(6/\varepsilon)^8$, so $\mathcal A^{\mathrm{GK}}$ is an existence result rather than a practical algorithm, and it reads $\varepsilon$. The algorithm of \cref{sec:noisy-ub} is non-asymptotic and does not read $\varepsilon$, but its constants are not sharp.
\end{remark}

\paragraph{The exact constant.}
The two constants of \cref{cor:exact} differ by a factor $38$ for $d=1$ and $\lambda=0$, and more in general. They meet in the limit $\varepsilon\to0$ when $f$ is flat at the scale of the alternatives. With $h_\varepsilon:=\Delta+\varepsilon$ and $\eta>0$, let
\[
S_{\eta,\varepsilon}:=\bigl\{z\in\mathcal X:\ \mathrm{dist}(z,\partial\mathcal X)<5h_\varepsilon(z)/L,\ \text{or }\Delta\text{ is not }\eta L\text{-Lipschitz on }\mathcal X\cap B(z,5h_\varepsilon(z)/L)\bigr\}
\]
be the set of points near which $f$ is steep or the boundary is close, and $J_\varepsilon(S):=\int_Sh_\varepsilon^{-(d+2)}$.

\begin{theorem}[Exact constant]\label{thm:exactconst}
Let $f\in\mathcal G_L$, with no condition on $\mathrm{Lip}(f)$. If $L^dJ_\varepsilon\varepsilon^2\to\infty$ and $J_\varepsilon(S_{\eta,\varepsilon})/J_\varepsilon\to0$ as $\varepsilon\to0$, for every $\eta\in(0,2/3]$, then
\[
\lim_{\varepsilon\to0}\frac{T^\ast_\varepsilon(f)}{\sigma^2L^dJ_\varepsilon}=\frac2{K'_d(0)}=\frac{(d+1)(d+2)}{2^d}.
\]
These conditions hold if $f$ is constant, and if $f$ is continuously differentiable on a neighbourhood of its set of maximizers and this set lies in the interior of $\mathcal X$. Under them and with noise $N(0,\sigma^2)$, \cref{cor:exact} gives
\[
\lim_{\varepsilon\to0}\ \liminf_{\gamma\to0}\ \frac{\inf_A\E_f\tau}{\sigma^2\log(1/\gamma)L^dJ_\varepsilon}=\lim_{\varepsilon\to0}\ \limsup_{\gamma\to0}\ \frac{\inf_A\E_f\tau}{\sigma^2\log(1/\gamma)L^dJ_\varepsilon}=\frac{(d+1)(d+2)}{2^d},
\]
with the infimum over all $(\varepsilon,\gamma)$-PAC algorithms.
\end{theorem}

So for smooth functions with interior maximizers the optimal asymptotic sample complexity is $(d+1)(d+2)2^{-d}\sigma^2\log(1/\gamma)L^d\int(\max f-f+\varepsilon)^{-(d+2)}$ to first order, the limit in $\gamma$ being taken first, with a constant that does not depend on $f$; it is $3$ for $d=1$ and $d=2$ and $5/2$ for $d=3$. The two conditions are sufficient, not necessary.

In the limit the strategies of \cref{thm:Tstar} are optimal, with one change for the learner. Nature draws $y$ from $(\Delta+\kappa)^{-(d+2)}dy$ restricted to the points near which $\Delta$ is $\eta L$-Lipschitz at the scale $(\Delta+\kappa)/L$; there the bound of \cref{lem:M1}(b) holds with $\eta$ in place of $\lambda$, which is why no condition on $\mathrm{Lip}(f)$ is needed. The learner recommends a maximizer $x^\ast$, puts mass of order $(L^dJ_\varepsilon\varepsilon^2)^{-1/2}$ at it, and samples otherwise with density proportional to $(\Delta+\varepsilon)^{-(d+2)}$, multiplied by a constant on $S_{\eta,\varepsilon}$. The point mass is what the box argument of \cref{thm:Tstar}(a) lacks: if $g(y)>g(x^\ast)+\varepsilon$ and $b:=f(x^\ast)-g(x^\ast)$, then $g\ge g(y)-L\|\cdot-y\|$ gives $(g-f)(z)>\Delta(z)+\varepsilon-b-L\|z-y\|$ for every $z$, so every alternative is at least, pointwise, a max-type alternative lowered by $b$, and the point mass makes a lowering at $x^\ast$ too expensive. In finite-armed best-arm identification the optimal allocation likewise gives positive weight to the recommended arm \citep[Prop.~6]{garivier2016}, \citep[Lemma~6]{jourdan2023}; here this weight tends to zero. For constant $f$ it is of order $(\varepsilon/L)^{d/2}$, the order $K^{-1/2}$ of the weight $1/(1+\sqrt{K-1})$ of the best of $K$ Gaussian arms with equal gaps \citep[Lemmas~7 and~8]{jourdan2023} when $K\asymp(L/\varepsilon)^d$. Where $\Delta$ varies little at the scale $(\Delta+\varepsilon)/L$, both players then face the same kernel $(\Delta(z)+\varepsilon-L\|z-y\|)_+^2$ against the same measure, and the value of the game is $K'_d(0)/(2\sigma^2L^dJ_\varepsilon)$.

The proof (\cref{app:exactconst}) gives explicit error terms, of order $(\varepsilon/L)^{\min(1,d/2)}$ for constant $f$, but with large constants: the learner's bound applies only once $L^dJ_\varepsilon\varepsilon^2$ exceeds $1.5\cdot10^6$ for $d=1$ and $1.35\cdot10^9$ for $d=2$, so \cref{thm:exactconst} is a statement about the limit, and the computations of \cref{sec:exp-theory} show the trend only. If $L^dJ_\varepsilon\varepsilon^2\to\infty$ and $J_\varepsilon(S_{\eta,\varepsilon})/J_\varepsilon\to0$ for one fixed $\eta$, so that $\Delta$ is $\eta L$-Lipschitz at the scale of the alternatives where $J_\varepsilon$ concentrates, the same proof gives $2/K'_d(\eta)$ and $2/K^\flat_d(\eta)$, with $K^\flat_d$ defined in \cref{app:exactconst}, as asymptotic lower and upper bounds for the ratio; for $d=1$ and $\eta=0.1$ and $0.5$ they are at least $2.77$ and $1.83$ and at most $3.11$ and $3.54$. Cones, whose slope does not vanish at the maximizer, are in the parametric regime, where the exact constant is a different question.

\paragraph{Dimension one without a slope condition.}
\Cref{thm:Tstar}(b), like \cref{thm:REG}, needs $\lambda<1$: at $\lambda=1$ the bound of \cref{lem:M1}(b) grows like $\log(L/\kappa)$, because a query at the bottom of a ramp of slope $L$ sees the max-type alternatives along the whole ramp at full strength. In dimension one this loss comes from the prior and can be removed; in higher dimension it cannot.

\begin{theorem}[Dimension one]\label{thm:Tstar1d}
Let $d=1$ and $f\in\mathcal G_L$, with no condition on $\mathrm{Lip}(f)$, and let $C_B:=1784$.
\begin{enumerate}
\item[(a)] If $\varepsilon<L/2$, then $T^\ast_\varepsilon(f)\ge\frac34\sigma^2\bigl(LJ_\varepsilon/C_B-2\varepsilon^{-2}\bigr)$, which is informative when $LJ_\varepsilon>2C_B\varepsilon^{-2}$, and $T^\ast_\varepsilon(f)\ge c_1\sigma^2LJ_\varepsilon$, where $c_1:=3/(16C_B)$.
\item[(b)] If $\gamma\le1/16$ and $\varepsilon<L/4$, every $(\varepsilon,\gamma)$-PAC algorithm satisfies $\E_f\tau\ge c_2\sigma^2\log(1/\gamma)LJ_\varepsilon$, where $c_2:=1/(54C_B)$, and $n_0\ge\sigma^2\log(1/\gamma)LJ_\varepsilon/(64C_B)$ if $\Prob_f\{\tau\le n_0\}\ge1-\gamma$.
\end{enumerate}
\end{theorem}

So in dimension one $T^\ast_\varepsilon(f)/(\sigma^2LJ_\varepsilon)$ lies between absolute constants for every $L$-Lipschitz $f$, and the characterization of \cref{cor:exact} needs no slope condition; the constants are far apart, $c_1\approx1.05\cdot10^{-4}$ against $C^\ast_1\approx113.8$, while the computed ratio on the cone with slope $L$ is close to $3$ (\cref{sec:exp-theory}). The proof (\cref{app:Tstar1d}) replaces the prior of \cref{thm:Tstar}(b) by $\mu_\kappa(dy):=m(y)(\Delta(y)+\kappa)^{-4}dy$, where $m(y)$ is the smallest value of $\Delta+\kappa$ on the points of $\mathcal X$ within distance $(\Delta(y)+\kappa)/L$ of $y$. If a query at $z$ sees the alternative $g_y$, the window of $y$ contains the rest of the ray from $z$ through $y$ up to the reach of $z$, so $m(y)$ is at most the smallest value of $\Delta+\kappa$ further along the ray. Along the ray, the integrand is therefore at most this running minimum divided by the square of $(g_y-f)(z)$ as long as the latter is larger, and the square of $(g_y-f)(z)$ divided by the cube of the running minimum afterwards; on each side of $z$ the two pieces contribute at most $1/L$ and $1/(3L)$, which removes the logarithm, and the resulting bound $8/(3L)$ is attained in the limit (\cref{lem:vis1d}). A covering argument over dyadic levels shows that $\mu_\kappa$ keeps a fraction $1/C_B$ of $J_\kappa$. This fraction, and with it $c_1\approx1.05\cdot10^{-4}$ and $c_2$, is far from sharp: on a cone it tends to $2/3$. Without noise the slope condition cannot be dropped from the bound without a logarithm even in dimension one, although the bound of \citet[Prop.~2]{bachoc2021}, which has a logarithmic factor, holds for every $f$: for $f=-L|x-x_0|$ with $x_0\in(0,1)$, Piyavskii's algorithm started at $0$ and $1$ certifies exactly with its third evaluation, at $x_0$, while $LI_\varepsilon=\log(1+Lx_0/\varepsilon)+\log(1+L(1-x_0)/\varepsilon)$ grows like $2\log(L/\varepsilon)$.

\begin{proposition}[Higher dimension]\label{prop:Tstar2d}
Let $d\ge2$, $c:=(1/2,\dots,1/2)$, $f:=L\|\cdot-c\|$ and $0<\varepsilon\le L/4$. Then $\sigma^2\varepsilon^{-2}/2\le T^\ast_\varepsilon(f)\le16\sigma^2\varepsilon^{-2}$ and $L^dJ_\varepsilon\ge2^{-d}L^{d-1}\varepsilon^{-(d+1)}$, so that $T^\ast_\varepsilon(f)/(\sigma^2L^dJ_\varepsilon)\le2^{d+4}(\varepsilon/L)^{d-1}$.
\end{proposition}

Sampling at the centre and at a maximizer rules out every alternative, because an alternative that raises the maximum anywhere on the boundary must raise the value at the centre as well; this is the example $L\|x\|$ of \citet[Prop.~3]{bachoc2021} with noise. So for $d\ge2$ the characteristic time of this $f$ has the parametric order $\sigma^2\varepsilon^{-2}$, the integral is not the characteristic time without a slope condition, and the condition $\lambda<1$ in \cref{thm:Tstar}(b) cannot be removed.

\begin{proposition}[A slope margin near the maximizers suffices]\label{prop:localnoisy}
Let $f\in\mathcal G_L$, with no condition on $\mathrm{Lip}(f)$, and let $\delta_0$ and $\lambda_0$ be as in \cref{thm:local}. Let $\varepsilon<\min\{(1-\lambda_0)\delta_0,L/2\}$, $\delta_1:=((1-\lambda_0)\delta_0-\varepsilon)/(2-\lambda_0)$ and $J^{\mathrm{loc}}_\varepsilon:=\int_{\{\Delta<\delta_1\}}(\Delta+\varepsilon)^{-(d+2)}$. Then
\[
T^\ast_\varepsilon(f)\ \ge\ \frac{2\sigma^2L^dJ^{\mathrm{loc}}_\varepsilon}{K'_d(\lambda_0)+2^{d+2}},\qquad\frac{J^{\mathrm{loc}}_\varepsilon}{J_\varepsilon}\ \ge\ 1-\frac{2^{d+2}L^d\varepsilon^2}{\delta_1^{d+2}} .
\]
If moreover $\varepsilon<L/4$ and $\gamma\le1/16$, every $(\varepsilon,\gamma)$-PAC algorithm satisfies
\[
\E_f\tau\ \ge\ \frac{\sigma^2\log(1/\gamma)L^dJ^{\mathrm{loc}}_\varepsilon}{K'_d(\lambda_0)+2^{d+5}},\qquad\Prob_f\{\tau\le n_0\}\ge1-\gamma\ \Longrightarrow\ n_0\ \ge\ \frac{\sigma^2\log(1/\gamma)L^dJ^{\mathrm{loc}}_\varepsilon}{K'_d(\lambda_0)+2^{d+5}} .
\]
\end{proposition}

So $J^{\mathrm{loc}}_\varepsilon/J_\varepsilon\to1$ as $\varepsilon\to0$, and \cref{thm:Tstar}(a) needs no slope condition. If $f$ has a slope margin $\lambda_0<1$ near its maximizers in the sense of \cref{thm:local}, then $T^\ast_\varepsilon(f)\asymp\sigma^2L^dJ_\varepsilon$ as $\varepsilon\to0$, with constants depending only on $(d,\lambda_0)$, in every dimension and whatever $\mathrm{Lip}(f)$; in \cref{prop:Tstar2d} the slope at the maximizers is $L$. As in \cref{thm:local}, what matters is the slope near the maximizers rather than the global ratio $\mathrm{Lip}(f)/L$. If $\lambda<1$, the hypothesis holds with $\lambda_0=\lambda$ and every $\delta_0$, and $J^{\mathrm{loc}}_\varepsilon=J_\varepsilon$ once $\delta_1>L$; so \cref{prop:localnoisy} contains the second bound of \cref{thm:Tstar}(b) and \cref{cor:REG}, and extends them to $\mathrm{Lip}(f)=L$ at the price of replacing $J_\varepsilon$ by $J^{\mathrm{loc}}_\varepsilon$. The proof (\cref{app:localnoisy}) restricts the priors of \cref{thm:Tstar}(b) and \cref{thm:REG} to $\{\Delta<\delta_1\}$, where \cref{lem:segment} gives the bound of \cref{lem:M1}(b) with $\lambda_0$ in place of $\lambda$.

\section{Noisy certification at each confidence level}\label{sec:fixedconf}

\subsection{Two devices for optimistic tree search}\label{sec:devices}

The algorithm of \cref{sec:noisy-ub}, like the calibration procedure of the companion paper \citep{companionSBI}, is an optimistic tree search over dyadic cells: depth-$h$ cells are the dyadic cubes of side $2^{-h}$ in $[0,1]^d$, with sup-norm radius $r_h:=2^{-h-1}$; a cell is evaluated from fresh observations at its centre; the active cells partition the domain; and the active cell with the largest optimistic index is split into its $2^d$ children, which are evaluated. Its analysis rests on two devices.

\paragraph{Path union.}
Fix a point $x^\ast$, for instance a maximizer, and let $v_0\supset v_1\supset\cdots$ be the dyadic cells containing it. At every time the active cell containing $x^\ast$ is one of the $v_h$, and this path is determined by the geometry, not by the observations. So if the index of $v_h$ is valid with probability at least $1-\beta_h$, the index of the active cell containing $x^\ast$ is valid at all times with probability at least $1-\sum_h\beta_h$, and so is a running optimum of the indices. Confidence can therefore be allotted to depths, $\beta_h\propto\gamma(h+1)^{-2}$, rather than to cells, $\gamma2^{-dh}(h+1)^{-2}$ as in \citet{demontbrun2024}. Following the cells that contain a maximizer is a standard step in the analysis of optimistic tree search \citep{bubeck2011,valko2013}; here this is combined with validations, so that a union bound over depths suffices for a certificate that is valid at all times. Together with the validations of \cref{sec:noisy-ub}, this reduces the term $d\log(L/\varepsilon)$ in the confidence level to $O(\log\log(L/\varepsilon))$.

\paragraph{Expected cost of far subtrees.}
Without a union over cells, a cell far from optimal may receive an overoptimistic index, and its subtree may then be explored. The near-optimal cells are charged deterministically, and the far subtrees in expectation; Markov's inequality is applied to the far part only.

\begin{lemma}[Far subtrees]\label{lem:far}
Let $h_0\ge0$, let $n_h>0$ for $h\ge h_0$, and let the cost of a cell $v$ be $c(v):=2^dn_{h(v)+1}$. Let $\mathcal N$ be a set of cells of depth at least $h_0$ that contains the parent of each of its cells of depth larger than $h_0$, and such that no child of a cell outside $\mathcal N$ is in $\mathcal N$. Let each cell $v\notin\mathcal N$ of depth at least $h_0$ carry an event $\mathrm{Pass}_v$, these events being independent, with $\Prob(\mathrm{Pass}_v)\le q$. The \emph{far root} of such a cell is the shallowest cell outside $\mathcal N$ among the cell and its ancestors of depth at least $h_0$, and the cell is \emph{reached} if $\mathrm{Pass}_u$ holds for every cell $u$ on the path from its far root to it. Let $\mathcal R$ be the set of far roots.
\begin{enumerate}
\item[(a)] If $n_{h+1}\le8n_h$ for all $h\ge h_0$ and $x:=8\cdot2^dq<1$, then $\E\sum_{v\text{ reached}}c(v)\le\frac q{1-x}\sum_{u\in\mathcal R}c(u)$.
\item[(b)] Under the same condition, $\sum_{u\in\mathcal R}c(u)\le8\cdot2^d\bigl[\iota\,2^{dh_0}n_{h_0}+\sum_{v\in\mathcal N}c(v)\bigr]$, where $\iota=1$ if some cell of depth $h_0$ is outside $\mathcal N$ and $\iota=0$ otherwise. Hence $\E\sum_{v\text{ reached}}c(v)\le\frac x{1-x}\bigl[\iota\,2^{dh_0}n_{h_0}+\sum_{v\in\mathcal N}c(v)\bigr]$.
\end{enumerate}
\end{lemma}

The proof is in \cref{app:far}. In the proof of \cref{thm:noisyUB} a far cell passes only if a statistic that is valid at a level proportional to $\gamma$ is badly wrong, so $q$ is proportional to $\gamma$, and the far subtrees cost a $\gamma$-fraction of the near-optimal cells; the term with $\iota$ is needed when the search does not start at the root, as for calibration in the companion paper.

\subsection{An anytime algorithm}\label{sec:noisy-ub}

The algorithm combines the two devices of \cref{sec:devices} with a validation of the recommendation. The recommendation is validated with fresh samples whose accuracy is tied to the scale of the cell, and the confidence of the validations is allotted to the pairs (depth, attempt at that depth), not to cells. The algorithm does not use $\varepsilon$.

\paragraph{Algorithm $\mathcal A^\infty(L,\sigma,\gamma,d)$, $\gamma\le1/8$.}
Cells are as in \cref{sec:devices}, with centres $x_v$; the root has depth $0$. Let
\[
\beta_h:=\frac{3\gamma}{\pi^2(h+1)^2},\qquad\ell_h:=\log\frac1{\beta_h},\qquad a_\infty:=\Bigl(1+\frac{(d+8)\log2}{\ell_0}\Bigr)^{1/2},\qquad C_\xi:=a_\infty+4,
\]
$n_h:=\max\{1,\lceil2\sigma^2\ell_h/(Lr_h)^2\rceil\}$, $w_h:=\sigma(2\ell_h/n_h)^{1/2}\le Lr_h$, and $\mathrm{UCB}_v:=\bar y_v+w_{h(v)}+Lr_{h(v)}$, where $\bar y_v$ is the mean of $n_{h(v)}$ fresh observations at $x_v$. For the $j$-th validation attempt at depth $h$ let $\gamma_{h,j}:=6\beta_h/(\pi^2j^2)$ and $m_{h,j}:=\max\{1,\lceil2\sigma^2(\log(1/\gamma_{h,j})+(d+10)\log2)/(Lr_h)^2\rceil\}$; then $\sum_h\beta_h=\sum_{h,j}\gamma_{h,j}=\gamma/2$. The algorithm keeps the deepest depth $j^\ast$ at which a validation has succeeded ($j^\ast=-1$ initially), a counter $J_h$ of attempts at each depth, and the recorded lower confidence bounds.
\begin{enumerate}
\item Evaluate the root; output $\xi:=L$ and an arbitrary recommendation.
\item Repeat: let $v$ be the active cell with the largest $\mathrm{UCB}$ (ties broken lexicographically), $M:=\mathrm{UCB}_v$ and $h:=h(v)$.
\begin{enumerate}
\item \emph{Validate} if $h>j^\ast$: increase $J_h$ by one, take $m_{h,J_h}$ fresh observations at $x_v$ with mean $\hat\mu$, and record $\mathrm{LCB}_v:=\hat\mu-Lr_h$; the attempt \emph{succeeds} if $M-\mathrm{LCB}_v\le C_\xi Lr_h$, and then $j^\ast:=h$.
\item \emph{Update the output}: if $M-\mathrm{LCB}^\ast<\xi$, where $\mathrm{LCB}^\ast$ is the largest recorded lower confidence bound, set $\xi:=M-\mathrm{LCB}^\ast$ and recommend the centre of the corresponding cell.
\item \emph{Split} $v$ and evaluate its $2^d$ children.
\end{enumerate}
\end{enumerate}
Since $\mathcal X$ has diameter $1$, $\xi=L$ is a valid certificate for every $g\in\mathcal G_L$. Every cell is validated at most once, because it is split in the round in which it is validated. The algorithm of \citet{demontbrun2024} allots $\gamma/((h+1)(h+2)2^{dh})$ to each cell of depth $h$; here no union over cells is taken.

\begin{theorem}[Anytime noisy upper bound]\label{thm:noisyUB}
Let $\gamma\le1/8$ and $\sigma\ge0$.
\begin{enumerate}
\item[(a)] For every $g\in\mathcal G_L$, $\Prob_g\{\xi_t\ge\max g-g(\hat x_t)\ \forall t\}\ge1-\frac\gamma2(1+2^{-(d+10)})$; in particular $\mathcal A^\infty$ is $\gamma$-certified.
\item[(b)] There is $C^\infty_d$, depending only on $d$ and not on $\gamma\in(0,1/8]$, $L$, $\sigma$, $f$ or $\varepsilon$, such that for every $f\in\mathcal G_L$ and every $\varepsilon\in(0,L)$
\[
\Prob_f\bigl\{\xi_t\ge f^\ast-f(\hat x_t)\ \forall t,\ \text{and}\ \tau_\varepsilon\le B_\infty(\varepsilon)\bigr\}\ge1-0.63\gamma,\qquad
B_\infty(\varepsilon):=C^\infty_d\bigl[\sigma^2\ell_{h_\varepsilon}L^dJ_\varepsilon+L^dI_\varepsilon\bigr],
\]
where we also write $B_\infty(\varepsilon;\gamma)$ to show the dependence on $\gamma$, $h_\varepsilon:=\min\{h:C_\xi Lr_h\le\varepsilon\}$, so that $h_\varepsilon+1<\log_2(2C_\xi L/\varepsilon)$ and $\ell_{h_\varepsilon}=\log(1/\gamma)+2\log(h_\varepsilon+1)+\log(\pi^2/3)$.
\end{enumerate}
\end{theorem}

The upper bound does not need $\mathrm{Lip}(f)<L$. The proof (\cref{app:noisyUB}) fixes $\varepsilon$ and works with the depth $h_\varepsilon$, which is a quantity of the analysis only. On the validity event of the path of a maximizer, every cell split before $\tau_\varepsilon$ belongs to a random set of passing cells: a cell deeper than $h_\varepsilon$ is split only after a failed validation, since a success there would give $\xi\le C_\xi Lr_h\le\varepsilon$. The near-optimal cells are charged deterministically, which produces the integrals; far cells pass with probability at most $\gamma2^{-(d+8)}$, so the far subtrees cost at most $\gamma/16$ times the near-optimal part in expectation (\cref{lem:far}). Failed validations at depth $h$ occur on cells whose own estimate is inaccurate, an event of probability of order $\beta_h\propto\gamma(h+1)^{-2}$; the attempt counter enters the sample size of an attempt only through $\log j\le dh\log2$, and $dh(h+1)^{-2}\le d/4$, so the logarithm of the number of cells is absorbed at every depth.

\begin{corollary}[Instance-dependent characterization]\label{cor:noisychar}
For an $(\varepsilon,\gamma)$-PAC algorithm $A$ let
\[
n_\gamma(A,f,\varepsilon):=\min\{n_0:\Prob_f\{\tau\le n_0\}\ge1-\gamma\},\qquad n^\ast_\gamma(f,\varepsilon):=\inf_An_\gamma(A,f,\varepsilon),
\]
the infimum over all such algorithms, which may be randomized and may depend on $f$ and $\varepsilon$. If $\lambda<1$, $\gamma\le1/16$ and $\varepsilon<L/4$, then
\begin{gather*}
c_d(\lambda)\Bigl[\sigma^2\log\frac1\gamma\,L^dJ_\varepsilon+L^dI_\varepsilon\Bigr]\le n^\ast_\gamma(f,\varepsilon)+1,\\
n^\ast_\gamma(f,\varepsilon)\le n_\gamma(\mathcal A^\infty,f,\varepsilon)\le C^\infty_d\Bigl[\sigma^2\Bigl(\log\frac1\gamma+2\log\log_2\frac{2C_\xi L}{\varepsilon}+1.2\Bigr)L^dJ_\varepsilon+L^dI_\varepsilon\Bigr],
\end{gather*}
with $c_d(\lambda):=\frac12\min\{\frac7{8K_d(\lambda)},\frac1{K'_d(\lambda)+2^{d+5}}\}$; the upper bound holds for the joint event of \cref{thm:noisyUB}(b). The same algorithm $\mathcal A^\infty$, which does not depend on $f$ or $\varepsilon$, attains the upper bound for every $\varepsilon$.
\end{corollary}

\begin{remark}[What \cref{thm:noisyUB,cor:noisychar} do and do not say]\label{rem:noisychar}
For fixed $\lambda<1$ the two sides differ by a factor depending only on $(d,\lambda)$ and by an additive $O(\log\log(L/\varepsilon))$ in the logarithmic factor of the $\sigma^2$ term; the matching is for each $\varepsilon$ separately, with the lower bound valid even for algorithms designed for $f$ and $\varepsilon$. \Cref{thm:noisyUB}(b) has the form of \citet[Prop.~4.1]{demontbrun2024}, whose algorithm does not read $\varepsilon$ either; ours has the smaller logarithmic factor, theirs, by its proof, a single complexity event for all $\varepsilon$, so the two results are not comparable (\cref{app:compare}). \Cref{thm:noisyUB} is restricted to the cube with the sup norm, single fidelity, sub-Gaussian noise and $\gamma\le1/8$; the constants grow exponentially in $d$, so ``up to constants'' is a statement for $\varepsilon\to0$ at fixed $d$; the constants are far from sharp; \cref{cor:expect} below gives the same bounds for the expectation, for a version with parallel restarts. In finite-armed best-arm identification a $\log\log$ term can be necessary \citep{jamieson2014}, exponential-gap elimination \citep{karnin2013} similarly removes the logarithm of the number of arms, and for Gaussian arms, averaged over permutations of the arms, the optimal complexity is $H(\log(1/\gamma)+\mathrm{Ent})$ up to an additive two-arm term \citep{aronow2026,yao2026}, where $H$ is the sum of the inverse squared gaps and $\mathrm{Ent}$ is the entropy of the shares of the dyadic gap groups in $H$, at most the logarithm of the number of groups; with gaps between $\varepsilon$ and $L$ this is of order $\log\log(L/\varepsilon)$. Whether the $\log\log(L/\varepsilon)$ term is necessary here, where the arms are not exchangeable, is open.
\end{remark}

\paragraph{Expectation.}
\Cref{thm:noisyUB} bounds a quantile; on the complementary event the number of evaluations of $\mathcal A^\infty$ has no deterministic bound. The standard device of parallel restarts removes this. Run copies $k=1,2,\dots$ of $\mathcal A^\infty$ with confidence levels $\gamma_k:=\gamma2^{-k}$ on disjoint sets of observations: the $t$-th observation goes to copy $1+v_2(t)$, where $v_2(t)$ is the exponent of $2$ in $t$, so that copy $k$ receives the observations whose index is an odd multiple of $2^{k-1}$, its $m$-th one at time $(2m-1)2^{k-1}\le2^km$. A copy that has not started outputs $\xi=L$ and an arbitrary recommendation, and at each time the algorithm outputs the recommendation and certificate of the copy with the smallest current certificate. Call this algorithm $\mathcal A^\infty_\parallel$; it does not read $\varepsilon$ either.

\begin{corollary}[Expected sample complexity]\label{cor:expect}
Let $\gamma\le1/8$, and let the noise be i.i.d.\ and $\sigma^2$-sub-Gaussian (the independence of the observations makes the copies independent).
\begin{enumerate}
\item[(a)] $\mathcal A^\infty_\parallel$ is $\gamma$-certified, and for every $f\in\mathcal G_L$ and $\varepsilon\in(0,L)$, $\E_f\tau_\varepsilon\le2.66\,B_\infty(\varepsilon)$, with $B_\infty(\varepsilon)$ as in \cref{thm:noisyUB}(b).
\item[(b)] If $\lambda<1$, $\gamma\le1/16$ and $\varepsilon<L/4$, every $(\varepsilon,\gamma)$-PAC algorithm, possibly designed for $f$ and $\varepsilon$, satisfies
\[
\E_f\tau+1\ \ge\ c'_d(\lambda)\Bigl[\sigma^2\log\frac1\gamma\,L^dJ_\varepsilon+L^dI_\varepsilon\Bigr],\qquad c'_d(\lambda):=\frac12\min\Bigl\{\frac{15}{16K_d(\lambda)},\frac1{K'_d(\lambda)+2^{d+5}}\Bigr\}.
\]
\end{enumerate}
\end{corollary}

So the expected sample complexity, which \citet[Sect.~3.4.4]{gerchinovitz2025hdr} expects to be ``a reasonably simple exercise'' from the quantile bound, is determined for every $\gamma\le1/16$ up to factors depending on $(d,\lambda)$ and an additive $O(\log\log(L/\varepsilon))$ in the logarithmic factor, by an algorithm that does not read $\varepsilon$. The proof is in \cref{app:expect}.

\section{Numerical illustration}\label{sec:exp-theory}

We report two experiments on certified optimization, a comparison of the anytime algorithm with the algorithm of \citet{demontbrun2024} and a computation of the characteristic time, with two-sided bounds for the continuous game at smaller $\varepsilon$, followed by a check of the covering constant on the instances of \cref{thm:exact}.

\begin{figure}[t]
\centering
\includegraphics[width=0.9\textwidth]{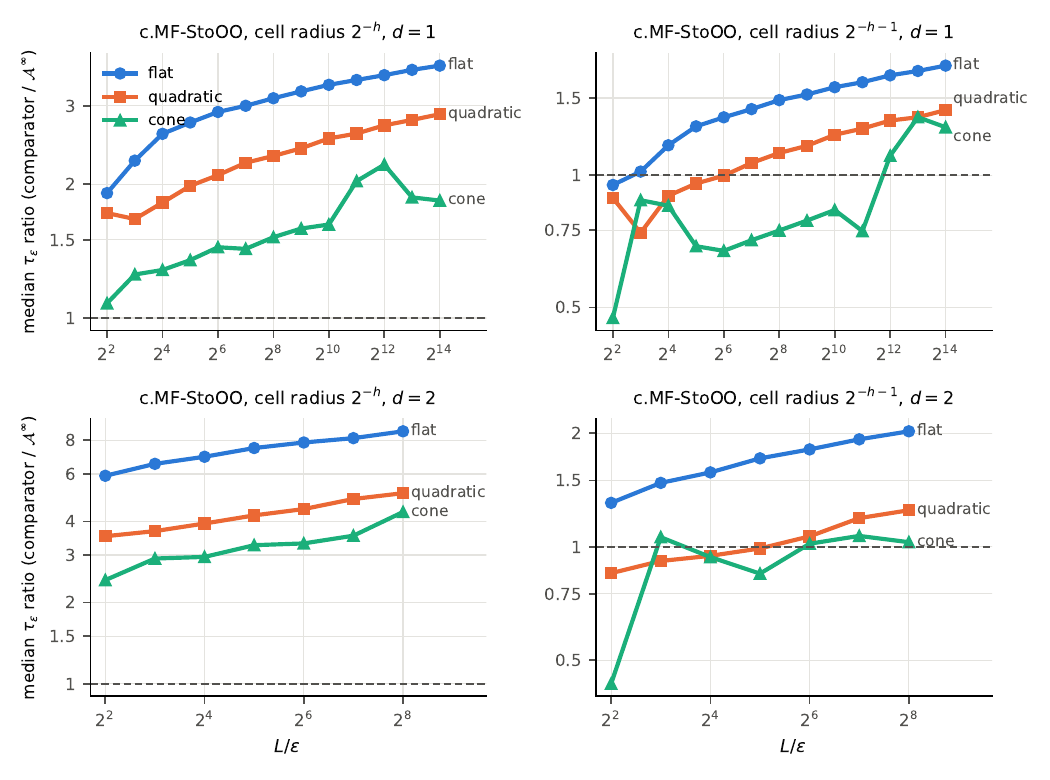}
\caption{Ratio of the median of $\tau_\varepsilon$ of c.MF-StoOO to that of $\mathcal A^\infty$ ($L=\sigma=1$, $\gamma=0.05$). Left: cell radius $2^{-h}$, as published; right: radius $2^{-h-1}$, as in $\mathcal A^\infty$. Top: $d=1$, $200$ replications; bottom: $d=2$, $40$ replications. Values above the dashed line favour $\mathcal A^\infty$. Code: see the code availability statement.}
\label{fig:anytime}
\end{figure}

\paragraph{The anytime algorithm.}
In short: against the same cell radius, the depth-wise allocation saves up to a factor $2$ at fine accuracy on flat and quadratic instances, as the removal of $d\log(L/\varepsilon)$ predicts, and brings no consistent gain on a cone. We compare $\mathcal A^\infty$ with the single-fidelity c.MF-StoOO of \citet[Alg.~4.1]{demontbrun2024} on $[0,1]^d$ with $L=\sigma=1$, $\gamma=0.05$ and Gaussian noise, on a flat instance ($f\equiv0$), a quadratic one ($f=-\frac12(x-x_0)^2$ in $d=1$ and $f=-0.35\|x-x_0\|_2^2$ in $d=2$) and a cone ($\Delta=\frac12\|x-x_0\|$), with $200$ replications in $d=1$ and $40$ in $d=2$; each run is anytime and records $\tau_\varepsilon$ for $\varepsilon=2^{-2},\dots,2^{-14}$ ($d=1$) and $2^{-2},\dots,2^{-8}$ ($d=2$). We run c.MF-StoOO as published, with cell diameter $R\delta^h=2^{-h}$, and with the centre radius $2^{-h-1}$ that $\mathcal A^\infty$ uses; apart from the validation step of $\mathcal A^\infty$, the remaining difference between the second version and $\mathcal A^\infty$ is the allocation of confidence to cells rather than to depths. \Cref{fig:anytime} shows the ratio of the median values of $\tau_\varepsilon$. Against the version with the same radius, the ratio increases with $\log(L/\varepsilon)$ on the flat and quadratic instances (for the quadratic instance in $d=1$, from $\varepsilon=2^{-3}$ on), as the term $d\log(L/\varepsilon)$ in the confidence level predicts, reaching $1.78$ (flat) and $1.41$ (quadratic) at $\varepsilon=2^{-14}$ in $d=1$, and $2.02$ and $1.25$ at $\varepsilon=2^{-8}$ in $d=2$; at coarse accuracy the validations make $\mathcal A^\infty$ up to $1.36$ times more expensive on these instances. On the cone, whose cost is concentrated on few cells, the ratio stays between $0.43$ and $1.36$: $\mathcal A^\infty$ is up to $2.3$ times more expensive at $\varepsilon=2^{-2}$, and the depth-wise allocation brings no consistent gain at these accuracies. Against the published version, $\mathcal A^\infty$ uses fewer samples at every accuracy, by factors between $1.07$ and $3.70$ in $d=1$ and between $2.42$ and $8.64$ in $d=2$, part of which is the factor $2$ in the radius. The ratios of the $0.9$-quantiles differ from those of the medians by at most $17\%$ on the flat and quadratic instances and $35\%$ on the cone. None of the $720$ runs of $\mathcal A^\infty$ produced an invalid certificate; the same-radius version of c.MF-StoOO produced one in $200$ runs on the flat instance in $d=1$.

\paragraph{The characteristic time.}
In short: on six one-dimensional instances $T^\ast_\varepsilon(f)/(\sigma^2LJ_\varepsilon)$ lies between $2.85$ and $5.41$; it decreases towards the limit $3$ of \cref{thm:exactconst} as $\varepsilon$ decreases on the flat instance, and from $\varepsilon=2^{-3}$ on the quadratic one. In $d=1$ we compute $T^\ast_\varepsilon(f)$ for the game restricted to a grid of $240$ points, in which the alternatives are $L$-Lipschitz on the grid and the recommendation ranges over all $\varepsilon$-optimal grid points. For a fixed recommendation $\hat x$ and location $y$ of the maximum of the alternative, nature's best response is the projection of $f$ onto the band between $f(y)+a-L|\cdot-y|$ and $f(\hat x)-b+L|\cdot-\hat x|$ with $a,b\ge0$ and $a+b=\varepsilon+f(\hat x)-f(y)$, a one-parameter convex problem: a feasible alternative lies in such a band and can be replaced by the projection without increasing $|g-f|$, and $a$ and $b$ can be taken non-negative with sum $\varepsilon+f(\hat x)-f(y)$, because $f(y)-L|\cdot-y|\le f\le f(\hat x)+L|\cdot-\hat x|$ and a smaller sum widens the band. On small grids this reduction agrees with a general quadratic program to relative accuracy below $10^{-6}$. For each recommendation the value is bracketed by a double-oracle method: the lower end is a best response over all $y$ to a fixed sampling distribution, and the upper end the value of a game with finitely many alternatives. The maximum over recommendations is certified by solving every recommendation whose upper end exceeds the best lower end, so the intervals contain the grid value; their relative width is at most $3.0\%$. The grid game uses the closed alternative set $\max g-g(\hat x)\ge\varepsilon$, which in the continuous game gives the same value as the open one (\cref{lem:rightcont}); on this grid, for $\varepsilon\ge2^{-4}$, some points lie at distance exactly $\varepsilon/L$ from a recommendation, and excluding them lowers the entries by at most $6.4\%$. Halving the grid changes the entries by at most $7.1\%$ for $\varepsilon\ge2^{-4}$, and by at most $3.5\%$ when these points are excluded on both grids (the coarser grid is too coarse for $\varepsilon=2^{-5}$). \Cref{tab:chartime} gives the ratio of the grid value to $\sigma^2LJ_\varepsilon$, with $J_\varepsilon$ computed for $f$ on $[0,1]$, on six instances with $L=\sigma=1$. The ratio lies between $2.85$ and $5.41$. When $x_0$ is not a grid point, the grid maximum is below $\max f$; with the grid maximum in $J_\varepsilon$ the ratios would be lower by at most $7.9\%$, and the range would be $[2.63,5.41]$. On the flat instance the best recommendation is at distance about $\varepsilon$ from the boundary, not an arbitrary maximizer; there, and on the quadratic instance, the regime is non-parametric, and the first bound of \cref{thm:Tstar}(b) gives $2.81$ and $1.18$ at $\varepsilon=2^{-5}$, within factors $1.49$ and $3.9$ of the computed values, and tends to $2/K'_1(\lambda)$, equal to $3$ and $1.51$. On the cones and the two-peak instance $LJ_\varepsilon\varepsilon^2$ is at most $2.17$, near or below the value $2$ at which that bound becomes positive, so that bound is negligible or void, and the bound $1/(2LJ_\varepsilon\varepsilon^2)$ of \cref{lem:param}(a) is the larger one. Over all instances and values of $\varepsilon$, the largest of the lower bounds of \cref{thm:Tstar}(b), \cref{thm:Tstar1d} and \cref{lem:param}(a) is within a factor $20.4$ of the computed value, and within a factor $6.0$ on the cone with slope $L$. Against the grid value, recommending a maximizer and sampling with density proportional to $(\Delta+\varepsilon)^{-3}$ loses a factor between $2.04$ and $4.28$, and the max-type prior with $\kappa\downarrow\varepsilon$ a factor between $1.49$ and $13.41$. The flat and quadratic instances satisfy the conditions of \cref{thm:exactconst}, whose limit is $3$ for both. On them, a version of the learner's strategy of \cref{thm:exactconst}, with a point mass at a grid maximizer (the leftmost grid point for the flat instance) whose weight is chosen from a geometric grid, and the density doubled within distance $(\Delta+\varepsilon)/L$ of the boundary, gives between $1.08$ and $1.97$ times the lower end of the certified interval, decreasing as $\varepsilon$ decreases; in the game on a grid of $960$ points it gives at most $3.70\sigma^2LJ_\varepsilon$ for the flat instance at $\varepsilon=2^{-7}$, a value for the grid game only; bounds for the continuous game are given in the next paragraph. The largest losses of the prior are on the cone with slope $L$, where $K'_1(\lambda)=\infty$ and the loss grows as $\varepsilon$ decreases, while $T^\ast_\varepsilon(f)$ itself stays near $3\sigma^2LJ_\varepsilon$: in this example the integral still has the right order at $\lambda=1$, consistent with \cref{thm:Tstar1d}, whose constant is however far below the computed ratio.

\begin{table}[t]
\centering
\small
\begin{tabular}{@{}lcccc@{}}
\toprule
instance & $\varepsilon=2^{-2}$ & $\varepsilon=2^{-3}$ & $\varepsilon=2^{-4}$ & $\varepsilon=2^{-5}$\\
\midrule
flat & 5.39--5.41 & 5.12--5.14 & 4.64--4.65 & 4.16--4.18\\
quadratic & 4.80--4.82 & 4.84--4.87 & 4.71--4.80 & 4.47--4.59\\
cone, slope $0.5$ & 4.35--4.37 & 4.14--4.18 & 4.03--4.12 & 3.85--3.95\\
cone, slope $0.9$ & 3.50--3.52 & 3.28--3.31 & 3.23--3.33 & 3.07--3.15\\
cone, slope $1$ & 3.33--3.34 & 3.08--3.09 & 3.01--3.02 & 2.85--2.86\\
two peaks, slope $0.6$ & 5.20--5.22 & 4.78--4.81 & 4.20--4.23 & 3.78--3.85\\
\bottomrule
\end{tabular}

\caption{Certified intervals for the ratio of the grid value $T^\ast_\varepsilon(f)$ to $\sigma^2LJ_\varepsilon$ in $d=1$ ($L=\sigma=1$, grid of $240$ points, maximum over all $\varepsilon$-optimal recommendations). The instances are $f\equiv0$, $f=-\frac12(x-x_0)^2$, $f=-c|x-x_0|$ with $c\in\{0.5,0.9,1\}$, and $f=\max(-0.6|x-0.2|,-0.6|x-0.75|-0.03)$, with $x_0=0.37$.}
\label{tab:chartime}
\end{table}

\begin{figure}[t]
\centering
\includegraphics[width=0.92\textwidth]{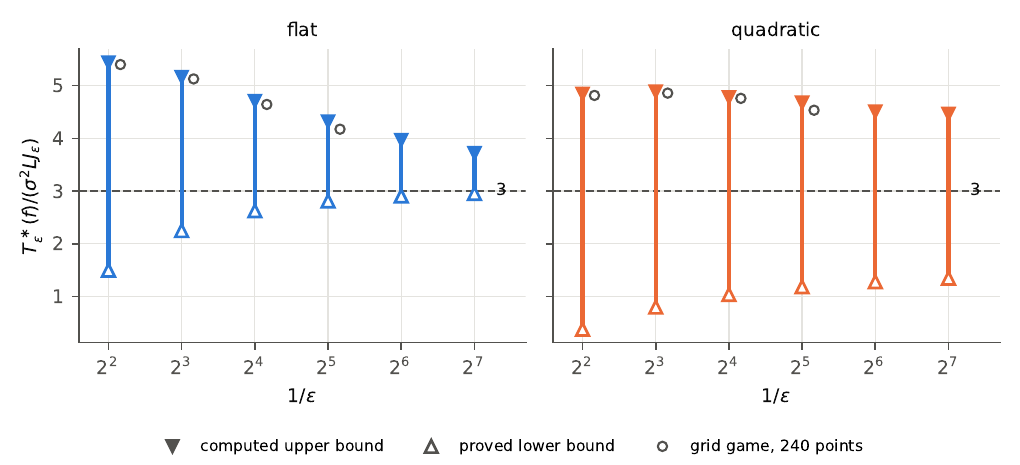}
\caption{Two-sided bounds for $T^\ast_\varepsilon(f)/(\sigma^2LJ_\varepsilon)$ in $d=1$ ($L=\sigma=1$): the first bound of \cref{thm:Tstar}(b) (open triangles) and a computed upper bound for the continuous game (filled triangles), with the grid values of \cref{tab:chartime} (open circles) for comparison. The dashed line is the limit $3$ of \cref{thm:exactconst}, which applies to both instances. On the quadratic instance the proved lower bound tends to $2/K'_1(0.63)=1.51$.}
\label{fig:chartime-eps}
\end{figure}

\paragraph{The continuous characteristic time at smaller $\varepsilon$.}
In short: on the flat instance the proved lower bound and a computed upper bound enclose $T^\ast_\varepsilon(f)/(\sigma^2LJ_\varepsilon)$ in an interval that contains the limit $3$ of \cref{thm:exactconst} and shrinks from $[1.50,5.44]$ at $\varepsilon=2^{-2}$ to $[2.95,3.72]$ at $\varepsilon=2^{-7}$ (\cref{fig:chartime-eps}). The grid values of \cref{tab:chartime} are not bounds for the continuous game in either direction: there nature may place the maximum of an alternative between grid points, and the learner has more sampling distributions. An upper bound is obtained from any recommendation $\hat x$ and any sampling distribution $w$ on the grid by bounding nature's best response from below. If $g\in\mathrm{Alt}_\varepsilon(\hat x)$ attains its maximum at $y$ and $y_0$ is a point of a finer grid with $|y-y_0|\le\delta$, then $g$ lies in the band of the reduction above with peak $y_0$ and gap $\varepsilon-L\delta$; the cost of the projection onto that band, minimized over the parameter of the band and over $y_0$, is therefore a lower bound for $\inf_g\mathrm{KL}_w(f,g)$, and the same holds for the closed alternative set. The minimization over the parameter is convex and is made rigorous by subtracting a Lipschitz bound on the remaining bracket. We take $w$ from column generation on a learner grid of $240$ points for $\varepsilon\ge2^{-5}$, $480$ points for $\varepsilon=2^{-6}$ and $960$ points for $\varepsilon=2^{-7}$, with $16$ times as many points for $y_0$, and keep the best of $6$ to $8$ recommendations near $\varepsilon/L$ on the flat instance and near the maximizer on the quadratic one, where the best recommendations of the grid game lie for $\varepsilon\ge2^{-5}$; the lower bound is the first bound of \cref{thm:Tstar}(b). On the flat instance the intervals are $[1.50,5.44]$, $[2.25,5.17]$, $[2.62,4.71]$, $[2.81,4.32]$, $[2.90,3.97]$ and $[2.95,3.72]$ for $\varepsilon=2^{-2},\dots,2^{-7}$; where the grid of $240$ points applies, the upper ends exceed the upper ends of the grid intervals by at most $3.3\%$. On the quadratic instance the upper ends decrease from $4.89$ at $\varepsilon=2^{-3}$ to $4.47$ at $\varepsilon=2^{-7}$ (where the column generation stops at its iteration limit with a certified gap of $3.6\%$ and the best recommendation lies at the edge of the window, which leaves the bound valid but possibly loose by a few percent), while the proved lower bound only tends to $2/K'_1(0.63)=1.51$, so there the computation shows the trend of the upper end and does not locate the limit. All of this concerns $\varepsilon\ge2^{-7}$, where $LJ_\varepsilon\varepsilon^2$ is at most $128$ on the flat instance and $18.9$ on the quadratic one; the learner's bound in the proof of \cref{thm:exactconst} becomes effective only beyond $1.5\cdot10^6$, so the figure shows the approach to the limit, not a numerical verification of it.

\paragraph{The covering constant.}
In short: the constant $K_d(\lambda)$ of \cref{thm:DET} is attained on the valley instances and is respected by random functions. On the valley instances of \cref{thm:exact}, with $d\in\{1,2,3\}$ and $\lambda\in\{0,0.3,0.6,0.9\}$, the point set used in the proof certifies at accuracy $\varepsilon$ up to rounding (the certificate minus $\varepsilon$ is below $10^{-16}$ in absolute value), and $L^dI_\varepsilon/K_d(\lambda)=m^d$, in $d=3$ by Monte Carlo integration with relative error at most $0.23\%$. In $d=1$, for $40$ random functions at each $\lambda\in\{0,0.5,0.9,0.99\}$, the smallest number of balls $B(z,r_z)$ with centres on a fine grid that cover $[0,1]$, computed by a greedy interval cover, is at least the bound of \cref{thm:DET}; the smallest ratios are $1.0007$, $1.2617$, $1.7272$ and $1.8802$.

\section{Discussion}\label{sec:discussion}

In certified optimization the lower bounds come from max-type alternatives whose location carries a prior proportional to a power of the gap. Every query then sees a bounded amount of prior mass, or of relative entropy, at every scale, so a union bound over the queries gives the integral. With noise, the same prior is a strategy for nature in the game that defines the characteristic time, and the same density a sampling distribution for the learner; both are optimal up to factors depending on $(d,\lambda)$, and, after a point mass is added at the recommendation, exactly optimal as $\varepsilon\to0$ when $f$ is flat at the scale of the alternatives. This identifies the exact asymptotic complexity, its order and, in the flat case, its constant. The upper bounds for each confidence level come from optimistic tree search in which the failure probability is allotted along one path and far cells pass with probability proportional to the confidence level. The same two devices, with a lower bound by binary reweighting of the law of a statistic, give the instance-dependent cost of honest calibration of simulation-based tests with nuisance parameters in the companion paper \citep{companionSBI}.

\paragraph{Open problems.}
\begin{enumerate}
\item \emph{Noisy certification.} The characterization of \cref{cor:exact} is asymptotic in $\gamma$, and $\mathcal A^{\mathrm{GK}}$ reads $\varepsilon$; whether one algorithm that does not read $\varepsilon$ can be asymptotically optimal for every $\varepsilon$, as $\mathcal A^\infty$ is up to constants, is open. So are the limit of $T^\ast_\varepsilon(f)/(\sigma^2L^dJ_\varepsilon)$ when the slope of $f$ does not vanish where $J_\varepsilon$ concentrates (\cref{thm:exactconst} treats the flat case), the functions with $\mathrm{Lip}(f)=L$ in dimension $d\ge2$ for which $T^\ast_\varepsilon(f)$ is of the order of the integral (\cref{thm:Tstar1d,prop:Tstar2d} settle $d=1$ and show that not all are), the size of the absolute constant of \cref{thm:Tstar1d}, the combination of the $\varepsilon$-dependent complexity event of \cref{thm:noisyUB} with the single event for all $\varepsilon$ in the proof of \citet[Prop.~4.1]{demontbrun2024}, and the necessity of the $\log\log(L/\varepsilon)$ term for fixed $\gamma$.
\item \emph{$\mathrm{Lip}(f)=L$.} \Cref{thm:local,prop:localnoisy} need a uniform slope margin $\lambda_0<1$ near the maximizers; slopes that tend to $L$ at the maximizers are not covered.
\item \emph{Universal algorithms.} In dimension one Piyavskii's algorithm is within a factor $4$ of a best cover \citep[Thm.~4]{hansen1991}; for $d\ge2$ the factor between c.DOO or Piyavskii--Shubert and the lower bound of \cref{thm:DET} is only known to be $C_dK_d(\lambda)$. The multi-fidelity upper bound of \citet{demontbrun2024} is not known to be of the order of a cost-weighted integral.
\end{enumerate}

\section*{Use of AI tools}
AI assistants took part in discussing the choice of research direction; the author decided the main line of the work and carried it forward. AI assistants, mainly Claude (Anthropic), with DeepSeek and Codex (OpenAI) for review, carried out much of the mathematical derivation, wrote and checked the code, drafted and revised the text, and reviewed the proofs and analyses. The author has personally checked the proofs and results and takes full responsibility for the content.

\section*{Code availability}
Code and stored outputs for all numbers, tables and figures are available at \url{https://github.com/Zrq23/simulation-calibration-nuisance}, in the directory \texttt{paper1}; the header of each script gives its usage.

\clearpage
\bibliographystyle{plainnat}
\bibliography{refs}

\appendix
\crefalias{section}{appendix}
\crefalias{subsection}{subappendix}
\section{Proofs for \texorpdfstring{\cref{sec:certopt,sec:noiseless,sec:noisy-lb}}{the certified-optimization sections}}\label{app:certopt}

Throughout, $\mathcal X=[0,1]^d$ with the sup norm; a ball of radius $s$ has volume $(2s)^d$, and the shell at radius $s$ has volume element $d2^ds^{d-1}ds$. For $\kappa>0$, $g_y$, $H_y$ and $r_z$ are as in \cref{sec:maxtype}.

\subsection{Proofs of \texorpdfstring{\cref{lem:M1,lem:M2}}{the two lemmas}}\label{app:M12}

\emph{\Cref{lem:M1}.} For $y\in B(z,r_z)$ let $s:=\|y-z\|<r_z$. Since $\Delta$ is $\lambda L$-Lipschitz, $\Delta(y)+\kappa\ge\Delta(z)+\kappa-\lambda Ls=L(r_z-\lambda s)\ge L(1-\lambda)r_z>0$. (a) The lower bound depends only on $s$ and is defined on the whole ball in $\R^d$, so
\[
\int_{B(z,r_z)\cap\mathcal X}\frac{dy}{(\Delta(y)+\kappa)^d}\le L^{-d}\int_0^{r_z}\frac{d2^ds^{d-1}}{(r_z-\lambda s)^d}\,ds=L^{-d}K_d(\lambda)
\]
after the substitution $s=r_zu$, with equality under the stated condition. (b) $H_y(z)=L(r_z-\|y-z\|)_+$ vanishes outside the ball, and inside it $(\Delta(y)+\kappa)^{-(d+2)}\le L^{-(d+2)}(r_z-\lambda s)^{-(d+2)}$, so the integral is at most $L^{-d}\int_0^{r_z}d2^ds^{d-1}(r_z-s)^2(r_z-\lambda s)^{-(d+2)}ds=L^{-d}K'_d(\lambda)$. \qed

\emph{\Cref{lem:M2}.} (a) $g_y(\hat x)=\max(f(\hat x),f^\ast+\kappa-L\|\hat x-y\|)$; the first term is at most $f^\ast<f^\ast+\kappa-\varepsilon$ and the second is less than $f^\ast+\kappa-\varepsilon$, so $g_y(\hat x)<\max g_y-\varepsilon$. (b) Suppose $y$ satisfies neither condition. For $i\le n$, $\|x_i-y\|\ge r_{x_i}$ means $H_y(x_i)=0$, that is, $g_y(x_i)=f(x_i)$. By induction over $i$, the first $n$ queries and observations of $A$ on $g_y$ coincide with those on $f$, so $A$ also stops at time $n$ on $g_y$, with the recommendation $\hat x_n$, and (a) gives $\max g_y-g_y(\hat x_n)>\varepsilon$, contradicting the PAC property. \qed

\subsection{Proofs for noiseless certification}\label{app:det}

\emph{\Cref{thm:DET}.} Let $\kappa>\varepsilon$ and let $n:=N(A,f,\varepsilon)$ be the stopping time on $f$; the claim is trivial if $n=\infty$. By \cref{lem:M2}(b), $\mathcal X\subset\bigcup_{i\le n}B(x_i,r_{x_i})\cup\bar B(\hat x_n,\varepsilon/L)$. Integrate $w:=(\Delta+\kappa)^{-d}$ over this union: each $B(x_i,r_{x_i})$ contributes at most $L^{-d}K_d(\lambda)$ by \cref{lem:M1}(a), and $\bar B(\hat x_n,\varepsilon/L)$ at most $(2\varepsilon/L)^d\kappa^{-d}\le2^dL^{-d}\le L^{-d}K_d(\lambda)$. Hence $\int_{\mathcal X}w\le(n+1)L^{-d}K_d(\lambda)$; let $\kappa\downarrow\varepsilon$ and use monotone convergence. \qed

\emph{\Cref{thm:exact}.} Let $s:=1/(2m)$, cut $\mathcal X$ into $m^d$ cubes of side $2s$ with centres $c_j$, let $\Gamma$ be the union of their boundaries (including $\partial\mathcal X$), and put $\Delta:=\lambda L\,\mathrm{dist}(\cdot,\Gamma)$ and $f:=-\Delta$. In the cube $j$, $\mathrm{dist}(x,\Gamma)=s-\|x-c_j\|$ in the sup norm; distance functions are $1$-Lipschitz, so $\mathrm{Lip}(\Delta)\le\lambda L$, with equality along a coordinate axis; and $f^\ast=0$ is attained on $\Gamma$. On the cube $j$, $\Delta+\varepsilon=\lambda L(s-\|x-c_j\|)+(1-\lambda)Ls=L(s-\lambda\|x-c_j\|)$, so $L^d\int_{\text{cube }j}(\Delta+\varepsilon)^{-d}=\int_{\|u\|\le s}(s-\lambda\|u\|)^{-d}du=K_d(\lambda)$, the equality case of \cref{lem:M1}(a); summing over the cubes gives the first claim. For the second, query the $m^d$ centres and the corner $0$, recommend a point with the largest observed value, and use the tightest certificate $\xi_n:=\sup_y\min_{i\le n}(f(x_i)+L\|y-x_i\|)-\max_{i\le n}f(x_i)$, which is valid for every $g\in\mathcal G_L$ because $\max g\le\sup_y\min_i(g(x_i)+L\|y-x_i\|)$ and $g(\hat x)$ is the largest observed value. After these $m^d+1$ queries, for $y$ in the cube $j$, $\min_i(f(x_i)+L\|y-x_i\|)\le f(c_j)+Ls=(1-\lambda)Ls=\varepsilon$, while $\max_if(x_i)=f(0)=0$; so $\xi\le\varepsilon$. \qed

\emph{\Cref{thm:random}.} Fix $\kappa>\varepsilon$ and a realization $u$ of the internal randomness, under which the algorithm is deterministic. Call $y$ \emph{covered} by the run if $N(f,u)<\infty$ and either $\|x_i-y\|<r_{x_i}$ for some $i\le N$ or $\|\hat x_N-y\|\le\varepsilon/L$. If $N(f,u)<\infty$ and $y$ is not covered, the argument of \cref{lem:M2}(b) shows that, under the same $u$, the run on $g_y$ coincides with that on $f$ up to time $N$, so the algorithm stops at time $N$ on $g_y$ with a recommendation whose regret under $g_y$ exceeds $\varepsilon$ (\cref{lem:M2}(a)). By the PAC property, $\Prob_U\{N(f)<\infty,\ y\text{ not covered}\}\le\gamma$.
(a) Hence $\Prob_U\{N\le n_0,\ y\text{ covered}\}\ge1-\gamma-\gamma'$. The map $(u,y)\mapsto\ind\{y\text{ covered}\}$ is jointly measurable; by Tonelli's theorem and \cref{lem:M1}(a), with $w:=(\Delta+\kappa)^{-d}$,
\begin{align*}
(1-\gamma-\gamma')\int w&\le\E_U\Bigl[\ind\{N\le n_0\}\int w\,\ind\{\text{covered}\}\Bigr]\\
&\le\E_U[\ind\{N\le n_0\}(N+1)]\,\frac{K_d(\lambda)}{L^d}\le\frac{(n_0+1)K_d(\lambda)}{L^d}.
\end{align*}
(b) If $\Prob_U\{N=\infty\}>0$ there is nothing to prove. Otherwise $\Prob_U\{y\text{ covered}\}\ge1-\gamma$, and the same computation gives $(1-\gamma)\int w\le(\E_UN+1)K_d(\lambda)/L^d$. In both cases let $\kappa\downarrow\varepsilon$. \qed

\begin{lemma}[Segments near the maximizers]\label{lem:segment}
Under the hypothesis of \cref{thm:local}, with no condition on $\mathrm{Lip}(f)$, let $0<\kappa<(1-\lambda_0)\delta_0$ and $\delta_1(\kappa):=((1-\lambda_0)\delta_0-\kappa)/(2-\lambda_0)$. If $\Delta(y')<\delta_1(\kappa)$, $z\in\mathcal X$ and $L\|z-y'\|<\Delta(z)+\kappa$, then the segment $[y',z]$ lies in $\{\Delta<\delta_0\}$, and hence $|\Delta(z)-\Delta(y')|\le\lambda_0L\|z-y'\|$.
\end{lemma}

\emph{Proof.} If $\lambda_0=0$, the hypothesis makes $\Delta$ constant on every segment inside $\{\Delta<\delta_0\}$, so by continuity $\Delta$ cannot reach $\delta_0$ along $[y',z]$. Let $\lambda_0>0$ and suppose that the segment reaches the level $\delta_0$; let $D:=\|z-y'\|$, let $t_1>0$ be the first arc length from $y'$ at which $\Delta=\delta_0$, and let $p$ be the corresponding point. The hypothesis on $[y',p']$ for $p'$ between $y'$ and $p$, with $p'\to p$, gives $\delta_0-\Delta(y')\le\lambda_0Lt_1$, and the global Lipschitz bound gives $\Delta(z)-\delta_0\le L(D-t_1)$. Adding, and using $Lt_1\ge(\delta_0-\Delta(y'))/\lambda_0\ge\delta_0-\Delta(y')$,
\[
\Delta(z)-\Delta(y')\le LD-(1-\lambda_0)Lt_1\le LD-(1-\lambda_0)(\delta_0-\Delta(y')).
\]
With $LD<\Delta(z)+\kappa$ this gives $(1-\lambda_0)(\delta_0-\Delta(y'))<\kappa+\Delta(y')$, that is $\Delta(y')>\delta_1(\kappa)$, a contradiction. \qed

\emph{\Cref{thm:local}.} Take $\kappa>\varepsilon$ with $(1-\lambda_0)\delta_0-\kappa>0$ and let $\mathcal Y:=\{\Delta<\delta_1(\kappa)\}$. By \cref{lem:segment}, $\Delta(z)-\Delta(y')\le\lambda_0L\|z-y'\|$ for $y'\in\mathcal Y\cap B(z,r_z)$, so the proof of \cref{lem:M1}(a) applies on $\mathcal Y\cap B(z,r_z)$ with $\lambda_0$ in place of $\lambda$: $\int_{\mathcal Y\cap B(z,r_z)}(\Delta+\kappa)^{-d}\le L^{-d}K_d(\lambda_0)$. By \cref{lem:M2}(b), $\mathcal Y$ is covered by the $n$ query balls and the ball around the recommendation, so $\int_{\mathcal Y}(\Delta+\kappa)^{-d}\le(n+1)L^{-d}K_d(\lambda_0)$. Let $\kappa\downarrow\varepsilon$; $\mathcal Y$ increases to $\{\Delta<\delta_1\}$. The second inequality follows from $\int_{\{\Delta\ge\delta_1\}}(\Delta+\varepsilon)^{-d}\le\delta_1^{-d}$. For the randomized version, apply this argument for each realization of the internal randomness, as in the proof of \cref{thm:random}. \qed

\subsection{Proofs of the noisy lower bounds}\label{app:noisyLB}

We use the transportation inequality of \citet[Lemma~1]{kaufmann2016} for the bounded stopping times $\tau\wedge n$: the internal randomness has the same law under both models, actions are measurable functions of the internal randomness and the history, and the relative entropy of one observation at $z$ between $f$ and $g_y$ is $H_y(z)^2/(2\sigma^2)$. We also use $\mathrm{kl}(p,q)\ge p\log(1/q)-\log2$ for all $p,q\in[0,1]$.

\emph{\Cref{thm:REG}.} In (a) we may assume $\E_f\tau<\infty$, so that $\tau<\infty$ almost surely. Fix $\kappa>\varepsilon$. For $y\in\mathcal X$ and $n\in\mathbb N$ let $E^n_y:=\{\tau\le n,\ L\|\hat x_\tau-y\|>\varepsilon\}$. On $E^n_y$ the regret of the recommendation under $g_y$ exceeds $\varepsilon$ (\cref{lem:M2}(a)), so the PAC property gives $\Prob_{g_y}(E^n_y)\le\gamma$, and
\[
\frac{1}{2\sigma^2}\E_f\Bigl[\sum_{t\le\tau\wedge n}H_y(x_t)^2\Bigr]\ge\mathrm{kl}\bigl(\Prob_f(E^n_y),\Prob_{g_y}(E^n_y)\bigr)\ge\Prob_f(E^n_y)\log\frac1\gamma-\log2 .
\]
Let $n\to\infty$ and write $q_y:=\Prob_f\{L\|\hat x_\tau-y\|\le\varepsilon\}$, so that the limit of $\Prob_f(E^n_y)$ is $1-q_y$. Multiply by $w(y):=(\Delta(y)+\kappa)^{-(d+2)}$ and integrate over $y$. By Tonelli's theorem and \cref{lem:M1}(b) the left-hand side is at most $\E_f[\tau]K'_d(\lambda)/(2\sigma^2L^d)$; on the right, $\int wq_y=\E_f\int_{\bar B(\hat x_\tau,\varepsilon/L)}w\le(2\varepsilon/L)^d\kappa^{-(d+2)}$. This gives (a), because $\int w(1-q_y)\log(1/\gamma)-\int w\log 2\ge\log(1/(2\gamma))\int w-\log(1/\gamma)\int wq_y$. For (b) use $E^{n_0}_y$: $\Prob_f(E^{n_0}_y)\ge1-\gamma'-q'_y$ with $q'_y:=\Prob_f\{\tau\le n_0,\ L\|\hat x_\tau-y\|\le\varepsilon\}$, the sum on the left has at most $n_0$ terms, and the rest is the same. \qed

\begin{lemma}[Parametric lower bounds]\label{lem:param}
Let $f\in\mathcal G_L$, with no condition on $\mathrm{Lip}(f)$.
\begin{enumerate}
\item[(a)] If $\varepsilon<L/2$, then $T^\ast_\varepsilon(f)\ge\sigma^2/(2\varepsilon^2)$.
\item[(b)] In the noisy setting, if $\varepsilon<L/4$, every $(\varepsilon,\gamma)$-PAC algorithm satisfies
\[
\E_f\tau\ge\frac{\sigma^2\log(1/(4\gamma))}{9\varepsilon^2},\qquad\Prob_f\{\tau\le n_0\}\ge1-\gamma'\ \Longrightarrow\ n_0\ge\frac{\sigma^2[(1-\gamma')\log(1/\gamma)-2\log2]}{9\varepsilon^2}.
\]
\end{enumerate}
\end{lemma}

\emph{Proof.} (a) Let $\varepsilon<\varepsilon''<L/2$, let $\hat x$ be any point with $\Delta(\hat x)\le\varepsilon$, and take $y\in\mathcal X$ with $L\|y-\hat x\|=\varepsilon''$, obtained by moving one coordinate of $\hat x$ by $\varepsilon''/L<1/2$, and let $\kappa:=\varepsilon''-\Delta(\hat x)>0$. Since $\max g_y=\max f+\kappa$ and $g_y(\hat x)=\max\{f(\hat x),\max f+\kappa-L\|\hat x-y\|\}$, $\max g_y-g_y(\hat x)=\min(\kappa+\Delta(\hat x),L\|\hat x-y\|)=\varepsilon''>\varepsilon$, so $g_y\in\mathrm{Alt}_\varepsilon(\hat x)$; and $0\le g_y-f\le\Delta(y)+\kappa\le\Delta(\hat x)+\varepsilon''+\kappa=2\varepsilon''$, since $\Delta$ is $L$-Lipschitz. So $\mathrm{KL}_w(f,g_y)\le2\varepsilon''^2/\sigma^2$ for every $w$, and $1/T^\ast_\varepsilon(f)\le2\varepsilon''^2/\sigma^2$; let $\varepsilon''\downarrow\varepsilon$.
(b) In the first statement we may assume $\E_f\tau<\infty$. Let $x^\ast$ maximize $f$, let $\kappa>\varepsilon$, and let $y$ satisfy $\|y-x^\ast\|=\rho$ with $2\varepsilon<L\rho\le L/2$. Under $g_{x^\ast}$ the recommendation is wrong on $E_{\mathrm{out}}:=\{\tau<\infty,\ L\|\hat x_\tau-x^\ast\|>\varepsilon\}$, and under $g_y$ it is wrong on $E_{\mathrm{in}}:=\{\tau<\infty,\ L\|\hat x_\tau-x^\ast\|\le\varepsilon\}$, because there $L\|\hat x_\tau-y\|\ge L\rho-\varepsilon>\varepsilon$ and \cref{lem:M2}(a) applies. The two events partition $\{\tau<\infty\}$. Since $\Delta(z)\le L\|z-x^\ast\|$, $g_{x^\ast}-f\le\kappa$ and $g_y-f\le\kappa+L\rho$. One of the two events has $\Prob_f$-probability at least $1/2$, and probability at most $\gamma$ under the corresponding alternative; the transportation inequality for $\tau\wedge n$, with $n\to\infty$, gives $\E_f\tau\,(\kappa+L\rho)^2/(2\sigma^2)\ge\frac12\log\frac1\gamma-\log2$. Let $\kappa\downarrow\varepsilon$ and $L\rho\downarrow2\varepsilon$. For the quantile, intersect both events with $\{\tau\le n_0\}$: one of them has probability at least $(1-\gamma')/2$, and the sum in the transportation inequality has at most $n_0$ terms. \qed

\emph{\Cref{cor:REG}.} Let $\kappa\downarrow\varepsilon$ in \cref{thm:REG}; $J_\kappa$ increases to $J_\varepsilon$ by monotone convergence. For $\gamma\le1/16$, $\log2\le\frac14\log(1/\gamma)$, so (a) gives $\E_f\tau\ge\frac{2\sigma^2}{K'_d(\lambda)}\log\frac1\gamma\bigl[\frac34L^dJ_\varepsilon-2^d\varepsilon^{-2}\bigr]$, and (b) with $\gamma'=\gamma$ gives $n_0\ge\frac{2\sigma^2}{K'_d(\lambda)}\log\frac1\gamma\bigl[\frac{11}{16}L^dJ_\varepsilon-2^d\varepsilon^{-2}\bigr]$, since $(1-\gamma)\log\frac1\gamma-\log2\ge\frac{11}{16}\log\frac1\gamma$. By \cref{lem:param}(b), $\E_f\tau\ge\sigma^2\log(1/\gamma)/(18\varepsilon^2)$ and $n_0\ge7\sigma^2\log(1/\gamma)/(144\varepsilon^2)$. Let $\Sigma :=K'_d(\lambda)+2^{d+5}$ and $Y:=L^dJ_\varepsilon\varepsilon^2$. If $Y\ge \Sigma/18$, the first bound is at least $\frac2{K'_d(\lambda)}\bigl(\frac34-\frac{18\cdot2^d}\Sigma \bigr)\sigma^2\log\frac1\gamma\,L^dJ_\varepsilon\ge\sigma^2\log\frac1\gamma\,L^dJ_\varepsilon/\Sigma$, because $\frac32\Sigma -36\cdot2^d-K'_d(\lambda)=\frac12K'_d(\lambda)+12\cdot2^d\ge0$; otherwise $\sigma^2\log(1/\gamma)/(18\varepsilon^2)=\sigma^2\log(1/\gamma)L^dJ_\varepsilon/(18Y)>\sigma^2\log(1/\gamma)L^dJ_\varepsilon/\Sigma$. For the quantile, if $Y\ge7\Sigma/144$, the first bound is at least $\frac2{K'_d(\lambda)}\bigl(\frac{11}{16}-\frac{144\cdot2^d}{7\Sigma}\bigr)\sigma^2\log\frac1\gamma\,L^dJ_\varepsilon\ge\sigma^2\log\frac1\gamma\,L^dJ_\varepsilon/\Sigma$, because $\frac{11}8\Sigma -\frac{288}7\,2^d-K'_d(\lambda)=\frac38K'_d(\lambda)+\frac{20}7\,2^d\ge0$; otherwise the second bound exceeds $\sigma^2\log(1/\gamma)L^dJ_\varepsilon/\Sigma$. \qed

\section{Proofs for \texorpdfstring{\cref{sec:chartime}}{the characteristic time}}\label{app:chartime}

Throughout, $\sigma>0$ and $0<\varepsilon<L/2$. Let $\mathcal M_1(\mathcal X)$ be the set of Borel probability measures on $\mathcal X$ with the weak topology, $\mathcal X_a:=\{\hat x\in\mathcal X:\Delta(\hat x)\le a\}$, and, for $a,b>0$,
\[
V_b(\hat x):=\sup_{w\in\mathcal M_1(\mathcal X)}\ \inf_{g\in\mathrm{Alt}_b(\hat x)}\mathrm{KL}_w(f,g),\qquad\mathcal D(a,b):=\sup_{\hat x\in\mathcal X_a}V_b(\hat x),
\]
so that $1/T^\ast_\varepsilon(f)=\mathcal D(\varepsilon,\varepsilon)=:\mathcal D_\varepsilon$. Since $\mathcal X_a$ increases with $a$ and $\mathrm{Alt}_b(\hat x)$ decreases with $b$, $\mathcal D$ is non-decreasing in both arguments; $\mathcal D_{\varepsilon\pm}$ are the one-sided limits of $\varepsilon'\mapsto\mathcal D_{\varepsilon'}$, and $T^\ast_{\varepsilon\pm}=1/\mathcal D_{\varepsilon\pm}$. By \cref{lem:rightcont}, proved in \cref{app:game}, $\mathcal D_{\varepsilon+}=\mathcal D_{\varepsilon-}=\mathcal D_\varepsilon$; some bounds below are proved for one-sided limits, which are therefore the values at $\varepsilon$. The proof of \cref{thm:Tstar}(a) below does not use the other results and shows $\mathcal D_{\varepsilon'}>0$ for every $\varepsilon'\in(0,L/2)$. Moreover $\mathcal D(a,b)\le2L^2/\sigma^2$ for $b\in(0,L/2)$: for every $\hat x$ and $w$, the max-type alternative $g_y$ with $\kappa=2b$ and $\|y-\hat x\|\ge1/2$ lies in $\mathrm{Alt}_b(\hat x)$ by \cref{lem:M2}(a), and $(f-g_y)^2=H_y^2\le(L+2b)^2<4L^2$; the same bound holds for the game restricted to a finite set of sampling points. We write $\ell:=\log(1/\gamma)$.

\subsection{The game}\label{app:game}

\begin{lemma}\label{lem:game}
For $\hat x\in\mathcal X$ and $b\in(0,L/2)$,
\[
V_b(\hat x)=\inf_P\ \sup_{x\in\mathcal X}\ \frac{\E_{g\sim P}(f-g)(x)^2}{2\sigma^2},
\]
the infimum over the probability measures $P$ on $\mathrm{Alt}_b(\hat x)$ with finite support.
\end{lemma}

\emph{Proof.} $\mathcal M_1(\mathcal X)$ is convex, and compact Hausdorff because $\mathcal X$ is a compact metric space. Let $\mathcal Y$ be the convex set of finitely supported probability measures on $\mathrm{Alt}_b(\hat x)$, which is non-empty because $b<L/2$, and let $F(w,P):=\iint(f-g)(x)^2\,w(dx)\,P(dg)/(2\sigma^2)$. $F$ is affine in each argument, and for fixed $P$ the function $\phi_P(x):=\E_P(f-g)(x)^2/(2\sigma^2)$ is a finite sum of continuous functions, so $F(\cdot,P)=\int\phi_P\,dw$ is continuous on $\mathcal M_1(\mathcal X)$. The minimax theorem of \citet[Thm.~2]{fan1953}, applied to $-F$, which is continuous and convexlike on the compact Hausdorff space $\mathcal M_1(\mathcal X)$ and concavelike on $\mathcal Y$, a set without topology, gives $\max_w\inf_PF(w,P)=\inf_P\max_wF(w,P)$. For fixed $w$, $F(w,\cdot)$ is linear, so its infimum over $\mathcal Y$ is its infimum over Dirac measures, $\inf_{g\in\mathrm{Alt}_b(\hat x)}\mathrm{KL}_w(f,g)$; for fixed $P$, $\max_wF(w,P)=\max_x\phi_P(x)$. \qed

\emph{Proof of \cref{lem:rightcont}.} For $b\in(0,L/2)$ let
\[
\phi_b(\hat x,w):=\inf_{g\in\mathrm{Alt}_b(\hat x)}\mathrm{KL}_w(f,g),\qquad\hat x\in\mathcal X,\ w\in\mathcal M_1(\mathcal X),
\]
so that $\mathcal D(a,b)$ is the supremum of $\phi_b$ over $\mathcal X_a\times\mathcal M_1(\mathcal X)$. For a fixed $L$-Lipschitz $g$, the set of $\hat x$ with $\max g-g(\hat x)>b$ is open and $w\mapsto\mathrm{KL}_w(f,g)$ is continuous, because $(f-g)^2$ is bounded and continuous; so $\phi_b$, the infimum over $g$ of the functions equal to $\mathrm{KL}_w(f,g)$ where $\max g-g(\hat x)>b$ and to $+\infty$ elsewhere, is upper semicontinuous on $\mathcal X\times\mathcal M_1(\mathcal X)$. It is non-decreasing in $b$, and since $\mathrm{Alt}_b(\hat x)$ is the increasing union of the sets $\mathrm{Alt}_{b'}(\hat x)$, $b'>b$, $\phi_{b'}$ decreases to $\phi_b$ pointwise as $b'\downarrow b$. Let $a_n\downarrow a$ and $b_n\downarrow b$ with $b_n<L/2$, and choose $(\hat x_n,w_n)\in\mathcal X_{a_n}\times\mathcal M_1(\mathcal X)$ with $\phi_{b_n}(\hat x_n,w_n)\ge\mathcal D(a_n,b_n)-1/n$. Along a subsequence on which $\mathcal D(a_n,b_n)$ tends to its limit superior, $(\hat x_n,w_n)$ converges to some $(\hat x,w)$ by compactness, and $\hat x\in\mathcal X_a$ because $\Delta$ is continuous. For $n\ge m$, $\phi_{b_n}\le\phi_{b_m}$, so upper semicontinuity gives $\limsup_n\mathcal D(a_n,b_n)\le\phi_{b_m}(\hat x,w)$; letting $m\to\infty$, $\limsup_n\mathcal D(a_n,b_n)\le\phi_b(\hat x,w)\le\mathcal D(a,b)$. By monotonicity $\mathcal D(a_n,b_n)\ge\mathcal D(a,b)$, so $\mathcal D(a_n,b_n)\to\mathcal D(a,b)$; with $a_n=b_n\downarrow\varepsilon$ this is $\mathcal D_{\varepsilon+}=\mathcal D_\varepsilon$, and since $0<\mathcal D_\varepsilon\le2L^2/\sigma^2$ by the remarks at the beginning of this appendix (the sets $\mathrm{Alt}_b(\hat x)$ are non-empty, and the proof of \cref{thm:Tstar}(a) does not use this lemma), $T^\ast_{\varepsilon+}=T^\ast_\varepsilon$. For (b), let $\Phi(\hat x,w):=\inf\{\mathrm{KL}_w(f,g):g\in\mathcal G_L,\ \max g-g(\hat x)\ge\varepsilon\}$ and let $\mathcal D^{\mathrm{cl}}_\varepsilon$ be its supremum over $\mathcal X_\varepsilon\times\mathcal M_1(\mathcal X)$. For $\varepsilon'<\varepsilon$ the closed alternative set is contained in $\mathrm{Alt}_{\varepsilon'}(\hat x)$ and $\mathcal X_{\varepsilon'}\subset\mathcal X_\varepsilon$, so $\mathcal D_{\varepsilon'}\le\mathcal D^{\mathrm{cl}}_\varepsilon$ and $\mathcal D_{\varepsilon-}\le\mathcal D^{\mathrm{cl}}_\varepsilon$. Conversely, if $\Delta(\hat x)=\varepsilon$, then $f$ is in the closed set and $\Phi(\hat x,w)=0$. If $\Delta(\hat x)<\varepsilon$, fix $w$, let $\varepsilon_k\uparrow\varepsilon$ with $\varepsilon_k\ge\Delta(\hat x)$, and choose $g_k\in\mathrm{Alt}_{\varepsilon_k}(\hat x)$ with $\mathrm{KL}_w(f,g_k)\le\phi_{\varepsilon_k}(\hat x,w)+1/k\le\mathcal D_{\varepsilon_k}+1/k$. These values are bounded, so $|f-g_k|$ is bounded at some point and, $f-g_k$ being $2L$-Lipschitz, uniformly in $k$; by the Arzel\`a--Ascoli theorem a subsequence converges uniformly to some $g\in\mathcal G_L$ with $\max g-g(\hat x)\ge\varepsilon$, and $\Phi(\hat x,w)\le\mathrm{KL}_w(f,g)=\lim\mathrm{KL}_w(f,g_k)\le\mathcal D_{\varepsilon-}$.

\emph{Proof of \cref{lem:rightcont}(c).} Write $\phi:=\phi_\varepsilon$ and $\mathrm{gap}_g(\hat x):=\max g-g(\hat x)$, and let $\mathcal Z$ be the set of $\hat x\in\mathcal X$ with some coordinate in $\{\varepsilon/L,1-\varepsilon/L\}$; these two numbers are distinct because $\varepsilon<L/2$. Since $\Phi\le\phi$, $\mathcal D^{\mathrm{cl}}_\varepsilon\le\mathcal D_\varepsilon$, and by (b) and monotonicity it suffices to show $\phi(\hat x,w)\le\mathcal D^{\mathrm{cl}}_\varepsilon$ for every $\hat x\in\mathcal X_\varepsilon$ and $w$. Two remarks first. For $g\in\mathcal G_L$, $f-g$ is $2L$-Lipschitz and $\mathcal X$ has diameter $1$, so $\|f-g\|_\infty\le2L$ if $f-g$ vanishes somewhere; otherwise adding $\min(f-g)$ or $\max(f-g)$ to $g$ makes it vanish somewhere, changes no gap and does not increase $|f-g|$ at any point; for $g$ with $\|f-g\|_\infty\le2L$, $\|g'-g\|_\infty\le\eta$ implies $|\mathrm{KL}_w(f,g')-\mathrm{KL}_w(f,g)|\le\eta(4L+\eta)/(2\sigma^2)$ for every $w$. And for $y,y'\in\mathcal X$, $g(y)-L\|z-y'\|-g(z)\le L\|z-y\|-L\|z-y'\|\le L\|y-y'\|$ for every $z$.

\emph{Step 1: $\hat x\notin\mathcal Z$.} We show $\phi(\hat x,\cdot)=\Phi(\hat x,\cdot)$. Let $g\in\mathcal G_L$ with $\mathrm{gap}_g(\hat x)=\varepsilon$ and let $y$ be a maximizer of $g$, so that $L\|y-\hat x\|\ge\varepsilon$. If $L\|y-\hat x\|>\varepsilon$ and $0<\eta<L\|y-\hat x\|-\varepsilon$, then $g_\eta:=\min(g,g(\hat x)-\eta+L\|\cdot-\hat x\|)$ equals $g(y)$ at $y$, because $g(\hat x)-\eta+L\|y-\hat x\|>g(\hat x)+\varepsilon=g(y)$, and $g(\hat x)-\eta$ at $\hat x$, so $\mathrm{gap}_{g_\eta}(\hat x)=\varepsilon+\eta$; and $0\le g-g_\eta\le\eta$, because $g\le g(\hat x)+L\|\cdot-\hat x\|$. If $L\|y-\hat x\|=\varepsilon$, take a coordinate $i$ with $|y_i-\hat x_i|=\varepsilon/L$; then $y_i$ is not on the face of the cube beyond $\hat x$ in this coordinate, since otherwise $\hat x_i\in\{\varepsilon/L,1-\varepsilon/L\}$ and $\hat x\in\mathcal Z$. Let $y'$ be $y$ moved by a small $\delta>0$ away from $\hat x$ in coordinate $i$, so that $\|y'-\hat x\|=\varepsilon/L+\delta$, and $g_\delta:=\max(g-L\delta,g(y)-L\|\cdot-y'\|)$. Then $g_\delta(\hat x)=g(\hat x)-L\delta$, because $g(y)-\varepsilon=g(\hat x)$; $g_\delta(y')\ge g(y)$, so $\mathrm{gap}_{g_\delta}(\hat x)\ge\varepsilon+L\delta$; and $\|g_\delta-g\|_\infty\le L\delta$ by the second remark. In both cases the perturbed function lies in $\mathrm{Alt}_\varepsilon(\hat x)$ and converges uniformly to $g$, so $\phi(\hat x,w)\le\mathrm{KL}_w(f,g)$, and $\phi(\hat x,w)\le\Phi(\hat x,w)$.

\emph{Step 2: $\hat x\in\mathcal Z$.} For small $\delta>0$ let $\hat x^\delta$ be $\hat x$ with each coordinate in $\{\varepsilon/L,1-\varepsilon/L\}$ moved by $\delta$ towards the nearer face, and assume $4\delta<1-2\varepsilon/L$, $\delta<\varepsilon/L$ and $4\delta<|\hat x_j-\varepsilon/L|,|\hat x_j-1+\varepsilon/L|$ for the other coordinates $j$; then $\hat x^\delta\notin\mathcal Z$ and $\|\hat x^\delta-\hat x\|=\delta$. We claim that if $\mathrm{gap}_g(\hat x^\delta)>\varepsilon$, there is $g'\in\mathrm{Alt}_\varepsilon(\hat x)$ with $\|g'-g\|_\infty\le2L\delta$. Let $y$ be a maximizer of $g$ and $G:=g(y)-g(\hat x)$; then $G>\varepsilon-L\delta$, because $g(\hat x)\le g(\hat x^\delta)+L\delta$, and we may assume $G\le\varepsilon$, since otherwise $g'=g$. If $\|y-\hat x\|>\varepsilon/L+2\delta$, let $g':=\min(g,g(\hat x)-2L\delta+L\|\cdot-\hat x\|)$, which equals $g(y)=\max g$ at $y$ because $G\le\varepsilon$, so that $\mathrm{gap}_{g'}(\hat x)=G+2L\delta>\varepsilon$, and $0\le g-g'\le2L\delta$ as in Step~1. Otherwise, since $L\|y-\hat x^\delta\|\ge\mathrm{gap}_g(\hat x^\delta)>\varepsilon$, some coordinate $j$ has $|y_j-\hat x^\delta_j|>\varepsilon/L$. If $\hat x_j\notin\{\varepsilon/L,1-\varepsilon/L\}$, then $\varepsilon/L<|y_j-\hat x_j|\le\varepsilon/L+2\delta$, and the condition on $\delta$ leaves room to move $y$ by $2\delta$ away from $\hat x$ in coordinate $j$: if, say, $y_j>\hat x_j$ and $y_j>1-2\delta$, then $\hat x_j$ would lie within $4\delta$ of $1-\varepsilon/L$. If $\hat x_j=\varepsilon/L$ (the case $1-\varepsilon/L$ is symmetric), then $\hat x^\delta_j=\varepsilon/L-\delta$, so $y_j>2\varepsilon/L-\delta>\hat x_j$ and $y_j+2\delta\le2\varepsilon/L+4\delta<1$. In both cases let $y'$ be $y$ moved by $2\delta$ away from $\hat x$ in coordinate $j$, so that $\|y'-\hat x\|>\varepsilon/L+\delta$, and $g':=\max(g-2L\delta,g(y)-L\|\cdot-y'\|)$. Then $g'(\hat x)<g(y)-\varepsilon-L\delta$, because $G>\varepsilon-L\delta$, while $g'(y')\ge g(y)$, and $\|g'-g\|_\infty\le2L\delta$ by the second remark. This proves the claim.

\emph{Step 3: conclusion.} Let $\hat x\in\mathcal Z\cap\mathcal X_\varepsilon$. If $\Delta(\hat x)<\varepsilon$, then $\Delta(\hat x^\delta)\le\Delta(\hat x)+L\delta\le\varepsilon$ for small $\delta$. If $\Delta(\hat x)=\varepsilon$, either one of the two perturbations of Step~1 applies to $g=f$ and some maximizer of $f$ (the second with a coordinate in which this maximizer is not on the face beyond $\hat x$), which gives $\phi(\hat x,\cdot)=0$, or every maximizer $y^\ast$ of $f$ has $\|y^\ast-\hat x\|=\varepsilon/L$ and, in every coordinate $i$ with $|y^\ast_i-\hat x_i|=\varepsilon/L$, $\hat x_i\in\{\varepsilon/L,1-\varepsilon/L\}$ and $y^\ast_i$ on the face beyond $\hat x$; fix one such $y^\ast$; these coordinates of $\hat x^\delta$ are at distance $\varepsilon/L-\delta$ from $y^\ast$, and if $\delta$ is also smaller than $\varepsilon/L-|y^\ast_i-\hat x_i|$ for the other coordinates, then $\|y^\ast-\hat x^\delta\|<\varepsilon/L$ and $\Delta(\hat x^\delta)<\varepsilon$. So, unless $\phi(\hat x,\cdot)=0$, $\hat x^\delta\in\mathcal X_\varepsilon\setminus\mathcal Z$ for small $\delta$, which is all that is used below; the claim of Step~2 does not use $\Delta(\hat x)<\varepsilon$. Fix $w$ and $k\ge1$, and let $g\in\mathrm{Alt}_\varepsilon(\hat x^\delta)$ with $\|f-g\|_\infty\le2L$ and $\mathrm{KL}_w(f,g)\le\phi(\hat x^\delta,w)+1/k$. The claim and the first remark give $\phi(\hat x,w)\le\phi(\hat x^\delta,w)+1/k+2L^2\delta(2+\delta)/\sigma^2$, and $\phi(\hat x^\delta,w)=\Phi(\hat x^\delta,w)\le\mathcal D^{\mathrm{cl}}_\varepsilon$ by Step~1. Let $k\to\infty$ and $\delta\to0$. With Step~1 for $\hat x\notin\mathcal Z$, $\mathcal D_\varepsilon\le\mathcal D^{\mathrm{cl}}_\varepsilon=\mathcal D_{\varepsilon-}\le\mathcal D_\varepsilon$, and $T^\ast_{\varepsilon-}=T^\ast_\varepsilon$. \qed

\subsection{Proof of \texorpdfstring{\cref{thm:GKlb}}{the asymptotic lower bound}}\label{app:GKlb}

Fix $\varepsilon'\in(\varepsilon,L/2)$ and $\eta'\in(0,1)$, and put $\delta:=(\varepsilon'-\varepsilon)/L$ and $\bar{\mathcal D}:=\mathcal D_{\varepsilon'}+\eta'$, which is finite.

\emph{Finitely many answer cells.} Partition $\mathcal X$ into finitely many disjoint Borel cells $C_1,\dots,C_N$ of diameter at most $\delta$; $N$ depends only on $\varepsilon'$, $\varepsilon$, $L$ and $d$. Let $\mathcal C_0$ be the set of cells disjoint from $\mathcal X_\varepsilon$ and $\mathcal C_1$ the set of the others, and for $C\in\mathcal C_1$ choose $x_C\in C\cap\mathcal X_\varepsilon$. If $g\in\mathrm{Alt}_{\varepsilon'}(x_C)$ and $\hat x\in C$, then $\max g-g(\hat x)\ge\max g-g(x_C)-L\delta>\varepsilon$: every $g\in\mathrm{Alt}_{\varepsilon'}(x_C)$ makes every recommendation in $C$ wrong.

\emph{Mixed alternatives.} Since $x_C\in\mathcal X_{\varepsilon'}$, $V_{\varepsilon'}(x_C)\le\mathcal D_{\varepsilon'}$, and \cref{lem:game} and the definition of the infimum give a finitely supported probability measure $P_C$ on $\mathrm{Alt}_{\varepsilon'}(x_C)$ with $\phi_C(x):=\E_{P_C}(f-g)(x)^2/(2\sigma^2)\le\bar{\mathcal D}$ for every $x$. By Jensen's inequality $a_C(x):=\E_{P_C}(f-g)(x)$ satisfies $a_C(x)^2\le2\sigma^2\bar{\mathcal D}$.

\emph{Change of measure.} Fix $n\in\mathbb N$ and let $E_C:=\{\tau\le n,\ \hat x_\tau\in C\}$, an event of $\mathcal F_{\tau\wedge n}$. Every $g$ in the support of $P_C$ makes $E_C$ an error, so $\Prob_g(E_C)\le\gamma$. Let $Q:=\sum_gP_C(g)\Prob_g$ and $\Lambda:=\log(d\Prob_f/dQ)$ on $\mathcal F_{\tau\wedge n}$; the internal randomness has the same law under all models, so only the observations enter. For every $b\in\R$, $\Prob_f(E_C)\le e^bQ(E_C)+\Prob_f\{\Lambda>b\}\le\gamma e^b+\Prob_f\{\Lambda>b\}$ \citep[Prop.~18]{degenne2019}. Since $-\log$ is convex, $\Lambda=-\log\E_{P_C}[d\Prob_g/d\Prob_f]\le\E_{P_C}\log(d\Prob_f/d\Prob_g)$, and with $\zeta_t:=Y_t-f(x_t)$
\[
\log\frac{d\Prob_f}{d\Prob_g}=\sum_{t\le\tau\wedge n}\Bigl[\frac{(f-g)(x_t)^2}{2\sigma^2}+\frac{(f-g)(x_t)\,\zeta_t}{\sigma^2}\Bigr],\qquad\text{so}\qquad\Lambda\le n\bar{\mathcal D}+M_n,\quad M_k:=\sum_{t\le k\wedge\tau}\frac{a_C(x_t)\,\zeta_t}{\sigma^2}.
\]
Under $\Prob_f$, given the past and $x_t$, the increment of $M$ is centred Gaussian with variance at most $2\bar{\mathcal D}$, so $\exp(\theta M_k-\theta^2\bar{\mathcal D}k)$ is a supermartingale for every $\theta$, and $\Prob_f\{M_n>u\}\le\exp(-u^2/(4\bar{\mathcal D}n))$. With $b:=n\bar{\mathcal D}+u$,
\[
\Prob_f(E_C)\le\gamma e^{n\bar{\mathcal D}+u}+e^{-u^2/(4\bar{\mathcal D}n)} .
\]
\emph{Summing over the cells.} The events $E_C$, $C\in\mathcal C_0$, are errors under $f$, so their union has probability at most $\gamma$, and $\Prob_f\{\tau\le n\}\le\gamma+N[\gamma e^{n\bar{\mathcal D}+u}+e^{-u^2/(4\bar{\mathcal D}n)}]$. Take $n:=\lfloor(1-\eta')\ell/\bar{\mathcal D}\rfloor$ and $u:=\eta'\ell/2$. Then $\gamma e^{n\bar{\mathcal D}+u}\le\gamma^{\eta'/2}$ and $u^2/(4\bar{\mathcal D}n)\ge\eta'^2\ell/(16(1-\eta'))$, and $N$ does not depend on $\gamma$, so $\Prob_f\{\tau\le n\}\to0$ as $\gamma\to0$. Since $\E_f\tau\ge n\Prob_f\{\tau>n\}$, $\liminf_{\gamma\to0}\E_f\tau/\ell\ge(1-\eta')/(\mathcal D_{\varepsilon'}+\eta')$; letting $\eta'\to0$ and $\varepsilon'\downarrow\varepsilon$ gives the bound on the expectation. For given $\eta>0$, choose $\varepsilon'$ and $\eta'$ with $(1-\eta')/(\mathcal D_{\varepsilon'}+\eta')\ge(1-\eta)T^\ast_{\varepsilon+}(f)$; since $\tau$ is an integer, $\{\tau\le(1-\eta)T^\ast_{\varepsilon+}(f)\ell\}\subset\{\tau\le n\}$, which gives the probability statement, with $T^\ast_{\varepsilon+}(f)=T^\ast_\varepsilon(f)$ by \cref{lem:rightcont}. \qed

\subsection{Proof of \texorpdfstring{\cref{thm:Tstar}}{the order of the characteristic time}}\label{app:Tstar}

(a) Let $\varepsilon'\in(0,L/2)$, let $x^\ast$ be a maximizer of $f$, and let $w(dx):=(\Delta(x)+\varepsilon')^{-(d+2)}dx/J_{\varepsilon'}$. Let $g\in\mathrm{Alt}_{\varepsilon'}(x^\ast)$, let $y$ be a maximizer of $g$, and let $h:=g-f$, which is $2L$-Lipschitz. Since $g(y)-g(x^\ast)>\varepsilon'$, $h(y)-h(x^\ast)>\Delta(y)+\varepsilon'=:2a$, so $h(y)>a$ or $h(x^\ast)<-a$; moreover $\varepsilon'/2\le a<L$, because $\Delta\le L$. Let $\rho:=a/(2L)<1/2$, and let $z:=y$ in the first case and $z:=x^\ast$ in the second. For each coordinate let $I_i:=[z_i,z_i+\rho]$ if $z_i+\rho\le1$ and $I_i:=[z_i-\rho,z_i]$ otherwise, and let $Q:=\prod_iI_i\subset\mathcal X$; for $s\le\rho$, the points $u\in Q$ with $\|u-z\|\le s$ form a cube of side $s$ (this uses the sup norm), so that $\int_Q\phi(\|u-z\|)du=\int_0^\rho d\,s^{d-1}\phi(s)\,ds$ for non-negative $\phi$. On $Q$, with $s:=\|u-z\|$, the function $h$ has the sign of $h(z)$ and $|h(u)|\ge a-2Ls\ge0$, and $\Delta(u)+\varepsilon'\le2a+Ls$: in the first case $\Delta(u)\le\Delta(y)+Ls$; in the second $\Delta(u)\le Ls$ and $\varepsilon'\le2a$. Hence
\[
\int_{\mathcal X}\frac{(f-g)^2\,dx}{(\Delta+\varepsilon')^{d+2}}\ \ge\ \int_0^\rho d\,s^{d-1}\frac{(a-2Ls)^2}{(2a+Ls)^{d+2}}\,ds=\frac d{(2L)^d}\int_0^1\frac{u^{d-1}(1-u)^2}{(2+u/2)^{d+2}}\,du=\frac{c^\ast_d}{L^d}=\frac2{C^\ast_dL^d},
\]
whatever $a$. So $\inf_{g\in\mathrm{Alt}_{\varepsilon'}(x^\ast)}\mathrm{KL}_w(f,g)\ge1/(C^\ast_d\sigma^2L^dJ_{\varepsilon'})$, that is $T^\ast_{\varepsilon'}(f)\le C^\ast_d\sigma^2L^dJ_{\varepsilon'}$. With $\varepsilon'=\varepsilon$ this is (a).

(b) Let $\kappa\in(\varepsilon,L]$, let $\varepsilon<\varepsilon'<\min(\kappa,L/2)$ and $\hat x\in\mathcal X_{\varepsilon'}$, and let $\pi(dy):=Z^{-1}(\Delta(y)+\kappa)^{-(d+2)}\ind\{L\|y-\hat x\|>\varepsilon'\}\,dy$, with $Z$ the normalizing constant, which is positive because $\varepsilon'<L/2$. For such $y$, $\max g_y-g_y(\hat x)=\min(\kappa+\Delta(\hat x),L\|y-\hat x\|)>\varepsilon'$, so $g_y\in\mathrm{Alt}_{\varepsilon'}(\hat x)$. For every $w$, by Tonelli's theorem and \cref{lem:M1}(b),
\[
\inf_{g\in\mathrm{Alt}_{\varepsilon'}(\hat x)}\mathrm{KL}_w(f,g)\le\int\mathrm{KL}_w(f,g_y)\,\pi(dy)\le\sup_{x\in\mathcal X}\frac1{2\sigma^2Z}\int\frac{H_y(x)^2\,dy}{(\Delta(y)+\kappa)^{d+2}}\le\frac{K'_d(\lambda)}{2\sigma^2L^dZ},
\]
and $L^dZ\ge L^dJ_\kappa-2^d\varepsilon'^d\kappa^{-(d+2)}$, since the excluded ball has volume at most $(2\varepsilon'/L)^d$. Hence $\mathcal D_{\varepsilon'}\le K'_d(\lambda)/(2\sigma^2[L^dJ_\kappa-2^d\varepsilon'^d\kappa^{-(d+2)}])$ whenever the bracket is positive. For the first statement, take the limits in this order: for each fixed $\kappa\in(\varepsilon,L]$, letting $\varepsilon'\downarrow\varepsilon$ gives $\mathcal D_{\varepsilon+}\le K'_d(\lambda)/(2\sigma^2[L^dJ_\kappa-2^d\varepsilon^d\kappa^{-(d+2)}])$ when the bracket is positive; then let $\kappa\downarrow\varepsilon$, so that $J_\kappa$ increases to $J_\varepsilon$ by monotone convergence and $2^d\varepsilon^d\kappa^{-(d+2)}\to2^d\varepsilon^{-2}$. The limits cannot be taken together, since $\varepsilon<\varepsilon'<\kappa$ is needed; if the limiting bracket is not positive, the statement is trivial. For the second statement, let $Y:=L^dJ_\varepsilon\varepsilon^2$ and $\Sigma :=K'_d(\lambda)+2^{d+2}$. If $Y\ge \Sigma/4$, the first statement gives at least $\frac2{K'_d(\lambda)}\bigl(1-\frac{2^{d+2}}\Sigma \bigr)\sigma^2L^dJ_\varepsilon=2\sigma^2L^dJ_\varepsilon/\Sigma$; otherwise \cref{lem:param}(a) gives $\sigma^2/(2\varepsilon^2)=\sigma^2L^dJ_\varepsilon/(2Y)>2\sigma^2L^dJ_\varepsilon/\Sigma$. \qed

\subsection{Proof of \texorpdfstring{\cref{thm:exactconst}}{the exact constant}}\label{app:exactconst}

Write $h:=\Delta+\varepsilon$, $S:=S_{\eta,\varepsilon}$ and $Y:=L^dJ_\varepsilon\varepsilon^2$, and let
\[
K^\flat_d(\eta):=d2^d\int_0^1t^{d-1}\min\Bigl\{\frac{(1-(1+\eta)t)_+^2}{(1-\eta t)^{d+2}},\ \frac{(1-(1-\eta)t)^2}{(1+\eta t)^{d+2}}\Bigr\}dt .
\]
The set $S$ is open in $\mathcal X$: if $\Delta$ is not $\eta L$-Lipschitz on $\mathcal X\cap B(z,5h(z)/L)$, two points of this open ball witness it, and they lie in the corresponding ball of every point close to $z$, because $h$ is continuous; the same holds for the condition on $\mathrm{dist}(z,\partial\mathcal X)$, and for the sets $S_0$ and $\mathcal X\setminus G$ below. The integrand in $K^\flat_d$ is at most $t^{d-1}$, so $K^\flat_d(\eta)\le2^d$, and by dominated convergence $K'_d(\eta)$ and $K^\flat_d(\eta)$ tend to $K'_d(0)=2^{d+1}/((d+1)(d+2))$ as $\eta\to0$. We prove two inequalities, for $\varepsilon<L/2$ and $\eta,\delta\in(0,2/3]$:
\begin{gather}
T^\ast_{\varepsilon+}(f)\ \ge\ \frac{2\sigma^2}{K'_d(\eta)(1+\delta)^{d+2}}\Bigl[L^dJ_\varepsilon-L^dJ_\varepsilon(S)-2^d\varepsilon^{-2}\Bigr],\label{eq:exact-lo}\\
T^\ast_\varepsilon(f)\ \le\ \frac{2\sigma^2L^d\bigl(J_\varepsilon+(\beta_0-1)J_\varepsilon(S)\bigr)}{K^\flat_d(\eta)(1-\rho)}\quad\text{if }\rho:=\frac{2c_A}{\sqrt{K^\flat_d(\eta)Y}}<1,\label{eq:exact-up}
\end{gather}
where $\beta_0:=4\cdot8^d(5/4)^{d+2}$ and $c_A:=(d+1)2^{d+1}\beta_0$. Under the conditions of the theorem they give $\liminf T^\ast_{\varepsilon+}/(\sigma^2L^dJ_\varepsilon)\ge2(1+\delta)^{-(d+2)}/K'_d(\eta)$ and $\limsup T^\ast_\varepsilon/(\sigma^2L^dJ_\varepsilon)\le2/K^\flat_d(\eta)$; let $\delta,\eta\to0$ and use $T^\ast_{\varepsilon+}=T^\ast_\varepsilon$. The restriction $\eta,\delta\le2/3$ comes from $R\le3$ and $3(1+\delta)\le5$ below. The statement on $\inf_A\E_f\tau$ follows from \cref{cor:exact}.

\emph{Proof of \eqref{eq:exact-lo}.} Let $\kappa:=(1+\delta)\varepsilon$, $h_\kappa:=\Delta+\kappa\le(1+\delta)h$, and let $G$ be the set of $y$ such that $\Delta$ is $\eta L$-Lipschitz on $\mathcal X\cap B(y,3h_\kappa(y)/L)$; since $3(1+\delta)\le5$, $G\supset\mathcal X\setminus S$. Let $y\in G$, $z\in\mathcal X$ and $s:=\|z-y\|$, and write $H_y(z)=(h_\kappa(z)-Ls)_+$. If $s\ge Rh_\kappa(y)/L$ with $R:=1/(1-\eta)\le3$, the point $u$ of the segment $[y,z]$ at distance $Rh_\kappa(y)/L$ from $y$ has $\Delta(u)\le\Delta(y)+\eta Rh_\kappa(y)$, by continuity of $\Delta$ also when $u$ lies on the boundary of $B(y,3h_\kappa(y)/L)$, so $h_\kappa(z)\le h_\kappa(y)(1+\eta R)+L(s-Rh_\kappa(y)/L)=Ls$ and $H_y(z)=0$. Otherwise $[y,z]\subset B(y,3h_\kappa(y)/L)$ and $h_\kappa(y)\ge h_\kappa(z)-\eta Ls$. As in the proof of \cref{lem:M1}(b),
\[
\int_GH_y(z)^2h_\kappa(y)^{-(d+2)}dy\le\int_{L\|y-z\|<h_\kappa(z)}\frac{(h_\kappa(z)-L\|y-z\|)^2}{(h_\kappa(z)-\eta L\|y-z\|)^{d+2}}\,dy=\frac{K'_d(\eta)}{L^d}.
\]
The proof of \cref{thm:Tstar}(b) with the prior restricted to $G$, for each $\varepsilon'\in(\varepsilon,\min(\kappa,L/2))$ and then $\varepsilon'\downarrow\varepsilon$, gives
\[
T^\ast_{\varepsilon+}(f)\ge2\sigma^2\bigl[L^dJ_\kappa(G)-2^d\varepsilon^d\kappa^{-(d+2)}\bigr]/K'_d(\eta),
\]
and $J_\kappa(G)\ge(1+\delta)^{-(d+2)}(J_\varepsilon-J_\varepsilon(S))$. \qed

\emph{Proof of \eqref{eq:exact-up}.} We prove the bound for $T^\ast_\varepsilon(f)$. Let $x^\ast$ be a maximizer of $f$, and let $S_0$ be the set of $y$ with $\mathrm{dist}(y,\partial\mathcal X)<h(y)/L$ or such that $\Delta$ is not $\eta L$-Lipschitz on $\mathcal X\cap B(y,h(y)/L)$. For $y\in\mathcal X$ let $Q_y\subset\mathcal X$ be a box of side $h(y)/(4L)\le3/8$ with vertex $y$, as in the proof of \cref{thm:Tstar}(a). If $y\in S_0$ and $z\in Q_y$, then $h(y)\le h(z)+h(y)/4$, so $\|z-y\|\le h(z)/(3L)$ and $B(y,h(y)/L)\subset B(z,5h(z)/L)$. If $\Delta$ is not $\eta L$-Lipschitz on $\mathcal X\cap B(y,h(y)/L)$, it is not on $\mathcal X\cap B(z,5h(z)/L)$; if $\mathrm{dist}(y,\partial\mathcal X)<h(y)/L$, then $\mathrm{dist}(z,\partial\mathcal X)<h(y)/L+h(z)/(3L)\le5h(z)/(3L)$. In both cases $z\in S$. Let $\beta:=\beta_0$ on $S$ and $\beta:=1$ elsewhere, $J^\beta:=\int\beta h^{-(d+2)}=J_\varepsilon+(\beta_0-1)J_\varepsilon(S)$, and for $p\in(0,1)$ let $w:=p\delta_{x^\ast}+(1-p)\beta h^{-(d+2)}dx/J^\beta$.

Let $g\in\mathrm{Alt}_\varepsilon(x^\ast)$, let $y$ satisfy $g(y)>g(x^\ast)+\varepsilon$, and let $b:=f(x^\ast)-g(x^\ast)$. For every $z$, $g(z)\ge g(y)-L\|z-y\|$, so $(g-f)(z)>h(z)-b-L\|z-y\|$. If $b\le0$ this gives $(g-f)^2\ge(h-L\|\cdot-y\|)_+^2$, and if $b>0$ we use $(u-b)_+^2\ge u_+^2-2bu_+$. Hence, with $b_+:=\max(b,0)$, $2\sigma^2\,\mathrm{KL}_w(f,g)\ge pb_+^2+(1-p)[I(y)-2b_+A(y)]$, where
\[
I(y):=\frac1{J^\beta}\int\frac{(h(z)-L\|z-y\|)_+^2\beta(z)}{h(z)^{d+2}}\,dz,\qquad A(y):=\frac1{J^\beta}\int\frac{(h(z)-L\|z-y\|)_+\beta(z)}{h(z)^{d+2}}\,dz.
\]
If $y\notin S_0$, the ball $B(y,h(y)/L)$ lies in $\mathcal X$, and for $z$ in it, with $s:=\|z-y\|$, $h(z)\in[h(y)-\eta Ls,h(y)+\eta Ls]$. The function $t\mapsto(t-Ls)_+^2t^{-(d+2)}$ increases and then decreases on $t>Ls$, so its minimum over this interval is attained at an end point, and integrating over the ball $B(y,h(y)/L)$ with $z-y=(h(y)/L)u$ gives $I(y)\ge K^\flat_d(\eta)/(L^dJ^\beta)$. If $y\in S_0$, then on $Q_y$ we have $Ls\le h(y)/4$, $h(z)\in[3h(y)/4,5h(y)/4]$, $(h(z)-Ls)^2\ge h(y)^2/4$ and $\beta=\beta_0$, so $I(y)\ge\beta_0(h(y)/(4L))^d(h(y)^2/4)(5h(y)/4)^{-(d+2)}/J^\beta=2^d/(L^dJ^\beta)\ge K^\flat_d(\eta)/(L^dJ^\beta)$. Where the integrand of $A(y)$ is positive, $h(z)>Ls$ and $h(z)\ge h(y)-Ls$, so $h(z)\ge\max(Ls,h(y)/2)$ and the integrand is at most $\beta_0\max(Ls,h(y)/2)^{-(d+1)}$; integrating, $A(y)\le c_A/(L^dJ^\beta h(y))\le c_A/(L^dJ^\beta\varepsilon)$. Minimizing over $b_+\ge0$ and using $(1-p)^2\le1$, with $Y^\beta:=L^dJ^\beta\varepsilon^2\ge Y$,
\[
2\sigma^2\,\mathrm{KL}_w(f,g)\ge(1-p)I(y)-\frac{(1-p)^2A(y)^2}p\ge\frac1{L^dJ^\beta}\Bigl[(1-p)K^\flat_d(\eta)-\frac{c_A^2}{pY^\beta}\Bigr].
\]
With $p:=c_A/\sqrt{K^\flat_d(\eta)Y^\beta}$ the bracket is $K^\flat_d(\eta)(1-2c_A/\sqrt{K^\flat_d(\eta)Y^\beta})\ge K^\flat_d(\eta)(1-\rho)$. This holds for every $g\in\mathrm{Alt}_\varepsilon(x^\ast)$, so $T^\ast_\varepsilon(f)\le2\sigma^2L^dJ^\beta/(K^\flat_d(\eta)(1-\rho))$. \qed

\emph{The sufficient conditions.} If $f$ is constant, $S_{\eta,\varepsilon}$ is the set of points within $5\varepsilon/L$ of $\partial\mathcal X$, so $J_\varepsilon(S)/J_\varepsilon\le10d\varepsilon/L$, and $L^dJ_\varepsilon\varepsilon^2=(L/\varepsilon)^d$. In the second case let $M:=\arg\max f$, which is compact, lies in the interior of $\mathcal X$, and on which $\nabla f=0$. Given $\eta$, choose $r>0$ such that $M_{3r}:=\{\mathrm{dist}(\cdot,M)\le3r\}$ lies in the interior of $\mathcal X$ and in the neighbourhood where $f$ is $C^1$, and $\|\nabla\Delta\|_1\le\eta L$ on $M_{3r}$; then $\Delta$ is $\eta L$-Lipschitz for the sup norm on every ball contained in $M_{3r}$. If $\mathrm{dist}(z,M)\le r$ and $5h(z)/L\le r$, then $B(z,5h(z)/L)\subset M_{2r}$ and $z\notin S$. So $h\ge\min(\delta_r,rL/5)$ on $S$, where $\delta_r>0$ is the minimum of $\Delta$ on $\{\mathrm{dist}(\cdot,M)\ge r\}$, and $J_\varepsilon(S)$ stays bounded. Finally, for $x^\ast\in M$ let $\omega(t):=\sup_{\|u-x^\ast\|\le t}\|\nabla\Delta(u)\|_1$, which tends to $0$ as $t\to0$, and let $t_\varepsilon$ be the largest $t\in\{2^{-k}r:k\ge0\}$ with $t\omega(t)\le\varepsilon$, which exists because $t\omega(t)\to0$. Then $\Delta\le\varepsilon$ on $B(x^\ast,t_\varepsilon)$, so $J_\varepsilon\ge(2t_\varepsilon)^d(2\varepsilon)^{-(d+2)}$ and $L^dJ_\varepsilon\varepsilon^2\ge2^{-2}(Lt_\varepsilon/\varepsilon)^d$. If $\omega(t)=0$ for some $t>0$, then $t_\varepsilon$ is bounded below and $t_\varepsilon/\varepsilon\to\infty$. Otherwise $t\omega(t)>0$ for every $t>0$, so $t_\varepsilon\to0$; then $t_\varepsilon<r$ for small $\varepsilon$, so $2t_\varepsilon\omega(2t_\varepsilon)>\varepsilon$ and $t_\varepsilon/\varepsilon>1/(2\omega(2t_\varepsilon))\to\infty$. In particular $J_\varepsilon\to\infty$ and $J_\varepsilon(S)/J_\varepsilon\to0$. \qed

\subsection{Proofs of \texorpdfstring{\cref{thm:Tstar1d,prop:Tstar2d}}{the results on the slope condition}}\label{app:Tstar1d}

Let $d=1$, $\mathcal X=[0,1]$, $f\in\mathcal G_L$, $\kappa\in(0,L]$ and $h:=\Delta+\kappa$, which is $L$-Lipschitz with $\kappa\le h\le2L$. Let
\[
m(y):=\min\{h(u):u\in\mathcal X,\ |u-y|\le h(y)/L\},\qquad\mu_\kappa(dy):=m(y)h(y)^{-4}dy,
\]
and $H_y(z):=(h(z)-L|z-y|)_+$, the difference between the max-type alternative $g_y$ and $f$ at $z$. The function $m$ is continuous, as the minimum of a continuous function over an interval whose end points depend continuously on $y$, and $\kappa\le m\le h$, so $\mu_\kappa$ is a finite measure with density at most $\kappa^{-3}$.

\begin{lemma}\label{lem:vis1d}
For every $z\in\mathcal X$, $\int H_y(z)^2\,\mu_\kappa(dy)\le8/(3L)$. The constant $8/3$ cannot be improved: if $f=-L(a-|\cdot-1/2|)_+$ with $a>0$ and $a+\kappa/L\le1/2$, the integral at $z=1/2$ equals $\frac2L\bigl(\frac43-\frac\kappa{La+\kappa}\bigr)$, which tends to $8/(3L)$ as $\kappa/(La)\to0$.
\end{lemma}

\emph{Proof.} Consider $y=z+t$ with $t>0$; the other side is symmetric. Let $t_e$ be the smaller of $h(z)/L$ and $\sup\{t:z+t\in\mathcal X\}$; the integrand vanishes for $t>t_e$. For $t\in[0,t_e]$ let $H(t):=h(z)-Lt=H_{z+t}(z)$ and $M(t):=\min\{h(z+s):t\le s\le t_e\}$, which is continuous and non-decreasing. Since $h$ is $L$-Lipschitz, $h(z+t)\ge H(t)$, and $h(z+t)\ge M(t)$. For $s\in[t,t_e]$, $s-t\le H(t)/L\le h(z+t)/L$, so the rest of the ray lies in the window of $z+t$ and $m(z+t)\le M(t)$. Hence the integrand $H^2mh^{-4}$ at $z+t$ is at most $H^2M\max(H,M)^{-4}$, that is, at most $M/H^2$ where $H>M$ and $H^2/M^3$ where $H\le M$. Since $H-M$ is continuous and strictly decreasing, $H(0)=h(z)\ge M(0)$ and $H(t_e)\le h(z+t_e)=M(t_e)$, there is $t_0\in[0,t_e]$ with $H(t_0)=M(t_0)\ge\kappa$, $H>M$ on $[0,t_0)$ and $H\le M$ on $[t_0,t_e]$. On $[0,t_0)$ the integrand is at most $M(t_0)H^{-2}$, whose integral is at most $M(t_0)/(LH(t_0))\le1/L$. On $[t_0,t_e]$ the integrand is at most $H^2/H(t_0)^3$, whose integral is at most $1/(3L)$. For the example, $m\equiv\kappa$, $h(1/2+t)=H(t)$ for $t\le a$ and $h(1/2+t)=\kappa$ for $a\le t\le a+\kappa/L$, which gives $\frac1L(1-\frac\kappa{La+\kappa})+\frac1{3L}$ on each side. \qed

\begin{lemma}\label{lem:mass1d}
$\mu_\kappa(\mathcal X)\ge J_\kappa/C_B$, where $J_\kappa=\int h^{-3}$ and $C_B=1784$.
\end{lemma}

\emph{Proof.} Let $G$ be the set of $y\in\mathcal X$ such that $h(u)\ge h(y)/2$ for all $u\in\mathcal X$ with $|u-y|\le2h(y)/L$, and $B:=\mathcal X\setminus G$. On $G$, $m\ge h/2$, so $\int_Gh^{-3}\le2\mu_\kappa(G)$. If $y\in B$, there is $u$ with $|u-y|\le2h(y)/L$ and $h(u)<h(y)/2$; iterating while the current point is in $B$, the heights at least halve and the steps sum to less than $4h(y)/L$, and the iteration stops because points with $h<2\kappa$ are in $G$. So every $y\in B$ has a point $g(y)\in G$ with $h(g(y))<h(y)/2$ and $|y-g(y)|<4h(y)/L$.

For $g\in G$ with $a:=h(g)$, let $N_g:=\mathcal X\cap[g-a/(2L),g+a/(2L)]$. For $v\in N_g$, $h(v)\in[a/2,3a/2]$ and the window of $v$ lies within $2a/L$ of $g$, so $m(v)\ge a/2$; with $|N_g|\ge a/(2L)$, which uses $a\le2L$, $\mu_\kappa(N_g)\ge\frac a2\cdot\frac a{2L}\cdot(3a/2)^{-4}=\frac4{81}a^{-2}L^{-1}$.

For $k\ge0$ let $B_k:=\{y\in B:h(y)\in[2^k\kappa,2^{k+1}\kappa)\}$, $A_k:=\{g\in G:h(g)<2^k\kappa\}$ and $R_k:=2^{k+3}\kappa/L$, so that $g(y)\in A_k$ and $|y-g(y)|<R_k$ for $y\in B_k$. Let $\mathcal N_k$ be a maximal $R_k$-separated subset of $A_k$. Then $B_k$ is covered by the intervals of length $4R_k$ centred at the points of $\mathcal N_k$, and
\[
\int_{B_k}h^{-3}\le(2^k\kappa)^{-3}4R_k|\mathcal N_k|=\frac{32\,|\mathcal N_k|}{(2^k\kappa)^2L}\le648\sum_{g\in\mathcal N_k}\Bigl(\frac{a_g}{2^k\kappa}\Bigr)^2\mu_\kappa(N_g),
\]
using $a_g:=h(g)$ and $\mu_\kappa(N_g)\ge\frac4{81}a_g^{-2}/L$; the sets $N_g$, $g\in\mathcal N_k$, are disjoint because $R_k>(a_g+a_{g'})/(2L)$. A point $v$ lies in at most one $N_g$ per level, and then $a_g\in[2h(v)/3,2h(v)]$ and $a_g<2^k\kappa$; so the weights $(a_g/2^k\kappa)^2$ at $v$ are less than $1$ and less than $9\cdot4^{-(k-k_0)}$, where $k_0$ is the smallest $k$ with $2^k\kappa>2h(v)/3$, and they sum to at most $1+1+\frac9{16}\cdot\frac43=\frac{11}4$. Hence $\int_Bh^{-3}\le648\cdot\frac{11}4\,\mu_\kappa(\mathcal X)=1782\,\mu_\kappa(\mathcal X)$, and $J_\kappa\le1784\,\mu_\kappa(\mathcal X)$. \qed

\emph{Proof of \cref{thm:Tstar1d}.} (a) Fix $\kappa\in(\varepsilon,L]$, $\varepsilon'\in(\varepsilon,\min(\kappa,L/2))$ and $\hat x\in\mathcal X_{\varepsilon'}$, and let $\pi$ be $\mu_\kappa$ restricted to $\{L|y-\hat x|>\varepsilon'\}$, normalized, with $Z$ the mass before normalization. Every $g_y$ in its support lies in $\mathrm{Alt}_{\varepsilon'}(\hat x)$, as in the proof of \cref{thm:Tstar}(b), and by \cref{lem:vis1d}, for every $w$, $\inf_{g\in\mathrm{Alt}_{\varepsilon'}(\hat x)}\mathrm{KL}_w(f,g)\le\int\mathrm{KL}_w(f,g_y)\pi(dy)\le4/(3\sigma^2LZ)$. Since the density of $\mu_\kappa$ is at most $\kappa^{-3}$, \cref{lem:mass1d} gives $LZ\ge LJ_\kappa/C_B-2\varepsilon'\kappa^{-3}$. Let $\varepsilon'\downarrow\varepsilon$ and then $\kappa\downarrow\varepsilon$; this is the first bound, which is trivial when the limiting bracket is not positive. If $LJ_\varepsilon\ge\frac83C_B\varepsilon^{-2}$, it is at least $\frac3{16}\sigma^2LJ_\varepsilon/C_B$; otherwise \cref{lem:param}(a) gives $\sigma^2/(2\varepsilon^2)>\frac3{16}\sigma^2LJ_\varepsilon/C_B$.
(b) We may assume $\E_f\tau<\infty$. As in the proof of \cref{thm:REG}, with the weight $\mu_\kappa$ in place of $(\Delta+\kappa)^{-(d+2)}$ and \cref{lem:vis1d} in place of \cref{lem:M1}(b), $\frac4{3\sigma^2L}\E_f\tau\ge\log\frac1{2\gamma}\mu_\kappa(\mathcal X)-\log\frac1\gamma\cdot\frac{2\varepsilon}{L\kappa^3}$; with \cref{lem:mass1d} and $\kappa\downarrow\varepsilon$, $\E_f\tau\ge\frac34\sigma^2[\log\frac1{2\gamma}LJ_\varepsilon/C_B-2\log\frac1\gamma\,\varepsilon^{-2}]$. Since $\log(1/(2\gamma))\ge\frac34\log(1/\gamma)$, this is at least $\frac1{16}\sigma^2\log(1/\gamma)LJ_\varepsilon/C_B$ if $LJ_\varepsilon\ge3C_B\varepsilon^{-2}$; otherwise \cref{lem:param}(b) gives $\E_f\tau\ge\sigma^2\log(1/(4\gamma))/(9\varepsilon^2)\ge\sigma^2\log(1/\gamma)/(18\varepsilon^2)>\sigma^2\log(1/\gamma)LJ_\varepsilon/(54C_B)$. For the quantile, the proof of \cref{thm:REG}(b) with the same changes and $\gamma'=\gamma$ gives $n_0\ge\frac34\sigma^2[\frac{11}{16}\log\frac1\gamma\,LJ_\varepsilon/C_B-2\log\frac1\gamma\,\varepsilon^{-2}]$, since $(1-\gamma)\log(1/\gamma)-\log2\ge\frac{11}{16}\log(1/\gamma)$; this is at least $\sigma^2\log(1/\gamma)LJ_\varepsilon/(64C_B)$ if $LJ_\varepsilon\ge3C_B\varepsilon^{-2}$, and otherwise \cref{lem:param}(b) gives $n_0\ge\sigma^2[(1-\gamma)\log(1/\gamma)-2\log2]/(9\varepsilon^2)\ge7\sigma^2\log(1/\gamma)/(144\varepsilon^2)>\sigma^2\log(1/\gamma)LJ_\varepsilon/(64C_B)$. \qed

\emph{Proof of \cref{prop:Tstar2d}.} The lower bound is \cref{lem:param}(a). The maximum $L/2$ of $f$ is attained on the boundary of the cube, and $f(c)=0$. Let $\hat x$ be a maximizer and $w:=\frac12\delta_c+\frac12\delta_{\hat x}$, and let $g\in\mathrm{Alt}_\varepsilon(\hat x)$. If $g(\hat x)\le f(\hat x)-\varepsilon/2$, then $\mathrm{KL}_w(f,g)\ge\varepsilon^2/(16\sigma^2)$. Otherwise some $y$ has $g(y)>L/2+\varepsilon/2$, and then $g(c)\ge g(y)-L\|y-c\|>\varepsilon/2=f(c)+\varepsilon/2$, which again gives $\mathrm{KL}_w(f,g)\ge\varepsilon^2/(16\sigma^2)$. So $1/T^\ast_\varepsilon(f)\ge\varepsilon^2/(16\sigma^2)$; this part holds for $d=1$ as well. Finally $\Delta=L(1/2-\|\cdot-c\|)$, and integrating over the shells $\|x-c\|=s\in[1/4,1/2]$,
\[
J_\varepsilon\ge d2^d4^{-(d-1)}\int_0^{1/4}\frac{du}{(Lu+\varepsilon)^{d+2}}=\frac{d\,2^{2-d}}{(d+1)L}\Bigl[\varepsilon^{-(d+1)}-\Bigl(\frac L4+\varepsilon\Bigr)^{-(d+1)}\Bigr]\ge\frac{2^{-d}}{L\varepsilon^{d+1}},
\]
using $L/4+\varepsilon\ge2\varepsilon$, $1-2^{-(d+1)}\ge1/2$ and $2d/(d+1)\ge1$. \qed

\subsection{Proof of \texorpdfstring{\cref{prop:localnoisy}}{the bound under a local slope margin}}\label{app:localnoisy}

Let $\kappa\in(\varepsilon,(1-\lambda_0)\delta_0)$, $\delta_1(\kappa):=((1-\lambda_0)\delta_0-\kappa)/(2-\lambda_0)$, $\mathcal Y_\kappa:=\{\Delta<\delta_1(\kappa)\}$ and $J_\kappa(\mathcal Y_\kappa):=\int_{\mathcal Y_\kappa}(\Delta+\kappa)^{-(d+2)}$. By \cref{lem:segment}, for $y\in\mathcal Y_\kappa$ and $z\in\mathcal X$ with $H_y(z)>0$, that is $\|z-y\|<r_z$, $|\Delta(z)-\Delta(y)|\le\lambda_0L\|z-y\|$; so the proof of \cref{lem:M1}(b) gives $\int_{\mathcal Y_\kappa}H_y(z)^2(\Delta(y)+\kappa)^{-(d+2)}dy\le K'_d(\lambda_0)/L^d$ for every $z\in\mathcal X$.

Fix $\varepsilon'\in(\varepsilon,\min(\kappa,L/2))$ and $\hat x$ with $\Delta(\hat x)\le\varepsilon'$, and let $Z$ be the mass of $(\Delta(y)+\kappa)^{-(d+2)}dy$ on $\mathcal Y_\kappa\cap\{L\|y-\hat x\|>\varepsilon'\}$; since the excluded ball has volume at most $(2\varepsilon'/L)^d$, $L^dZ\ge L^dJ_\kappa(\mathcal Y_\kappa)-2^d\varepsilon'^d\kappa^{-(d+2)}$. If $Z>0$, the normalized restriction $\pi$ of this measure is carried by locations $y$ with $g_y\in\mathrm{Alt}_{\varepsilon'}(\hat x)$, as in the proof of \cref{thm:Tstar}(b), and for every $w$
\[
\inf_{g\in\mathrm{Alt}_{\varepsilon'}(\hat x)}\mathrm{KL}_w(f,g)\le\int\mathrm{KL}_w(f,g_y)\,\pi(dy)\le\frac{K'_d(\lambda_0)}{2\sigma^2L^dZ}.
\]
Hence $\mathcal D_{\varepsilon'}\le K'_d(\lambda_0)/(2\sigma^2[L^dJ_\kappa(\mathcal Y_\kappa)-2^d\varepsilon'^d\kappa^{-(d+2)}])$ whenever the bracket is positive. Let $\varepsilon'\downarrow\varepsilon$, using \cref{lem:rightcont}, and then $\kappa\downarrow\varepsilon$: $\mathcal Y_\kappa$ increases to $\{\Delta<\delta_1\}$ and the integrand increases, so $J_\kappa(\mathcal Y_\kappa)\to J^{\mathrm{loc}}_\varepsilon$ by monotone convergence, and $T^\ast_\varepsilon(f)\ge2\sigma^2[L^dJ^{\mathrm{loc}}_\varepsilon-2^d\varepsilon^{-2}]/K'_d(\lambda_0)$, which is trivial if the bracket is not positive. The combination with \cref{lem:param}(a) in the proof of the second bound of \cref{thm:Tstar}(b) uses only $L^dJ_\varepsilon\varepsilon^2$; with $J^{\mathrm{loc}}_\varepsilon$ in place of $J_\varepsilon$ it gives the first bound.

For the algorithms, the proof of \cref{thm:REG} with the weight $(\Delta(y)+\kappa)^{-(d+2)}$ restricted to $\mathcal Y_\kappa$ gives both parts of \cref{thm:REG} with $K'_d(\lambda_0)$ in place of $K'_d(\lambda)$ and $J_\kappa(\mathcal Y_\kappa)$ in place of $J_\kappa$, the subtracted terms being unchanged. Letting $\kappa\downarrow\varepsilon$ and combining with \cref{lem:param}(b) as in the proof of \cref{cor:REG}, which also uses only $L^dJ_\varepsilon\varepsilon^2$, gives the last two bounds.

Finally $\int_{\{\Delta\ge\delta_1\}}(\Delta+\varepsilon)^{-(d+2)}\le\delta_1^{-(d+2)}$, and the ball $B(x^\ast,\varepsilon/L)$ around a maximizer meets $\mathcal X$ in volume at least $(\varepsilon/L)^d$, with $\Delta\le\varepsilon$ on it, so $J_\varepsilon\ge2^{-(d+2)}L^{-d}\varepsilon^{-2}$; together these give the bound on $J^{\mathrm{loc}}_\varepsilon/J_\varepsilon$. \qed

\subsection{A time-uniform deviation bound}\label{app:mix}

\begin{lemma}\label{lem:mix}
Let $S\subset\mathcal X$ be finite with $k$ points, let the queries $x_t\in S$ be predictable, let the noise be $\sigma^2$-sub-Gaussian given the past and the query, let $g$ be the function observed, and let $N_t(x)$ and $\bar Y_t(x)$ be the number and the mean of the observations at $x$ up to time $t$. For ${\mathsf J}\ge1$ and $u>0$ let
\[
\mathcal B(t,u):=\Bigl(1+\frac1{\mathsf J}\Bigr)\Bigl[u+k\Bigl(\frac12\log(1+e{\mathsf J})+2\log(2+\log t)\Bigr)\Bigr].
\]
Then $\Prob\bigl\{\exists t\ge1:\ \sum_{x:N_t(x)\ge1}N_t(x)(\bar Y_t(x)-g(x))^2/(2\sigma^2)\ge\mathcal B(t,u)\bigr\}\le e^{-u}$.
\end{lemma}

This is the standard construction of time-uniform bounds under adaptive sampling, a product over the points of mixture martingales with a prior over scales \citep{kaufmann2021mix}; we give the proof to fix the constants.

\emph{Proof.} For $j\ge0$ let $\rho_j:={\mathsf J}e^{-j}$ and $\pi_j:=1/((j+1)(j+2))$, so that $\sum_j\pi_j=1$. For $x\in S$ let $s_N(x)$ be the sum of the first $N$ centred observations at $x$ and
\[
M^x_N:=\sum_{j\ge0}\pi_j(1+\rho_jN)^{-1/2}\exp\Bigl(\frac{\rho_js_N(x)^2}{2\sigma^2(1+\rho_jN)}\Bigr)=\sum_{j\ge0}\pi_j\,\E_{\theta\sim N(0,\rho_j\sigma^2)}\exp\Bigl(\frac{\theta s_N(x)}{\sigma^2}-\frac{N\theta^2}{2\sigma^2}\Bigr),
\]
the equality being a Gaussian integral. For fixed $\theta$ the conditional expectation of $\exp(\theta\zeta/\sigma^2-\theta^2/(2\sigma^2))$ given the past and the query is at most $1$. Let $M_t:=\prod_{x\in S}M^x_{N_t(x)}$, so that $M_0=1$. Given the past and the query $x_{t+1}$, only the factor of $x_{t+1}$ changes, and by Tonelli's theorem its conditional expectation is at most its current value; so $M_t$ is a non-negative supermartingale, and by Ville's inequality $\Prob\{\exists t:M_t\ge e^u\}\le e^{-u}$. On the complement, fix $t$ and $x$ with $N:=N_t(x)\ge1$ and take $j:=\lfloor\log N\rfloor$, so that $\rho_jN\in[{\mathsf J},e{\mathsf J})$ and $\pi_j\ge(2+\log N)^{-2}$. Keeping the term $j$ of the sum,
\begin{align*}
\frac{N(\bar Y_t(x)-g(x))^2}{2\sigma^2}&=\frac{s_N^2}{2\sigma^2N}=\frac{1+\rho_jN}{\rho_jN}\cdot\frac{\rho_js_N^2}{2\sigma^2(1+\rho_jN)}\\
&\le\Bigl(1+\frac1{\mathsf J}\Bigr)\Bigl[\log M^x_N+\frac12\log(1+e{\mathsf J})+2\log(2+\log N)\Bigr],
\end{align*}
and the bracket is non-negative. Sum over $x$ with $N_t(x)\ge1$ and use $\sum_x\log M^x_{N_t(x)}=\log M_t<u$ and $N_t(x)\le t$; the resulting inequality is strict, which gives the event with $\ge$. \qed

\subsection{The algorithm \texorpdfstring{$\mathcal A^{\mathrm{GK}}$}{A-GK} and the proof of \texorpdfstring{\cref{thm:GKub}}{the asymptotic upper bound}}\label{app:GKub}

\paragraph{Parameters.} Let $\ell:=\log(1/\gamma)\ge e^e$. Let $m:=\lceil\ell^{1/(4d)}\rceil$ and let $S$ be the set of the centres of the $m^d$ cubes of side $1/m$, so that $k:=m^d\le2^d\ell^{1/4}$ and every point of $\mathcal X$ is within $r:=1/(2m)$ of $S$. Let $n_0:=\lceil\ell^{1/2}\rceil$, $\delta:=\ell^{-1/8}$, $\bar\delta:=2\delta+Lr$, $\varpi:=1/\ell$, ${\mathsf J}:=\lceil\log\ell\rceil$ and $R:={\mathsf J}^2k$; $\mathcal B$ is as in \cref{lem:mix}. For a probability vector $w$ on $S$, a function $\psi$ on $S$ and $\hat x\in S$ let
\[
\Phi(w,\psi,\hat x):=\inf_{g\in\mathrm{Alt}_\varepsilon(\hat x)}\sum_{x\in S}w(x)\frac{(\psi(x)-g(x))^2}{2\sigma^2},
\]
which is finite because $\varepsilon<L/2$.

\paragraph{Stopping rule.} After every observation, let
\[
Z_t(\hat x):=\inf_{g\in\mathrm{Alt}_\varepsilon(\hat x)}\sum_{x\in S}N_t(x)\frac{(\bar Y_t(x)-g(x))^2}{2\sigma^2},
\]
the terms with $N_t(x)=0$ being zero. If there is a current candidate $\hat x$ and $Z_t(\hat x)\ge\mathcal B(t,\ell)$, stop and recommend $\hat x$.

\paragraph{Sampling rule.} In rounds $\mathsf r=1,2,\dots$:
\begin{enumerate}
\item[(E)] \emph{Explore}: sample every $x\in S$ until $N(x)\ge n_{\mathsf r}:=2^{\mathsf r-1}n_0$.
\item[(P)] \emph{Plug in}: let $\hat f_{\mathsf r}(x):=\bar Y(x)$ on $S$ and $\hat S_{\mathsf r}:=\{\hat x\in S:\max_S\hat f_{\mathsf r}-\hat f_{\mathsf r}(\hat x)\le\varepsilon-\bar\delta\}$. If $\hat S_{\mathsf r}\neq\emptyset$, choose $(\hat x_{\mathsf r},w_{\mathsf r})$ with $\hat x_{\mathsf r}\in\hat S_{\mathsf r}$ and $\Phi(w_{\mathsf r},\hat f_{\mathsf r},\hat x_{\mathsf r})\ge(1-1/{\mathsf J})\sup\{\Phi(w,\hat f_{\mathsf r},\hat x):\hat x\in\hat S_{\mathsf r},\ w\}$; otherwise let $\hat x_{\mathsf r}\in S$ be arbitrary and $w_{\mathsf r}$ uniform. Let $\hat D_{\mathsf r}:=\max(\Phi(w_{\mathsf r},\hat f_{\mathsf r},\hat x_{\mathsf r}),\varpi)$ and $w'_{\mathsf r}:=(1-1/{\mathsf J})w_{\mathsf r}+1/({\mathsf J}k)$. The candidate is now $\hat x_{\mathsf r}$.
\item[(T)] \emph{Track}: for at most ${\mathsf T}_{\mathsf r}:=2^{\mathsf r}\lceil4\ell/\hat D_{\mathsf r}\rceil$ observations, sample in blocks, each block sampling every $x\in S$ exactly $\lceil Rw'_{\mathsf r}(x)\rceil$ times; the last block may be incomplete.
\end{enumerate}

\emph{Correctness.} Let $g_0\in\mathcal G_L$ be the function observed. If the algorithm stops at time $t$ with a recommendation $\hat x$ that is not $\varepsilon$-optimal for $g_0$, then $g_0\in\mathrm{Alt}_\varepsilon(\hat x)$, so $\sum_xN_t(x)(\bar Y_t(x)-g_0(x))^2/(2\sigma^2)\ge Z_t(\hat x)\ge\mathcal B(t,\ell)$; by \cref{lem:mix} with $g=g_0$ and $u=\ell$, this has probability at most $\gamma$. The bound holds for all times, candidates and sampling rules at once. \qed

\emph{Sample complexity.} Fix $f$; ``$\gamma$ small enough'' may depend on $f$, $\varepsilon$, $L$, $\sigma$ and $d$. We analyse the run continued after $\tau$, so that all events below are defined on every outcome; $\tau$ is the first time at which the stopping rule holds. Write $\Phi_{\mathsf r}:=\Phi(w_{\mathsf r},f,\hat x_{\mathsf r})$, with $f$ restricted to $S$.

\emph{Step 1 (good estimates).} Let $G_{\mathsf r}:=\{\max_{x\in S}|\hat f_{\mathsf r}(x)-f(x)|\le\delta\}$. The observations at a fixed $x$, in the order of their collection, have conditionally $\sigma^2$-sub-Gaussian centred noise, so Ville's inequality applied to $\exp(\theta s_N-N\theta^2\sigma^2/2)$ with $\theta=\delta/\sigma^2$ and with $\theta=-\delta/\sigma^2$ gives $\Prob\{\exists N\ge n:|s_N/N|>\delta\}\le2e^{-n\delta^2/(2\sigma^2)}$, for random and adaptive sample counts as well. Since $n_{\mathsf r}\delta^2\ge2^{\mathsf r-1}\ell^{1/4}$, $\Prob(G^c_{\mathsf r})\le2k\exp(-2^{\mathsf r-2}\ell^{1/4}/\sigma^2)$.

\emph{Step 2 (on $G_{\mathsf r}$ the candidate is correct and the plug-in value is nearly optimal).}
(i) Since $f^\ast\le\max_Sf+Lr$, every $\hat x\in\hat S_{\mathsf r}$ satisfies $f^\ast-f(\hat x)\le\max_S\hat f_{\mathsf r}+\delta+Lr-\hat f_{\mathsf r}(\hat x)+\delta\le\varepsilon$.
(ii) Applying $(p+q)^2\le(1+\delta)p^2+(1+1/\delta)q^2$ pointwise and taking infima, for every $w$ and $\hat x$, $\Phi(w,\hat f_{\mathsf r},\hat x)\le(1+\delta)\Phi(w,f,\hat x)+(1+\delta)\delta/(2\sigma^2)$, and the same with $f$ and $\hat f_{\mathsf r}$ exchanged.
(iii) $S^-:=\{\hat x\in S:f^\ast-f(\hat x)\le\varepsilon-2\bar\delta\}\subset\hat S_{\mathsf r}$, because $\max_S\hat f_{\mathsf r}-\hat f_{\mathsf r}(\hat x)\le f^\ast-f(\hat x)+2\delta$; and $S^-\neq\emptyset$ for $\gamma$ small enough, since it contains a point of $S$ within $r$ of a maximizer.
Combining, with $D^S:=\sup\{\Phi(w,f,\hat x):\hat x\in S^-,\ w\}$, on $G_{\mathsf r}$
\[
\Phi_{\mathsf r}\ \ge\ D_\gamma:=\frac1{1+\delta}\Bigl\{\frac{1-1/{\mathsf J}}{1+\delta}\Bigl[D^S-\frac{(1+\delta)\delta}{2\sigma^2}\Bigr]-\frac{(1+\delta)\delta}{2\sigma^2}\Bigr\}.
\]

\emph{Step 3 (grid approximation).} We show $D^S\ge[\mathcal D_{\varepsilon-3\bar\delta}-(1+1/r)2L^2r^2/\sigma^2]/(1+r)$, so that $\liminf_{\gamma\to0}D_\gamma\ge\mathcal D_{\varepsilon-}$; only this direction is used. In general the limit points of $D_\gamma$ lie in $[\mathcal D_{\varepsilon-},\mathcal D_\varepsilon]$, since $D_\gamma\le D^S\le\mathcal D_\varepsilon$, a probability vector on $S$ being an element of $\mathcal M_1(\mathcal X)$. Let $\hat x_0\in\mathcal X_{\varepsilon-3\bar\delta}$ and $w\in\mathcal M_1(\mathcal X)$, let $q:\mathcal X\to S$ map every point to a nearest point of $S$ (a Borel map, ties broken lexicographically), and let $\hat x:=q(\hat x_0)$ and $w_S:=q_\#w$. Then $f^\ast-f(\hat x)\le\varepsilon-3\bar\delta+Lr\le\varepsilon-2\bar\delta$, so $\hat x\in S^-$, and $\mathrm{Alt}_\varepsilon(\hat x)\subset\mathrm{Alt}_{\varepsilon-Lr}(\hat x_0)$. For $g\in\mathcal G_L$, $|(f-g)(z)-(f-g)(q(z))|\le2Lr$, so $\int(f-g)^2dw\le(1+r)\sum_Sw_S(f-g)^2+(1+1/r)4L^2r^2$. Taking the infimum over $g\in\mathrm{Alt}_\varepsilon(\hat x)$ and using the inclusion,
\[
\Phi(w_S,f,\hat x)\ \ge\ \frac1{1+r}\Bigl[\inf_{g\in\mathrm{Alt}_{\varepsilon-Lr}(\hat x_0)}\mathrm{KL}_w(f,g)-\Bigl(1+\frac1r\Bigr)\frac{2L^2r^2}{\sigma^2}\Bigr].
\]
Take the supremum over $w$ and $\hat x_0$, and use $\mathcal D(\varepsilon-3\bar\delta,\varepsilon-Lr)\ge\mathcal D_{\varepsilon-3\bar\delta}$, which holds because $\bar\delta\ge Lr$ and $\mathcal D$ is non-decreasing in its second argument. As $\gamma\to0$, $\delta$, $r$, $\bar\delta$ and $1/{\mathsf J}$ tend to zero and $\mathcal D_{\varepsilon-3\bar\delta}\to\mathcal D_{\varepsilon-}>0$.

\emph{Step 4 (tracking).} A block has length at most $R+k$, so after $s$ tracking observations of round $\mathsf r$ at least $s/(R+k)-1$ blocks are complete and $N(x)\ge(s/(R+k)-1)Rw'_{\mathsf r}(x)$. For $s\ge {\mathsf J}^3k={\mathsf J}R$, $R/(R+k)-R/s\ge(1+{\mathsf J}^{-2})^{-1}-{\mathsf J}^{-1}\ge1-2/{\mathsf J}$. Since $w'_{\mathsf r}\ge(1-1/{\mathsf J})w_{\mathsf r}$, $(1-2/{\mathsf J})(1-1/{\mathsf J})\ge1-3/{\mathsf J}$ and earlier observations only increase $N$, at such a time $t$
\[
A_t:=\inf_{g\in\mathrm{Alt}_\varepsilon(\hat x_{\mathsf r})}\sum_{x\in S}N_t(x)\frac{(f(x)-g(x))^2}{2\sigma^2}\ \ge\ \Bigl(1-\frac3{\mathsf J}\Bigr)s\,\Phi_{\mathsf r}.
\]

\emph{Step 5 (growth of the statistic).} Let $V_t:=\sum_xN_t(x)(\bar Y_t(x)-f(x))^2/(2\sigma^2)$. With the weighted norm $\|h\|_t:=(\sum_xN_t(x)h(x)^2/(2\sigma^2))^{1/2}$, $\|\bar Y_t-g\|_t\ge\|f-g\|_t-\|\bar Y_t-f\|_t$ for every $g$, and taking the infimum over $g\in\mathrm{Alt}_\varepsilon(\hat x_{\mathsf r})$ gives $\sqrt{Z_t(\hat x_{\mathsf r})}\ge\sqrt{A_t}-\sqrt{V_t}$. Let $U:=\inf\{u\ge0:V_t\le\mathcal B(t,u)\ \forall t\}$; by \cref{lem:mix} with $g=f$, $\Prob\{U>u\}\le e^{-u}$, so $\E U\le1$, and $V_t\le\mathcal B(t,U)$ for all $t$. Since ${\mathsf T}_{\mathsf r'}\le2^{\mathsf r'}(4\ell^2+1)$, all observations up to the end of round $\mathsf r$ number at most $\bar t_{\mathsf r}:=2^{\mathsf r+1}Q$, $Q:=kn_0+4\ell^2+1$. Hence the algorithm has stopped by the $s$-th tracking observation of round $\mathsf r$ as soon as $s\ge {\mathsf J}^3k$ and $(1-3/{\mathsf J})s\Phi_{\mathsf r}\ge(\sqrt{\mathcal B(\bar t_{\mathsf r},\ell)}+\sqrt{\mathcal B(\bar t_{\mathsf r},U)})^2$.

\emph{Step 6 (main term).} Let $s^\ast:=\max\{{\mathsf J}^3k,\lceil(\sqrt{a}+\sqrt{b})^2/((1-3/{\mathsf J})\Phi_1)\rceil\}$ with $a:=\mathcal B(\bar t_1,\ell)$ and $b:=\mathcal B(\bar t_1,U)$. On $G_1\cap\{s^\ast\le {\mathsf T}_1\}$, $\tau\le kn_0+s^\ast$. Now $a=\ell(1+o(1))$, because $\ell/{\mathsf J}$, $k\log(1+e{\mathsf J})$ and $k\log(2+\log\bar t_1)$ are $o(\ell)$ ($k=O(\ell^{1/4})$, $\bar t_1=O(\ell^2)$); $\E b=o(\ell)$; $kn_0=O(\ell^{3/4})$ and ${\mathsf J}^3k=O(\ell^{1/4}\log^3\ell)$. By the Cauchy--Schwarz inequality, $\E(\sqrt a+\sqrt b)^2\le a+2\sqrt{a\E b}+\E b=\ell(1+o(1))$, so with Steps~2 and~3
\[
\E[\tau;\,G_1,\ s^\ast\le {\mathsf T}_1]\ \le\ \frac{\ell(1+o(1))}{(1-3/{\mathsf J})D_\gamma}+o(\ell)\ \le\ \frac{\ell(1+o(1))}{\mathcal D_{\varepsilon-}} .
\]

\emph{Step 7 (the other events).} Let $\gamma$ be small enough that $3\bar\delta<\varepsilon$, ${\mathsf J}\ge60$, $\delta\le1/2$, $D_\gamma\ge\mathcal D_{\varepsilon-}/2$, $(1+\delta)\delta/(2\sigma^2)\le\mathcal D_{\varepsilon-}/4$, $\varpi\le\mathcal D_{\varepsilon-}$, $\ell\sigma^2/L^2\ge {\mathsf J}^3k$ and $E_1\le0.2\ell$, with $E_{\mathsf r}$ as defined below; none of these conditions depends on the round index $\mathsf r$. On $G_{\mathsf r}$, $\Phi_{\mathsf r}\ge D_\gamma\ge\mathcal D_{\varepsilon-}/2$, so Step~2(ii) gives $\Phi(w_{\mathsf r},\hat f_{\mathsf r},\hat x_{\mathsf r})\le(1+\delta)\Phi_{\mathsf r}+\mathcal D_{\varepsilon-}/4\le2\Phi_{\mathsf r}$, and $\varpi\le2\Phi_{\mathsf r}$; hence $\hat D_{\mathsf r}\le2\Phi_{\mathsf r}$ and $(1-3/{\mathsf J}){\mathsf T}_{\mathsf r}\Phi_{\mathsf r}\ge(1-3/{\mathsf J})2^{\mathsf r+1}\ell\ge1.9\cdot2^{\mathsf r}\ell$. Moreover $\Phi_{\mathsf r}\le2L^2/\sigma^2$ by the bound at the beginning of this appendix, so ${\mathsf T}_{\mathsf r}\ge4\ell/\hat D_{\mathsf r}\ge2\ell/\Phi_{\mathsf r}\ge\ell\sigma^2/L^2\ge {\mathsf J}^3k$, and Step~5 applies with $s={\mathsf T}_{\mathsf r}$. If $G_{\mathsf r}$ holds and round $\mathsf r$ ends without stopping, Step~5 therefore gives
\[
1.9\cdot2^{\mathsf r}\ell<\bigl(\sqrt{\mathcal B(\bar t_{\mathsf r},\ell)}+\sqrt{\mathcal B(\bar t_{\mathsf r},U)}\bigr)^2\le2(1+1/{\mathsf J})(\ell+U+2E_{\mathsf r}),
\]
with $E_{\mathsf r}:=k(\frac12\log(1+e{\mathsf J})+2\log(2+\log\bar t_{\mathsf r}))=O(\ell^{1/4}(\log\log\ell+\log(\mathsf r+2)))$. Since $\bar t_{\mathsf r+1}=2\bar t_{\mathsf r}$ and $\log(2+x+\log2)\le2\log(2+x)$ for $x\ge0$, $E_{\mathsf r+1}\le2E_{\mathsf r}$, so $E_1\le0.2\ell$ gives $2E_{\mathsf r}\le0.2\cdot2^{\mathsf r}\ell$ for every $\mathsf r\ge1$; since $0.95/(1+1/{\mathsf J})\ge0.934$ and $2^{-\mathsf r}\le1/2$,
\[
U\ >\ 2^{\mathsf r}\ell\Bigl[\frac{0.95}{1+1/{\mathsf J}}-2^{-\mathsf r}-0.2\Bigr]\ \ge\ 0.23\cdot2^{\mathsf r}\ell,
\]
an event of probability at most $\gamma^{0.2\cdot2^{\mathsf r}}$. Let $R_{\mathsf r}$ be the event that the algorithm has not stopped by the end of round $\mathsf r$, and $p_{\mathsf r}:=\Prob(R_{\mathsf r})$; then $p_{\mathsf r}\le2k\exp(-2^{\mathsf r-2}\ell^{1/4}/\sigma^2)+\gamma^{0.2\cdot2^{\mathsf r}}$, and $\Prob\{G_1,\ s^\ast>{\mathsf T}_1\}\le\gamma^{0.4}$: since ${\mathsf T}_1\ge {\mathsf J}^3k$, on $G_1\cap\{s^\ast>{\mathsf T}_1\}$ the ceiling in $s^\ast$ exceeds ${\mathsf T}_1$, so $(1-3/{\mathsf J}){\mathsf T}_1\Phi_1<(\sqrt a+\sqrt b)^2$, and the two displays above with $\mathsf r=1$ give $U>0.46\ell$. Every round ends by time $\bar t_{\mathsf r}$, so $\tau\le\bar t_1+\sum_{\mathsf r\ge2}\bar t_{\mathsf r}\ind_{R_{\mathsf r-1}}$ on every outcome, and with $A:=G_1\cap\{s^\ast\le {\mathsf T}_1\}$
\[
\E_f\tau\le\E[\tau;A]+\bar t_1\Prob(A^c)+\sum_{\mathsf r\ge2}\bar t_{\mathsf r}\,p_{\mathsf r-1},\qquad\Prob(A^c)\le\Prob(G_1^c)+\gamma^{0.4}.
\]
The last two terms are at most a constant times $Q[k\exp(-\ell^{1/4}/(2\sigma^2))+\gamma^{0.4}]$ with $Q=O(\ell^2)$, which tends to zero. So $\limsup\E_f\tau/\ell\le1/\mathcal D_{\varepsilon-}=T^\ast_\varepsilon(f)$, by \cref{lem:rightcont}(c). For the probability statement, on $G_1\cap\{U\le\sqrt\ell\}$ we have $b=o(\ell)$, so $(\sqrt a+\sqrt b)^2/((1-3/{\mathsf J})\Phi_1)=\ell(1+o(1))/\Phi_1$, while ${\mathsf T}_1\ge8\ell/\hat D_1\ge4\ell/\Phi_1$; hence $s^\ast\le {\mathsf T}_1$ and $\tau\le kn_0+s^\ast\le\ell(1+o(1))/\mathcal D_{\varepsilon-}$, and $\Prob(G_1^c)+e^{-\sqrt\ell}\to0$. \qed

\subsection{Proof of \texorpdfstring{\cref{cor:exact}}{the exact asymptotic complexity}}

The lower bound is \cref{thm:GKlb}, applied to algorithms $A_\gamma$ with $\E_f\tau(A_\gamma)\le\inf_A\E_f\tau+1$; the upper bound is \cref{thm:GKub}, since $\mathcal A^{\mathrm{GK}}$ is $(\varepsilon,\gamma)$-PAC for every small $\gamma$. Both bounds equal $T^\ast_\varepsilon(f)$, by \cref{lem:rightcont}; the last display combines \cref{thm:Tstar}(a) and (b). \qed

\section{Proofs for the tree-search devices and the anytime algorithm}\label{app:anytime}

\subsection{Proof of \texorpdfstring{\cref{lem:far}}{the far-subtree lemma}}\label{app:far}

Every cell outside $\mathcal N$ of depth at least $h_0$ has a unique far root, and since no child of a cell outside $\mathcal N$ is in $\mathcal N$, all cells on the path from the far root to the cell are outside $\mathcal N$. (a) Let $u\in\mathcal R$ have depth $j$. It has at most $2^{di}$ descendants $i$ levels below it, each of cost $2^dn_{j+i+1}\le8^ic(u)$, and such a descendant is reached only if the $i+1$ independent events $\mathrm{Pass}$ on the path from $u$ to it hold, which has probability at most $q^{i+1}$. Hence the expected cost of the reached cells with far root $u$ is at most $\sum_{i\ge0}2^{di}8^iq^{i+1}c(u)=qc(u)/(1-x)$; sum over $u$. (b) A far root of depth $h_0$ exists only if $\iota=1$; there are at most $2^{dh_0}$ of them, each of cost $2^dn_{h_0+1}\le8\cdot2^dn_{h_0}$. A far root of depth $j>h_0$ has its parent in $\mathcal N$, so there are at most $2^d|\mathcal N_{j-1}|$ of them, $\mathcal N_{j-1}$ being the cells of $\mathcal N$ of depth $j-1$, each of cost $2^dn_{j+1}\le8\cdot2^dn_j$. Summing, $\sum_{u\in\mathcal R}c(u)\le8\cdot2^d[\iota2^{dh_0}n_{h_0}+\sum_j2^d|\mathcal N_{j-1}|n_j]$, and $\sum_j2^d|\mathcal N_{j-1}|n_j=\sum_{v\in\mathcal N}c(v)$. \qed

\subsection{Proof of \texorpdfstring{\cref{thm:noisyUB}}{the anytime upper bound}}\label{app:noisyUB}

Write $a:=a_\infty$. \emph{Coupling.} Give every cell two independent streams of observations at its centre, an exploration stream and a validation stream, independent across cells. When $\mathcal A^\infty$ evaluates $v$ it uses the first $n_{h(v)}$ observations of the exploration stream; when it makes an attempt at $v$ with counter value $j$ it uses the first $m_{h(v),j}$ observations of the validation stream of $v$. Each call depends only on its parameter and is independent of the earlier calls, so this does not change the law of the run. Since every cell is validated at most once, before $v$ is validated the algorithm does not read its validation stream $V_v$; so the event that $v$ is the cell of the $j$-th attempt at depth $h$ is determined by the other streams and is independent of $V_v$, and for every event $F$ determined by the first $m_{h,j}$ observations of $V_v$ the two events are independent.

Since $\ell_h\ge\ell_0=\log(\pi^2/(3\gamma))\ge\log(8\pi^2/3)>3.27$ and $(a^2-1)\ell_0=(d+8)\log2$, we have $e^{-a^2\ell_h}\le\beta_h2^{-(d+8)}$, and $a$ and $C_\xi$ are bounded uniformly in $\gamma\le1/8$. Gaussian tails give $\Prob\{\bar y_v-f(x_v)<-w_h\}\le\beta_h$ and $\Prob\{|\bar y_v-f(x_v)|>aw_h\}\le2e^{-a^2\ell_h}$ for a cell of depth $h$, and, for the mean $\hat\mu$ of the first $m_{h,j}$ observations of a validation stream at $x$, each of $\Prob\{\hat\mu-f(x)>Lr_h\}$ and $\Prob\{\hat\mu-f(x)<-Lr_h\}$ is at most $e^{-m_{h,j}(Lr_h)^2/(2\sigma^2)}\le\gamma_{h,j}2^{-(d+10)}$. All these probabilities vanish if $\sigma=0$.

\emph{Part (a).} Before any update, $\xi=L\ge\max g-g(\hat x)$. Let $x^\ast_g$ maximize $g$ and let $v_0\supset v_1\supset\cdots$ be the cells containing it, chosen by a fixed rule. Let $A_1:=\{\bar y_{v_h}\ge g(x_{v_h})-w_h\ \forall h\}$, so that $\Prob(A_1^c)\le\sum_h\beta_h=\gamma/2$. At every round the deepest evaluated cell of the path is active, and on $A_1$ its $\mathrm{UCB}$ is at least $g(x_{v_h})+Lr_h\ge\max g$; so $M\ge\max g$ at every round. Let $A_2$ be the event that every attempt, at a cell $v$ of depth $h$, has $\hat\mu\le g(x_v)+Lr_h$. Summing the independence bound over the cells, at most one of which carries the $j$-th attempt at depth $h$, and over $(h,j)$ gives $\Prob(A_2^c)\le\frac\gamma2 2^{-(d+10)}$. On $A_1\cap A_2$ every recorded $\mathrm{LCB}_v$ is at most $g(x_v)$, so every value $M-\mathrm{LCB}^\ast$ assigned to $\xi$ is at least $\max g-g(\hat x)$ for the corresponding recommendation. \qed

\emph{Part (b).} Fix $\varepsilon\in(0,L)$ and write $H:=h_\varepsilon$. Since $C_\xi Lr_h\le\varepsilon$ if and only if $h\ge\log_2(C_\xi L/\varepsilon)-1$, $H=\lceil\log_2(C_\xi L/\varepsilon)\rceil-1\ge2$, $H+1<\log_2(2C_\xi L/\varepsilon)$, and $C_\xi Lr_{H-1}>\varepsilon$. Work under $f$ and write $A_1:=A_1(f)$. Each round consists of \emph{validate}, \emph{update} and \emph{split}, in this order; let $t_\varepsilon$ be the round at whose update $\xi\le\varepsilon$ for the first time. Then $\tau_\varepsilon$ counts the validations of rounds up to $t_\varepsilon$ and the splits of rounds before $t_\varepsilon$. If an attempt at depth $h$ succeeds, then after the update of that round $\xi\le C_\xi Lr_h$, because $\mathrm{LCB}^\ast\ge\mathrm{LCB}_v$ and $\xi$ is a running minimum.

\emph{Step 1 (passing cells).} For a cell $v$ of depth $h$ let $\mathrm{Acc}_v:=\{|\bar y_v-f(x_v)|\le aw_h\}$, and for $h\ge H$ let $F^\ast_v$ be the event that for some $j$ the mean of the first $m_{h,j}$ observations of the validation stream of $v$ is below $f(x_v)-Lr_h$; $\Prob(F^\ast_v)\le\sum_j\gamma_{h,j}2^{-(d+10)}=\beta_h2^{-(d+10)}$, and a lower deviation in the attempt at $v$ implies $F^\ast_v$. Call $v$ \emph{passing} if $\mathrm{UCB}_v\ge f^\ast$ and, when $h(v)\ge H$, in addition $\mathrm{Acc}_v$ fails or $F^\ast_v$ holds. Passing events of distinct cells depend on disjoint streams and are independent. Let $\mathcal W$ be the set of cells that pass together with all their ancestors, and $\mathrm{cost}(\mathcal W):=\sum_{v\in\mathcal W}2^dn_{h(v)+1}$.

\emph{Step 2 (on $A_1$, cells split before $t_\varepsilon$ belong to $\mathcal W$).} If $\mathrm{Acc}_v$ holds and an attempt at $v$, of depth $h$, has $\hat\mu\ge f(x_v)-Lr_h$, then $M-\mathrm{LCB}_v\le(a+1)w_h+Lr_h+2Lr_h\le C_\xi Lr_h$ and the attempt succeeds; so a failed attempt has $\mathrm{Acc}_v$ failing or a lower deviation. Let $v$ of depth $h$ be split in a round before $t_\varepsilon$. On $A_1$, $\mathrm{UCB}_v=M\ge f^\ast$, so $v$ passes if $h<H$. If $h\ge H$ and $h\le j^\ast$ in that round, an earlier success at depth $j^\ast\ge H$ gave $\xi\le C_\xi Lr_H\le\varepsilon$, which is impossible before $t_\varepsilon$; so $h>j^\ast$, $v$ is validated in that round, and the attempt fails, since a success would give $\xi\le\varepsilon$ in that round. Hence $v$ passes; its ancestors were split earlier and pass as well. Each round before $t_\varepsilon$ therefore splits a distinct cell of $\mathcal W$, so on $A_1\cap\{\mathrm{cost}(\mathcal W)<\infty\}$ the round $t_\varepsilon$ exists and
\begin{equation}\label{eq:tauInf}
\tau_\varepsilon\le n_0+\mathrm{cost}(\mathcal W)+V,
\end{equation}
where $V$ is the total sample size of the attempts in rounds up to $t_\varepsilon$.

\emph{Step 3 (near-optimal cells).} Let $\vartheta:=a+2$, $\mathcal N:=\{v:h(v)<H,\ \Delta(x_v)<\vartheta Lr_{h(v)}\}$, $\mathcal N_h$ its cells of depth $h$, and $M_{\mathcal N}:=\sum_{v\in\mathcal N}2^dn_{h(v)+1}$, a deterministic quantity. The centre of a cell of depth $h\ge1$ is at distance $r_h$ from that of its parent, so $\mathcal N$ is closed under taking parents, since $\vartheta\ge1$. The children of a cell of depth $h<H$ outside $\mathcal N$ have $\Delta\ge\vartheta Lr_h-Lr_{h+1}\ge\vartheta Lr_{h+1}$, and cells of depth at least $H$ are outside $\mathcal N$, so the children of cells outside $\mathcal N$ are outside $\mathcal N$. The root is in $\mathcal N$, because $H\ge2$ and $\Delta\le L/2<\vartheta Lr_0$ at its centre. Every point of a cell of $\mathcal N_h$ has $\Delta<s_h:=(\vartheta+1)Lr_h$, so $|\mathcal N_h|\le(2r_h)^{-d}\mathrm{vol}\{\Delta\le s_h\}$, and $n_{h+1}\le1+8\sigma^2\ell_H/(Lr_h)^2$ for $h+1\le H$. Since $s_h$ halves at each level and $s_{H-1}>(a+3)\varepsilon/(a+4)\ge4\varepsilon/5$, for $p\ge1$ and every $x$, $\sum_{h<H}\ind\{\Delta(x)\le s_h\}s_h^{-p}\le2\max(\Delta(x),4\varepsilon/5)^{-p}\le2(9/4)^p(\Delta(x)+\varepsilon)^{-p}$. Integrating,
\[
M_{\mathcal N}\le2(9/4)^d(a+3)^dL^dI_\varepsilon+16(9/4)^{d+2}(a+3)^{d+2}\sigma^2\ell_HL^dJ_\varepsilon .
\]
\emph{Absorption.} On $B(x^\ast,\varepsilon/L)\cap\mathcal X$, $\Delta\le\varepsilon$ and the volume is at least $(\varepsilon/L)^d$, so $L^dJ_\varepsilon\ge2^{-(d+2)}\varepsilon^{-2}$ and $L^dI_\varepsilon\ge2^{-d}$. Moreover $\Delta(y)\le L\|y-x^\ast\|$ and $\mathrm{vol}\{y\in\mathcal X:\|y-x^\ast\|\le s\}\ge s^d$ for $s\le1$, so, writing $(u+\varepsilon)^{-d}\ge\int_u^Ld(t+\varepsilon)^{-(d+1)}dt$ for $u=L\|y-x^\ast\|\le L$ and using Tonelli's theorem, $L^dI_\varepsilon\ge\int_0^L d\,t^d(t+\varepsilon)^{-(d+1)}\,dt$; since $t/(t+\varepsilon)\ge1/2$ for $t\ge\varepsilon$, this is at least $d2^{-d}\int_\varepsilon^Ldt/(t+\varepsilon)=d2^{-d}\log((L+\varepsilon)/(2\varepsilon))$. Hence $1$, $H$ and $\sigma^2\ell_H/\varepsilon^2$ are at most constants depending only on $d$ times $\sigma^2\ell_HL^dJ_\varepsilon+L^dI_\varepsilon$; so is $n_0\le1+8\sigma^2\ell_0/L^2$.

\emph{Step 4 (far cells rarely pass).} Let $v\notin\mathcal N$ have depth $h$. If $h<H$, then $\mathrm{UCB}_v\ge f^\ast$ requires $\bar y_v-f(x_v)\ge\Delta(x_v)-w_h-Lr_h\ge aLr_h\ge aw_h$, of probability at most $e^{-a^2\ell_h}\le(3\gamma/\pi^2)2^{-(d+8)}$. If $h\ge H$, $v$ passes with probability at most $2e^{-a^2\ell_h}+\beta_h2^{-(d+10)}\le(3\gamma/\pi^2)(2^{-(d+7)}+2^{-(d+10)})\le0.69\,\gamma2^{-(d+8)}$. So every cell outside $\mathcal N$ passes with probability at most $q:=\gamma2^{-(d+8)}$.

\emph{Step 5 (far subtrees).} $\mathrm{cost}(\mathcal W)\le M_{\mathcal N}+\mathrm{Far}$ with $\mathrm{Far}:=\sum_{v\in\mathcal W\setminus\mathcal N}2^dn_{h(v)+1}$. Cells outside $\mathcal N$ pass independently with probability at most $q$ (Steps~1 and~4), $\mathcal N$ satisfies the conditions of \cref{lem:far} with $h_0=0$ and contains the root (Step~3), and every cell of $\mathcal W\setminus\mathcal N$ is reached in the sense of that lemma. Since $\ell_{h+1}/\ell_h\le1+2\log2/\ell_0\le1.43$, $n_{h+1}\le1+4\cdot1.43\cdot2\sigma^2\ell_h/(Lr_h)^2\le1+5.72n_h\le8n_h$, using $n_h\ge1$. With $x=8\cdot2^dq=\gamma/32\le1/256$, \cref{lem:far}(b) with $\iota=0$ gives $\E\,\mathrm{Far}\le\frac x{1-x}M_{\mathcal N}\le\frac\gamma{16}M_{\mathcal N}$, and $\Prob\{\mathrm{Far}>M_{\mathcal N}\}\le\gamma/16$ by Markov's inequality.

\emph{Step 6 (cost of the attempts).} Every cell is validated at most once, so attempts at depth $h$ are made at distinct cells, and the value $J_h$ of the counter at the end of round $t_\varepsilon$ satisfies $J_h\le2^{dh}$. A success at depth $h$ sets $j^\ast:=h$, and $j^\ast$ never decreases, since a validation requires $h>j^\ast$; so no cell of depth at most $h$ is validated afterwards, and each depth has at most one success; successes before $t_\varepsilon$ are at depths below $H$; and the attempt of round $t_\varepsilon$, if successful and at depth $h_f\ge H$, adds one more successful depth. Let $F_h$ be the number of failed attempts at depth $h$ in rounds up to $t_\varepsilon$, so $J_h\le F_h+1$, let $\mathrm{Lo}$ be the number of attempts with a lower deviation, and
\[
A_h:=\#\{v:h(v)=h,\ \text{all proper ancestors of }v\text{ pass},\ \mathrm{Acc}_v\text{ fails}\}.
\]
By the independence statement of the coupling, $\Prob\{\mathrm{Lo}\ge1\}\le\sum_{h,j}\gamma_{h,j}2^{-(d+10)}=\frac\gamma22^{-(d+10)}$. On $A_1\cap\{\mathrm{Lo}=0\}$, $F_h\le A_h$: a failed attempt at $v$ has $\mathrm{Acc}_v$ failing (Step~2, since there is no lower deviation), and all proper ancestors of $v$ pass, because $v$ is split in the same round if that round is before $t_\varepsilon$, so that $v\in\mathcal W$ by Step~2, and otherwise $v$ is active in round $t_\varepsilon$, so that its parent was split before $t_\varepsilon$ and belongs to $\mathcal W$.

Let $c_d:=\log(\pi^2/6)+(d+10)\log2$. Since $\log(1/\gamma_{h,j})$ equals $\ell_h+2\log j+\log(\pi^2/6)$ and $2\sigma^2\ell_h/(Lr_h)^2\le n_h$, $m_{h,j}\le1+n_h(1+(2\log j+c_d)/\ell_h)$. At depth $h$ use $\log j\le\log J_h\le dh\log2$ for the $F_h$ failed attempts, which together use at most $F_h[1+n_h(1+(2dh\log2+c_d)/\ell_h)]$ observations, and $\log j\le\log J_h\le\log(1+F_h)\le F_h$ for the successful one, which uses at most $1+n_h(1+c_d/\ell_h)+2F_hn_h/\ell_h$; with $F_h\le F_hn_h$, the sample size of the attempts at depth $h$ is at most $F_hn_h[2+(2dh\log2+c_d+2)/\ell_h]+\ind\{h\text{ is a successful depth}\}[1+n_h(1+c_d/\ell_h)]$. So $V\le V_S+V_F$ with $V_F:=\sum_hF_hn_h[2+(2dh\log2+c_d+2)/\ell_h]$ and $V_S$ the sum over successful depths.
\begin{itemize}
\item \emph{Successful depths below $H$}: $\sum_{h<H}[1+n_h(1+c_d/\ell_0)]$, and $\sum_{h<H}n_h\le H+\frac43x_{H-1}$ with $x_h:=2\sigma^2\ell_h/(Lr_h)^2$, $x_{h+1}\ge4x_h$ and $x_{H-1}\le2C_\xi^2\sigma^2\ell_H/\varepsilon^2$; by the absorption of Step~3 this is at most a constant depending only on $d$ times $\sigma^2\ell_HL^dJ_\varepsilon+L^dI_\varepsilon$.
\item \emph{Depth $h_f$, if there is one}: the cell of the attempt of round $t_\varepsilon$ is active, its parent $p$ was split before $t_\varepsilon$ and lies in $\mathcal W$, and $p$ contributes $2^dn_{h_f}$ to $\mathrm{cost}(\mathcal W)$; with $1+n(1+c_d/\ell)\le2n(1+c_d/\ell_0)$, this term is at most $2^{1-d}(1+c_d/\ell_0)(M_{\mathcal N}+\mathrm{Far})$.
\item \emph{Failed attempts}: let $V'_F:=\sum_hA_hn_h[2+(2dh\log2+c_d+2)/\ell_h]$, which is defined on every outcome and dominates $V_F$ on $A_1\cap\{\mathrm{Lo}=0\}$. Since $\mathrm{Acc}_v$ depends only on the exploration stream of $v$, $\E A_h\le\rho_h\cdot2\beta_h2^{-(d+8)}$ with $\rho_h:=\sum_{h(v)=h}\Prob\{\text{all proper ancestors of }v\text{ pass}\}$. Here $\rho_0=1$, and for $h\ge1$ the cells whose proper ancestors all pass are the children of the cells of $\mathcal W$ of depth $h-1$, so $\rho_h=2^d\,\E\,\#\{v\in\mathcal W:h(v)=h-1\}$ and $\sum_{h\ge1}\rho_hn_h=\E\,\mathrm{cost}(\mathcal W)\le(1+\gamma/16)M_{\mathcal N}\le1.01M_{\mathcal N}$. Using $(h+1)^{-2}\le1$, $h(h+1)^{-2}\le1/4$ and $\ell_h\ge\ell_0\ge3.27$,
\[
\beta_h\Bigl[2+\frac{2dh\log2+c_d+2}{\ell_h}\Bigr]\le\frac{3\gamma}{\pi^2}\Bigl[2+\frac{c_d+2}{\ell_0}+\frac{d\log2}{2\ell_0}\Bigr]\le\gamma(1.5+0.1d)
\]
for all $d\ge1$ and $h\ge0$. Hence $\E V'_F\le2^{-(d+7)}(1.5+0.1d)\gamma(n_0+1.01M_{\mathcal N})$, and $\Prob\{V'_F>x_V\}\le\gamma/16$ for $x_V:=2^{-(d+3)}(1.5+0.1d)(n_0+1.01M_{\mathcal N})$. The factor $\beta_h\propto\gamma(h+1)^{-2}$ in the expected number of failures absorbs the factor $dh/\ell_h$ by which a failed attempt at depth $h$ can exceed $n_h$.
\end{itemize}

\emph{Step 7 (conclusion).} On $G:=A_1\cap\{\mathrm{Far}\le M_{\mathcal N}\}\cap\{\mathrm{Lo}=0\}\cap\{V'_F\le x_V\}$, \eqref{eq:tauInf} and Steps~5 and~6 give
\[
\tau_\varepsilon\le n_0+2M_{\mathcal N}+V_S+x_V\le n_0+\bigl(2+2^{2-d}(1+c_d/\ell_0)\bigr)M_{\mathcal N}+C\bigl[\sigma^2\ell_HL^dJ_\varepsilon+L^dI_\varepsilon\bigr]+x_V\le B_\infty(\varepsilon)
\]
for a suitable $C^\infty_d$, by Step~3; the constants $a$, $C_\xi$ and $c_d$ depend only on $d$ and are bounded uniformly in $\gamma\le1/8$. The complement of $G$ has probability at most $\gamma/2+\gamma/16+\frac\gamma22^{-(d+10)}+\gamma/16\le0.6253\gamma$, and adding $\Prob(A_2^c)$ from part (a) with $g=f$ bounds the probability that the joint event fails by $0.6255\gamma<0.63\gamma$. Finally $\ell_H=\log(1/\gamma)+2\log(H+1)+\log(\pi^2/3)$ and $\log(\pi^2/3)<1.2$. \qed

\emph{\Cref{cor:noisychar}.} The upper bound follows from \cref{thm:noisyUB}: $\mathcal A^\infty$ is $(\varepsilon,\gamma)$-PAC with $\tau=\tau_\varepsilon$ for every $\varepsilon$, and the joint event of part (b) has probability at least $1-0.63\gamma\ge1-\gamma$. For the lower bound, let $A$ be $(\varepsilon,\gamma)$-PAC with $\Prob_f\{\tau\le n_0\}\ge1-\gamma$. The noiseless randomized algorithm $A'$ that queries $f(x_t)$, adds an independent $N(0,\sigma^2)$ variable generated internally and then acts as $A$ has, for every $g\in\mathcal G_L$ and every realization of its internal randomness, the same run as $A$ on the corresponding noisy observations of $g$; so it is $(\varepsilon,\gamma)$-PAC and has the same number of queries. \Cref{thm:random}(a) with $\gamma'=\gamma$ gives $(1-2\gamma)L^dI_\varepsilon\le K_d(\lambda)(n_0+1)$, and $1-2\gamma\ge7/8$. \Cref{cor:REG} gives $n_0\ge\sigma^2\log(1/\gamma)L^dJ_\varepsilon/(K'_d(\lambda)+2^{d+5})$. Averaging the two lower bounds gives the claim. \qed

\subsection{Proof of \texorpdfstring{\cref{cor:expect}}{the expected sample complexity}}\label{app:expect}

Copy $k$ sees an ordinary run of $\mathcal A^\infty$ with confidence $\gamma_k=\gamma2^{-k}\le1/16$, because the allocation of observations does not depend on them, and different copies use independent observations.

(a) By \cref{thm:noisyUB}(a) and a union bound over $k$, the certificates of all copies are valid at all times with probability at least $1-\sum_k\frac{\gamma_k}2(1+2^{-(d+10)})=1-\frac\gamma2(1+2^{-(d+10)})$, and then so is the output. Fix $f$ and $\varepsilon$, write $B_\infty(\varepsilon;\gamma')$ for the quantity of \cref{thm:noisyUB}(b) at confidence $\gamma'$, and let $E_k$ be the event of \cref{thm:noisyUB}(b) for copy $k$; the events $E_k$ are independent, and $\Prob(E_k^c)\le0.63\gamma_k$. Copy $k$ receives its $m$-th observation at time $(2m-1)2^{k-1}\le2^km$, so on $E_k$ the output certificate is at most $\varepsilon$ by time $2^kB_\infty(\varepsilon;\gamma_k)$. With $K:=\min\{k:E_k\text{ holds}\}$, which is finite almost surely because $\Prob(K\ge k)\le\prod_{j<k}\Prob(E_j^c)\to0$ by independence,
\[
\E_f\tau_\varepsilon\ \le\ \sum_{k\ge1}\Prob(K=k)\,2^kB_\infty(\varepsilon;\gamma_k)\ \le\ \sum_{k\ge1}2^kB_\infty(\varepsilon;\gamma_k)\prod_{j<k}0.63\,\gamma2^{-j}.
\]
The constant $C^\infty_d$ does not depend on $\gamma\le1/8$; $h_\varepsilon$ does not increase as the confidence level decreases, because $C_\xi$ decreases; and $\ell_{h_\varepsilon}$ at level $\gamma_k$ is at most $\ell_{h_\varepsilon}+k\log2\le(1+0.212k)\ell_{h_\varepsilon}$, because $\ell_{h_\varepsilon}\ge\log8+\log(\pi^2/3)>3.2702$ and $\log2/3.2702<0.212$. Hence $B_\infty(\varepsilon;\gamma_k)\le(1+0.212k)B_\infty(\varepsilon)$, and for $\gamma\le1/8$ the sum $\sum_k2^k(1+0.212k)\prod_{j<k}0.63\gamma2^{-j}$ is at most $2.66$ (it increases with $\gamma$ and equals $2.6587$ at $\gamma=1/8$).

(b) By \cref{cor:REG}, every such algorithm has $\E_f\tau\ge\sigma^2\log(1/\gamma)L^dJ_\varepsilon/(K'_d(\lambda)+2^{d+5})$. The reduction in the proof of \cref{cor:noisychar}, an algorithm that queries $f(x_t)$ and adds independent $N(0,\sigma^2)$ noise itself, and \cref{thm:random}(b) give $\E_f\tau+1\ge(1-\gamma)L^dI_\varepsilon/K_d(\lambda)\ge\frac{15}{16}L^dI_\varepsilon/K_d(\lambda)$. Average the two bounds. \qed

\section{Constants, comparison with the literature, and scope}\label{app:lit}

\subsection{Constants}\label{app:constants}

\Cref{tab:constants} collects the constants of the main results. Where a constant depends on $\lambda$, the table gives its value at $\lambda=0$; $K_d(\lambda)$ and $K'_d(\lambda)$ increase with $\lambda$, so the lower constants decrease, for instance $2/K'_1(0.5)=1.83$. In the non-parametric regime the two constants of \cref{cor:exact} are $2/K'_d(\lambda)$ and $C^\ast_d$, which differ by the factor $37.9$ for $d=1$ and $367$ for $d=2$ when $\lambda=0$; in every regime the lower constant is at least $2/(K'_d(\lambda)+2^{d+2})$, and for $d=1$ and $\lambda=0$ this uniform bound leaves a factor below $494$ against $C^\ast_1$. As $\varepsilon\to0$ the two sides meet in the flat case (\cref{thm:exactconst}).

\begin{table}[h]
\centering
\small
\begin{tabular}{@{}>{\raggedright\arraybackslash}p{0.2\textwidth}>{\raggedright\arraybackslash}p{0.33\textwidth}>{\raggedright\arraybackslash}p{0.17\textwidth}ll@{}}
\toprule
constant & role & result & $d=1$ & $d=2$\\
\midrule
$K_d(\lambda)$ & ball constant, noiseless lower bound & \cref{lem:M1,thm:DET,thm:exact} & 2 & 4\\
$K'_d(\lambda)$ & entropy constant, noisy lower bounds & \cref{lem:M1,thm:REG} & $2/3$ & $2/3$\\
$2/K'_d(\lambda)$ & lower constant for $T^\ast_\varepsilon/(\sigma^2L^dJ_\varepsilon)$, non-parametric regime & \cref{thm:Tstar}(b) & 3 & 3\\
$2/(K'_d(\lambda)+2^{d+2})$ & the same, every $\varepsilon<L/2$ & \cref{thm:Tstar}(b) & $3/13$ & 0.12\\
$C^\ast_d$ & upper constant for $T^\ast_\varepsilon/(\sigma^2L^dJ_\varepsilon)$, every $f$ & \cref{thm:Tstar}(a) & 113.8 & 1102\\
$(d+1)(d+2)/2^d$ & exact limit of $T^\ast_\varepsilon/(\sigma^2L^dJ_\varepsilon)$, flat case & \cref{thm:exactconst} & 3 & 3\\
threshold on $L^dJ_\varepsilon\varepsilon^2$ & learner's bound in the proof becomes effective & \cref{app:exactconst} & $1.50\cdot10^{6}$ & $1.35\cdot10^{9}$\\
$1/(K'_d(\lambda)+2^{d+5})$ & lower constant at fixed $\gamma\le1/16$, $\varepsilon<L/4$ & \cref{cor:REG} & 0.0155 & 0.00777\\
$c_d(\lambda)$ & lower constant of the two-sided characterization & \cref{cor:noisychar} & 0.00773 & 0.00389\\
$c_1$ & $d=1$, no slope condition, for $T^\ast_\varepsilon$ & \cref{thm:Tstar1d} & $1.05\cdot10^{-4}$ & --\\
$c_2$ & the same for $\E_f\tau$ at fixed $\gamma$ & \cref{thm:Tstar1d} & $1.04\cdot10^{-5}$ & --\\
$C_B$ & covering constant of the one-dimensional prior & \cref{lem:mass1d} & 1784 & --\\
\bottomrule
\end{tabular}

\caption{Constants of the main results, with their values for $d=1,2$ at $\lambda=0$. The constant $C^\infty_d$ of the anytime algorithm (\cref{thm:noisyUB}) is not made explicit.}
\label{tab:constants}
\end{table}

\subsection{Questions from the literature}\label{app:questions}

\Cref{tab:questions} lists the questions and conjectures of the literature that the results of this paper address.

\begin{table}[h]
\centering
\small
\begin{tabular}{@{}>{\raggedright\arraybackslash}p{0.22\textwidth}>{\raggedright\arraybackslash}p{0.38\textwidth}>{\raggedright\arraybackslash}p{0.34\textwidth}@{}}
\toprule
Source & Question or statement & Here\\
\midrule
\citet[Sect.~3.4.4]{gerchinovitz2025hdr} & noiseless upper and lower bounds differ by large dimension-dependent constants and logarithmic factors in $1/\varepsilon$ & no logarithm for $\lambda<1$, and $K_d(\lambda)$ is attained (\cref{thm:DET,thm:exact}); the factor $C_dK_d(\lambda)$, exponential in $d$, remains\\
\citet[Sect.~3.4.4]{gerchinovitz2025hdr} & the factor $(1-\mathrm{Lip}(f)/L)^d$ in the lower bound & worst-case factor $K_d(\lambda)^{-1}$ (\cref{rem:lambda}); a slope margin near the maximizers suffices (\cref{thm:local})\\
\citet[Sect.~5]{bachoc2021}, \citet[Sect.~3.4.4]{gerchinovitz2025hdr} & whether randomization or probabilistic certificates reduce the sample complexity & single fidelity, $\mathrm{Lip}(f)<L$, lower-bound side: at most by the factor $1-\gamma$ in the lower bound, so randomization gains at most $C_dK_d(\lambda)/(1-\gamma)$, exponential in $d$ (\cref{thm:random})\\
\citet[Sect.~4]{bachoc2021} & for $\mathrm{Lip}(f)=L$, $\mathrm{SC}(f,\varepsilon)$ remains the right quantity when the slope is close to $L$ only far from the maximizers & yes under a uniform slope margin near the maximizers (\cref{thm:local}); open for slopes that tend to $L$ at the maximizers\\
\citet[Sect.~4]{demontbrun2024}, \citet[Sect.~3.4.4]{gerchinovitz2025hdr} & an instance-dependent lower bound in the noisy setting, as \citet{garivier2021} for $\varepsilon$-best-arm identification & \cref{thm:REG,cor:REG} for $\mathrm{Lip}(f)<L$, under a slope margin near the maximizers (\cref{prop:localnoisy}) and for every $f$ if $d=1$ (\cref{thm:Tstar1d}); the exact constant as $\gamma\to0$ (\cref{cor:exact}), and in the flat case as $\varepsilon\to0$ (\cref{thm:exactconst})\\
\citet[Sect.~3.4.4]{gerchinovitz2025hdr} & the expected sample complexity, from the quantile bound & \cref{cor:expect}, for a parallel-restart version of $\mathcal A^\infty$\\
\citet[Cor.~4.2]{wanner2025} & for the value criterion the lower bound is instance independent & instance dependent with alternatives that make the recommendation wrong (\cref{rem:wanner})\\
\citet{bachoc2021}, concluding section & the cost of a loose Lipschitz bound, with a loss of $\log(1/\varepsilon)$ in the lower bound & the factor $L^d$ in full, without the logarithm (\cref{rem:looseL})\\
\bottomrule
\end{tabular}
\caption{Questions and conjectures of the literature addressed here, fully or in part.}
\label{tab:questions}
\end{table}

Not addressed here are the exact sample optimality of the Piyavskii--Shubert algorithm in the certified setting and other smoothness assumptions \citep[Sect.~3.4.4]{gerchinovitz2025hdr}, the full conjecture of \citet[Sect.~4]{bachoc2021} for $\mathrm{Lip}(f)=L$, and the necessity of the $\log\log(L/\varepsilon)$ term; the open problems are listed in \cref{sec:discussion}.

\subsection{Comparison with specific results}\label{app:compare}

\paragraph{Dimension one without noise.}
The integral characterization is due to \citet[Thm.~5]{hansen1991}. Writing $L_0:=\mathrm{Lip}(f)$, the number $n_B$ of evaluation points of a best saw-tooth cover with upper envelope at most $f^\ast+\varepsilon$ satisfies $L_0\int dx/(f^\ast+\varepsilon-f)$ divided by $2\log((L+L_0)/L)$ as an upper bound, their eq.~(14), and divided by $2\log(L/(L-L_0))$ as a lower bound when $L_0/L\le1-\varepsilon$, their eq.~(15) (their $L_1$ is our $L$; the last line of their proof of (14) has $L_0$ for $L_1$ in the denominator of the logarithm, and that of (15) inverts the fraction, but the integrals displayed in the proofs give the constants of the statements); Piyavskii's algorithm uses at most $4n_B+1$ evaluations \citep[Thm.~4]{hansen1991}, and \citet{danilin1971} gave the first comparison of this kind. A best cover together with a maximizer of $f$ certifies, so $\inf_AN\le n_B+1$, and (14) gives the upper bound without a logarithm. As $K_1(\lambda)/L=2\log(L/(L-L_0))/L_0$, \cref{thm:DET} for $d=1$ has the constant of (15), stated for $N+1$ and without the condition $L_0/L\le1-\varepsilon$.

\paragraph{The limit $\lambda\to1$.}
\Citet[Sect.~3.4.4]{gerchinovitz2025hdr} also notes that in the single-fidelity setting the factor $(1-\mathrm{Lip}(f)/L)^d$ of \cref{rem:lambda} can be removed for one-dimensional inputs, which refers to \citet[Prop.~2]{bachoc2021} for $\mathrm{Lip}(f)=L$, a bound with a logarithmic factor. At $\lambda=1$ the computation in the proof of \cref{lem:M1} gives a per-ball constant of about $2+2\log(Lr_z/\kappa)$ for $d=1$, which is the logarithm in the second line of \citet[eq.~(15)]{hansen1991}, and one of order $(Lr_z/\kappa)^{d-1}$ for $d\ge2$, consistent with the collapse in \citet[Prop.~3]{bachoc2021}.

\paragraph{The conjecture of \citet{bachoc2021} for $\mathrm{Lip}(f)=L$.}
The hypothesis of \cref{thm:local} contains a natural formalization of the last sentence of the conjecture of \citet[Sect.~4]{bachoc2021} quoted after \cref{thm:local}: if $|f(x)-f(x')|\le\lambda_0L\|x-x'\|$ for $x,x'$ in a neighbourhood $\{\mathrm{dist}(\cdot,\arg\max f)<r\}$, then by compactness $\{\Delta<\delta_r\}$ lies in that neighbourhood for $\delta_r:=\min\{\Delta(x):\mathrm{dist}(x,\arg\max f)\ge r\}>0$ (or the neighbourhood is $\mathcal X$ and \cref{thm:DET} applies). If $\varepsilon\le(1-\lambda_0)\delta_0/2$, the subtracted term is bounded independently of $\varepsilon$, while $L^dI_\varepsilon\to\infty$ as $\varepsilon\to0$. The upper bound $N(\mathrm{c.DOO},f,\varepsilon)\le C_d\,\mathrm{SC}(f,\varepsilon)$ of \citet[Prop.~1]{bachoc2021} holds for every $L$-Lipschitz $f$, and the proof of $\mathrm{SC}(f,\varepsilon)\lesssim L^dI_\varepsilon$ in \citet[Thm.~1]{bachoc2021} uses only that $f$ is $L$-Lipschitz; so under a slope margin $\lambda_0<1$ near the maximizers the sample complexity is of the order of $\mathrm{SC}(f,\varepsilon)$, without logarithmic factors, once $\varepsilon$ is small enough that $L^dI_\varepsilon\gg(L/\delta_1)^d$; this settles, up to the factor $C_dK_d(\lambda_0)$ and for small $\varepsilon$, the ``for instance'' statement under this formalization. \Citet[Sect.~3.4.4]{gerchinovitz2025hdr} states a wider conjecture, near-tightness of the upper bound whenever the extremal property of $L\|x\|$ fails, of which this is a special case.

\paragraph{Pure exploration with a continuum of arms.}
\Citet{jedra2020} and \citet{takemori2025} treat a continuum of arms with $\varepsilon$-optimal answers under a finite-dimensional linear structure, the former on the unit sphere, with lower and upper bounds of the same order \citep[Sect.~4]{jedra2020}, the latter in a Bayesian formulation, with the posterior probability of misidentification as criterion; \cref{thm:GKlb} concerns a nonparametric class. \Citet[Thm.~4.1]{wanner2025} prove a non-asymptotic analogue of \cref{thm:GKlb} for the location criterion $\|\hat x-x^\ast\|\le\varepsilon$, with the alternatives whose maximizer is more than $\varepsilon$ away from that of the instance, and for sampling strategies with Riemann-integrable densities; \cref{thm:GKlb} concerns the value criterion, with alternatives that depend on the recommendation, and applies to all algorithms, with no condition on their sampling rule.

\paragraph{The anytime algorithm of \citet{demontbrun2024}.}
\Cref{thm:noisyUB}(b) has the form of \citet[Prop.~4.1]{demontbrun2024}: the algorithm does not read $\varepsilon$, and for each $\varepsilon$ the certificate is valid at all times and the sample size is bounded on one event of probability at least $1-\gamma$. The logarithmic factor in their cost function is $\log(1/\gamma)+O(d\log(L/\alpha))$ at accuracy $\alpha$, and their integral form holds ``omitting log factors and some dimension-dependent constants''. Their proof gives more than their statement: its good event does not depend on $\varepsilon$, so their bound holds for all $\varepsilon$ simultaneously, whereas the complexity event of \cref{thm:noisyUB} depends on $\varepsilon$. The two results are therefore not comparable: ours has the smaller logarithmic factor, theirs a single event for all $\varepsilon$.

\subsection{Scope}\label{app:scope}

(i) \Cref{lem:M1,lem:M2}, \cref{thm:DET,thm:random} and \cref{thm:REG} use only the Lipschitz inequality and the bound of the integral over a union by the sum of the integrals; they hold for any norm on $\R^d$ and any compact $\mathcal X$, with $2^d$ in $K_d$, in $K'_d$ and in the subtracted terms replaced by the volume of the unit ball (the recommendation ball in the proof of \cref{thm:DET} then uses that $K_d(\lambda)\ge K_d(0)$, the volume of the unit ball). \Cref{lem:param} uses that from every point of $\mathcal X$ there are points of $\mathcal X$ at every distance $r\le1/2$; under this condition \cref{cor:REG,cor:noisychar,cor:expect} and the second bound of \cref{thm:Tstar}(b) hold in the same generality, with $2^{d+2}$ and $2^{d+5}$ changed in the same way. The proofs of \cref{thm:Tstar}(a) and \cref{thm:exactconst} use that every point of the cube is a vertex of a box of side at most $1/2$ inside the cube, and the proof of \cref{thm:noisyUB} that a ball of radius $r\le1$ centred in $\mathcal X$ meets $\mathcal X$ in volume at least $r^d$; in general these must be replaced by a volume condition such as that of \citet{demontbrun2024}; \cref{thm:exact} uses the tiling of the cube, \cref{thm:local,prop:localnoisy} the convexity of $\mathcal X$, \cref{lem:rightcont}(a), (b) only that $\mathcal X$ is compact and the alternative sets are non-empty, and \cref{lem:rightcont}(c) the faces of the cube and the sup norm.

(ii) Certification over the open class $\{g:\mathrm{Lip}(g)<L\}$, a weaker requirement than over $\mathcal G_L$, gives the same bounds: use alternatives of slope $L''<L$ and let $L''\uparrow L$.

(iii) The recommendation is treated as one additional query, which produces the $+1$ in \cref{thm:DET}; if the recommendation is always a queried point, the $+1$ can be dropped, since then $\bar B(\hat x_n,\varepsilon/L)\subset B(\hat x_n,r_{\hat x_n})$.

(iv) The covering argument also applies to the multi-fidelity model of \citet{demontbrun2024}, with the cost of a query in place of its count; we do not pursue it, since a matching upper bound in integral form is not available (their upper and lower bounds are in terms of a layered quantity $S_{\beta,L}(f,\varepsilon)$, the lower bound with the logarithmic factor of \citet{bachoc2021}).

\end{document}